\pdfoutput=1
\documentclass[11pt]{article}

\usepackage[preprint]{acl}
\usepackage{times}
\usepackage{latexsym}
\usepackage[T1]{fontenc}
\usepackage[utf8]{inputenc}
\usepackage{microtype}

\usepackage{inconsolata}

\usepackage{graphicx}
\usepackage{amsmath}
\usepackage{amssymb}
\usepackage{booktabs}

\usepackage{pgfplots}
\usepgfplotslibrary{groupplots}
\pgfplotsset{compat=1.17}

\usepackage{microtype}

\renewcommand{\paragraph}[1]{\vspace{.45em}\noindent\textbf{#1}\hspace{0.4em}}

\usepackage{array}
\usepackage{longtable}
\usepackage{placeins}
\usepackage{float}
\usepackage{multirow}
\newcolumntype{L}[1]{>{\raggedright\arraybackslash}p{#1}}
\newcolumntype{R}[1]{>{\raggedleft\arraybackslash}p{#1}}

\usepackage{xspace}

\newcommand{\ci}[2]{{\scriptsize\mbox{$[#1,\,#2]$}}}
\newcommand{\gene}[1]{\textit{#1}}
\newcommand{\code}[1]{\texttt{#1}}

\newcommand{\fitwidth}[1]{\resizebox{\ifdim\width>\linewidth\linewidth\else\width\fi}{!}{#1}}

\newcommand{\nDomains}{24}

\newcommand{\nLegacy}{25}
\newcommand{\nNew}{49}

\newcommand{\nStopped}{11}
\newcommand{\nTasks}{74}
\newcommand{\nzAstraL}{4{,}143}

\newcommand{\nzGemL}{10{,}212}

\newcommand{\nzRatioAstra}{2.6}
\newcommand{\nzRatioGem}{2.9}

\newcommand{\scCells}{144}

\newcommand{\costMedian}{0.84}

\newcommand{\minutesMedian}{4.6}

\newcommand{\nRuleTasks}{49}

\usepackage[capitalize]{cleveref}
\crefname{section}{Sec.}{Secs.}
\Crefname{section}{Section}{Sections}
\Crefname{table}{Table}{Tables}
\crefname{table}{Tab.}{Tabs.}
\crefname{appendix}{App.}{Apps.}
\Crefname{appendix}{Appendix}{Appendices}

\title{BioWSP: LLM Agents are Strong Weight-space Programmers for Diverse Biomedical ML Tasks}

\author{
\textbf{Yucheng Yuan$^{1}$ \quad Shuying Cao$^{5}$ \quad Fang Wu$^{1}$ \quad Shuaike Shen$^{2}$}\\
\textbf{Jiayuan Zhang$^{3}$ \quad Junhao Zhang$^{3}$ \quad Ruoan Cao$^{3}$ \quad Yuanbo Pang$^{7}$ \quad Xiaomin Li$^{4,6}$}\\
\textbf{Yuchen Wang$^{1}$ \quad Hangrui Bi$^{3}$ \quad Sai Praneeth Karimireddy$^{5}$ \quad Lei Xing$^{1}$}\\[0.5ex]
{\normalfont\normalsize $^{1}$Stanford University \quad $^{2}$Carnegie Mellon University}\\
{\normalfont\normalsize $^{3}$University of Toronto \quad $^{4}$Harvard University}\\
{\normalfont\normalsize $^{5}$University of Southern California \quad $^{6}$MatrAIx \quad $^{7}$University of California, Berkeley}
}

\makeatletter
\AddToHook{begindocument/end}{%
  \let\biowsp@original@maketitle\@maketitle
  \def\@maketitle{%
    \vbox{%
      \vbox to 0pt{%
        \vss
        \hbox to \textwidth{%
          \hfil
          \includegraphics[width=0.70\textwidth,height=12mm,keepaspectratio]{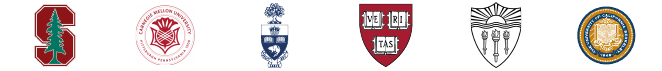}%
          \hfil
        }%
        \kern-1pt
      }%
      \nointerlineskip
      \biowsp@original@maketitle
    }%
  }%
}
\makeatother

\begin{document}
\maketitle
\begin{abstract}
Can a language model write a working ML predictor, weight by weight, from what it knows? We introduce BioWSP, an agent harness and evaluation suite for biomedical weight-space programming (WSP). From a task card with no training examples, an agent writes every weight of a prescribed network, sees at most $N$ aggregate development reports, and is evaluated on hidden test data. 
Across 74 tasks in 24 biomedical domains, models constructed by LLM agents without training examples or feedback outperform expert rules in most comparisons and match models trained on dozens to hundreds of labels per class. We additionally show that these models generalize to external datasets without any target feedback, matching or exceeding source-trained references on most of ten targets. Inspection of the written programs and weights reveals sparse, interpretable marker and motif computations, even in 20M-parameter residual networks. Greater network size yields no consistent gain, while limited aggregate feedback generally improves performance. Taken together, these results demonstrate that LLMs can turn biological knowledge into inspectable, transferable predictors that run without the LLM at inference.
\end{abstract}

\section{Introduction}
\label{sec:introduction}

\begin{figure*}[t]
  \centering
  \includegraphics[width=\textwidth]{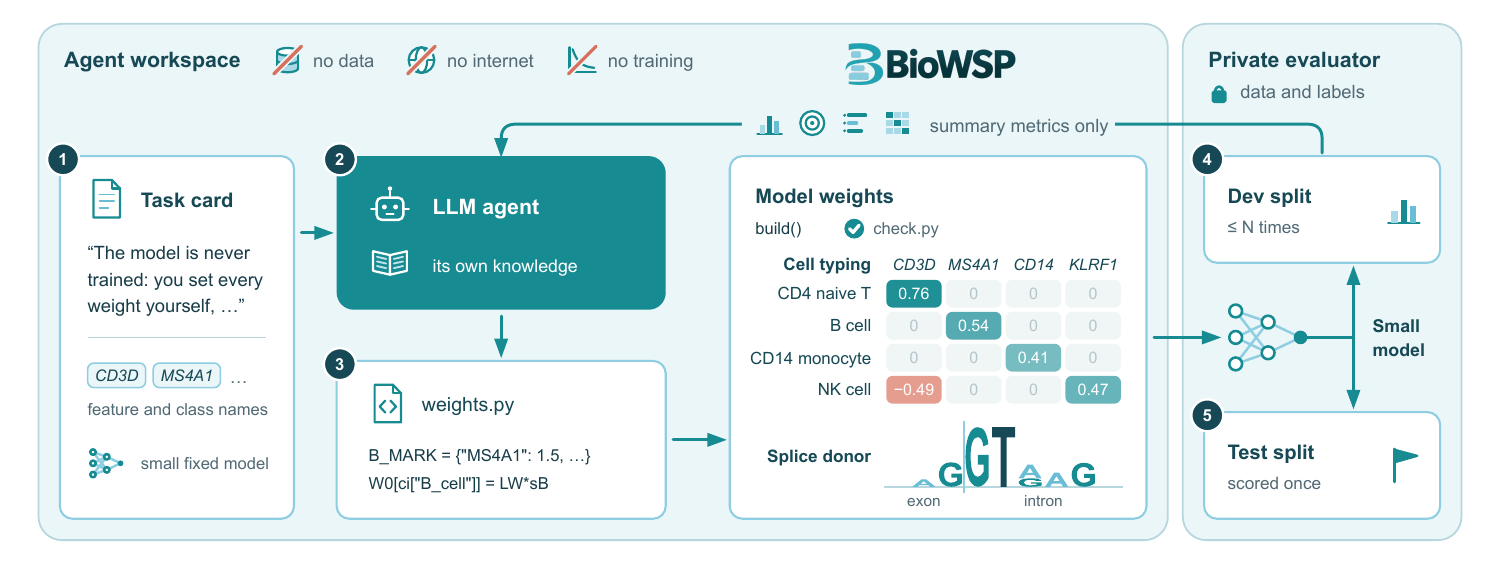}
  \caption{\textbf{BioWSP: an agent writes a model's weights from what it knows.} (1) A task card specifies the task, feature and class names, and a fixed model architecture. (2--3) An LLM agent writes a program that sets every weight, with no example-level data, internet access or training. (4) A private evaluator answers at most $N$ development evaluations with summary metrics only. (5) The final model is scored once on a held-out test split.}
  \label{fig:method}
\end{figure*}

The weights of a machine learning model are normally produced by gradient-based optimization over training samples. Weight-space programming (WSP) takes a different route: a large language model (LLM) reasons about the computation a model should perform and writes its parameters directly \citep{takehi2026wsp}. What the LLM knows then lives in a standalone predictor that needs no labeled data, no training run and no LLM at inference.

Biomedicine is a natural setting for WSP, yet a challenging one. Decades of literature already document extensive links between specific genes, sequence motifs, clinical markers, and disease outcomes \citep{ianevski2022fully,vorontsov2024hocomoco,cerezo2025gwascatalog,bang2009development}, but labeled clinical and biological datasets are often small and subject to distribution shift across sites. Translating such qualitative associations into a working predictor is non-trivial: the LLM must assign concrete signs and magnitudes, reconcile conflicting evidence, and set decision boundaries that remain robust under measurement noise. Prior WSP studies edit or audit existing networks, or construct a few small ones \citep{takehi2026wsp,nusrat2026clinicalwsp,li2026weightloop}. Whether agents can write complete predictors \emph{de novo} across the breadth of biomedical data, and what would make them succeed, remain open questions.

We introduce \textbf{BioWSP}, an agent harness and evaluation suite for biomedical weight-space programming (\cref{fig:method}). A \emph{task card} specifies inputs, labels, the metric and a model contract. In an \emph{isolated workspace}, a coding agent writes a deterministic program that constructs every parameter; it never sees a task example. A \emph{separate evaluator} answers at most $N$ development queries with aggregate reports and scores the final model once on a hidden test split. The suite spans \nTasks{} tasks in \nDomains{} different biomedical domains, from single-cell typing and regulatory DNA to electrocardiograms, mass spectrometry and clinical records. To our knowledge, BioWSP is the first systematic evaluation of \emph{de novo} WSP in biomedicine. We evaluate Claude Opus 5.5 and GPT-6 Astra across 888 construction runs, with an additional scaling study that includes Gemini. Our contributions can be summarized as follows:

\begin{itemize}
    \item \textbf{We provide a unified framework for evaluating biomedical WSP}, with controlled feedback budgets and comparisons against trained models and expert-written rules (\cref{sec:method}).
   
    \item \textbf{We show that LLM agents can construct strong biomedical ML models that outperform expert rules and transfer across datasets.} Even without development feedback, Opus and Astra outperform the best expert-written rule on 41 and 45 of the 49 tasks with rule baselines, respectively. On most of the 16 tasks with learning curves, their models match or exceed models from the same family trained on dozens to hundreds of labeled examples per class. The same construction programs also transfer to ten external datasets without target feedback, matching or exceeding reference models trained on source data on most targets, including a cohort released after both LLMs’ knowledge cutoffs.
    
    \item \textbf{We provide insights into how LLMs translate biological knowledge into model weights and how to improve the resulting predictors.} Agents encode familiar cell markers, sequence motifs, and clinical rules as sparse, interpretable computations. Development feedback helps refine thresholds, output scales, and task-specific conventions. In our experiments, a small amount of development feedback improves performance across model sizes, whereas adding parameters alone provides no consistent gain.
\end{itemize}

\section{Related work}
\label{sec:related}

\paragraph{LLM and biomedical agents.} LLM agents interleave reasoning with executable code \citep{yao2023react,wang2024codeact} and can construct and improve computational artifacts \citep{romeraparedes2024funsearch,novikov2025alphaevolve}. Biomedical agents add scientific tools and workflows \citep{huang2026biomni,tooluniverse2025,qu2026crisprgpt,yuan2026spmind}, and Agentomics develops predictors by training on a biomedical dataset \citep{martinek2026agentomics}. BioWSP asks the agent for the weights of the model itself, without any gradient-based training.

\paragraph{Knowledge in biomedical prediction.} Cell markers guide annotation, motifs inform genomic models, and clinical scores combine known risk factors with fitted coefficients \citep{ianevski2022fully,burge1997prediction,bang2009development}; foundation models transfer learned representations \citep{theodoris2023geneformer,cui2024scgpt,dallatorre2024nucleotide, yesiloglu2026visionfoundationmodelsinglecell}. LLMs offer another interface to accumulated knowledge: as priors and regularizers for fitted models \citep{choi2022lmpriors,capstick2025autoelicit,selby2025quantitative,zhang2025llmlasso}, as feature generators \citep{han2024featllm}, and as annotators of cell populations from marker summaries \citep{hou2024gptcelltype}. In these uses, task examples still fit the predictor or are summarized for the LLM. In BioWSP the agent sees no example and its own knowledge produces the model weights.

\paragraph{Weight-space programming.} Weights can be generated by learned mappings \citep{ha2017hypernetworks,amosy2024text2model,charakorn2025texttolora,wang2025neurogen} or built from explicit knowledge \citep{towell1994kbann,lindner2023tracr}. WSP uses general-purpose LLMs to read, write and revise weights through reasoning and code, shown on game-playing networks and language-model editing \citep{takehi2026wsp} and, in biomedicine, for auditing clinical decision networks and editing existing predictors \citep{nusrat2026clinicalwsp,li2026weightloop}. BioWSP makes \emph{de novo} WSP measurable: a harness, \nTasks{} tasks with trained and expert references, and tests of transfer, scale and mechanism.

\section{BioWSP: harness and evaluation suite}
\label{sec:method}

\paragraph{Problem formulation.} A task comprises a specification $c$, an input and output schema $s$, an admissible model family $\mathcal{F}_s=\{f_\theta\}$, a primary metric, and training, development and test splits. The agent $\mathcal{A}$ must produce a deterministic program $P$ that returns the parameters $\theta=P(s)$, and may revise it:
\[
P_t\sim\mathcal{A}(c,s,h_t),\qquad \theta_t=P_t(s),
\]
where $h_t$ holds its earlier programs, execution diagnostics and any permitted feedback. The agent never sees an individual task example, and fitting by gradient or regression is prohibited, including on synthetic inputs. With budget $N$ it may obtain at most $N$ scored development evaluations, each being an aggregate report: $N=0$ measures construction from knowledge and the specification alone, and $N=10$ adds a small amount of aggregate feedback. 
Each \emph{task card} describes the inputs and preprocessing, feature and class names, label definitions, dataset descriptors such as split sizes and class balance, evaluation metric, and permitted model architecture. We use two compact model families. For feature vectors, including gene expression, clinical variables, and extracted signal features, the model is linear with an optional ReLU branch:
\[
f_\theta(x)=W_0x+b+W_2\operatorname{ReLU}(W_1x+b_1),
\]
with at most 64 hidden units. For DNA, RNA, and protein sequences, the model uses one convolutional layer with at most 64 filters of width at most 32. Each filter is followed by ReLU and pooling over a specified position range, and the pooled features feed a linear output layer. The outputs support classification, regression, and multilabel prediction. For variant-effect tasks, a shared sequence model scores the reference sequence and the corresponding sequence carrying the variant, and predicts the signed difference between their scores. For residue-level tasks, the model produces an output at each sequence position (\cref{sec:supp_protocol}).

\paragraph{Workspace and evaluator.} The agent works in an isolated workspace containing the task card, input and output specifications, and its own code, without access to task examples or the internet. It writes a program that produces parameters for the evaluator’s predefined forward computation. During construction, the agent can validate its parameters, run diagnostics on synthetic inputs, and request up to $N$ development evaluations. These evaluations return aggregate performance reports without individual records or per-example predictions. After the session, the evaluator audits the code and interaction history and checks parameter reproducibility by executing the final construction program twice. The final submission determines the primary test result; post-session evaluation scores are not returned to the agent. The resulting predictor runs independently of the LLM. For transfer experiments, we reuse the same construction program on an external dataset without revising its code or obtaining target feedback. For feature-based models, we rerun the program with the target dataset’s feature list. For example, a cell-typing program can locate marker genes by name and assign their weights to the corresponding input columns when the available genes or their ordering change.

\begin{figure*}[t]
  \centering
  \includegraphics[width=0.90\textwidth]{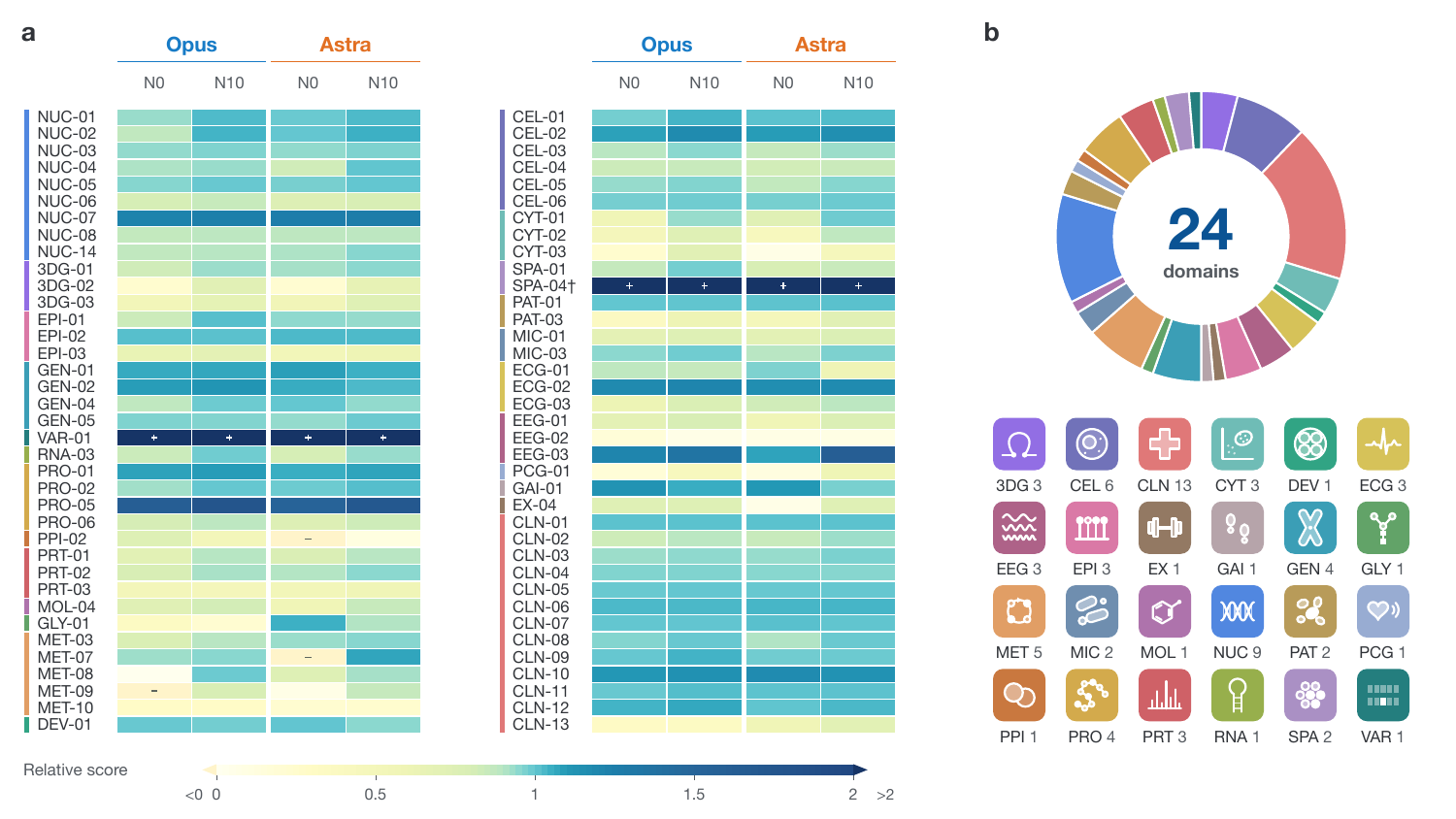}
  \caption{\textbf{Written models exhibit strong performance across \nTasks{} tasks in \nDomains{} domains.} (a) Mean held-out test score of each task for Opus and Astra at $N=0$ and $N=10$, as the relative score $u$ between the trivial baseline (0) and the trained reference (1). Minus and plus marks flag values outside the linear scale from 0 to 2, and the dagger SPA-04, whose baseline and reference are close. (b) Tasks per domain. Native scores are in \cref{app:pertask}.}
  \label{fig:overview}
\end{figure*}

\paragraph{Tasks and experimental setup.} BioWSP contains 74 tasks across 24 biomedical domains, covering cellular measurements, DNA, RNA and protein sequences, molecular profiles, physiological signals, and clinical records (\cref{fig:overview}b; \cref{app:tasks}). These are all tasks on which both agents completed every configuration; \nStopped{} others were stopped by model-provider safeguards (\cref{app:data_sources}). We evaluate Claude Opus 5.5 in Claude Code and GPT-6 Astra in Codex CLI at feedback budgets $N\in\{0,10\}$. Each task–agent–budget configuration uses three independent construction runs, giving 888 runs in total. The two feedback conditions are run in separate sessions. An additional scaling study includes Gemini (\code{gemini-4-argon}) in a custom harness (\cref{app:capacity}).

\paragraph{Baselines and reporting.} Each task includes a constant or majority-class baseline and a supervised reference trained on all training labels, using logistic regression or the task's prescribed model family. To compare tasks with different metrics, we report $u=(s-b)/(r-b)$, where $s$ is the mean test score across runs and $b$ and $r$ are the baseline and reference scores: $u=0$ matches the baseline and $u=1$ the trained reference. We also evaluate \emph{expert rules}, which are published, well-accepted clinical equations or textbook methods, on \nRuleTasks{} tasks using the same inputs (\cref{app:rules}). On sixteen tasks, we report same-family learning curves with 8--512 labels per class and comparisons with cell-annotation methods and foundation models (\cref{app:initial}).

\section{Results}
\label{sec:results}

\begin{figure*}[t]
  \centering
  \includegraphics[width=\textwidth]{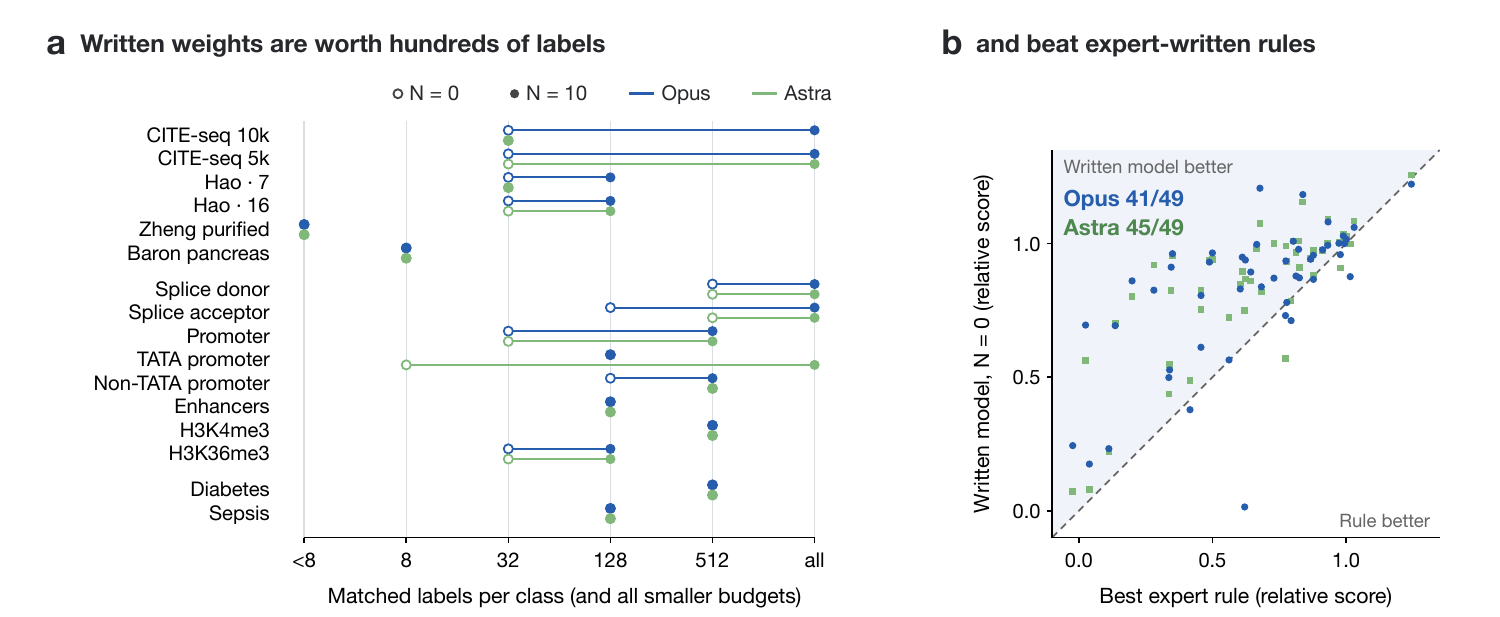}
  \caption{\textbf{Agent-constructed models match hundreds of training labels and outperform expert rules.} (a) Matched supervised label budgets across 16 tasks: the largest tested number of labels per class at which the constructed model matches or exceeds its model family's mean performance at that and every smaller tested budget. ``All'' requires matching every tested budget, including full-data training. Open and filled circles show $N=0$ and $N=10$. (b) Zero-feedback ($N=0$) relative test scores against the best expert-written rule across 49 tasks; points above the diagonal indicate that the constructed model beats the rule (axes clipped for display).}
  \label{fig:strength}
\end{figure*}

\begin{table}[t]
\centering\footnotesize
\setlength{\tabcolsep}{2.6pt}
\fitwidth{%
\begin{tabular}{@{}lcccc@{}}
\toprule
 & \multicolumn{2}{c}{Opus} & \multicolumn{2}{c}{Astra} \\
\cmidrule(lr){2-3}\cmidrule(l){4-5}
 & $N{=}0$ & $N{=}10$ & $N{=}0$ & $N{=}10$ \\
\midrule
\multicolumn{5}{@{}l}{\emph{All 74 tasks}} \\
Above the trivial baseline & 73 & 74 & 72 & 74 \\
At or above trained reference & 17 & 24 & 22 & 25 \\
Higher mean score with feedback & -- & 64 & -- & 60 \\
\addlinespace[2pt]
\multicolumn{5}{@{}l}{\emph{49 tasks with expert-rule baselines}} \\
Above the best expert rule & 41 & 48 & 45 & 47 \\
\addlinespace[2pt]
\multicolumn{5}{@{}l}{\emph{16 tasks with same-family learning curves}} \\
Worth $\geq 32$ labels per class & 14 & 14 & 13 & 14 \\
Worth $\geq 128$ labels per class & 8 & 14 & 7 & 12 \\
Matches all tested training budgets & 0 & 4 & 0 & 4 \\
\bottomrule
\end{tabular}}
\caption{\textbf{LLM agents are strong weight-space programmers.}
Entries count tasks using unrounded mean test scores over the 3 construction runs.
A model is \emph{worth} $k$ labels per class if it matches or exceeds the mean performance of its own model family trained at that budget and every smaller tested budget.
The final row requires matching or exceeding every tested budget, including full-data training.
Scored against the same-family full-data models of the sixteen learning-curve tasks instead (\cref{tab:app_ladder16}), the trained-reference row reads 15, 22, 19 and 21.}
\label{tab:summary}
\end{table}

\subsection{LLM agents are strong weight-space programmers}
\label{sec:breadth}

LLM agents construct strong biomedical predictors from task descriptions and feature specifications alone. Across 74 tasks spanning 24 domains, models constructed without task examples or development feedback ($N{=}0$) outperform the trivial baseline on 73 tasks for Opus and 72 for Astra (\cref{fig:overview,tab:summary}). On 17 and 22 tasks, respectively, they also match or exceed the benchmark's trained reference, which uses all available training labels. The two different agents agree on which tasks are hard (Spearman $\rho=0.88$ between their relative scores across tasks), and constructing a model is cheap: a run takes a median of \minutesMedian{} minutes and \$\costMedian{} of API usage. In our control experiments, removing authors, year and accession from the task card changes scores by at most 0.034 macro-F1, and recoding the inputs changes AUROC by at most 0.002 (\cref{app:controls}).

The constructed models also outperform expert-written rules on most tasks where such comparisons are available. Across 49 tasks, zero-feedback models exceed the best rule on 41 tasks for Opus and 45 for Astra (\cref{fig:strength}b). Some performance gains are substantial: Opus achieves 0.783 versus 0.603 AUROC for FIB-4, and 0.829 versus 0.673 for partial SAPS-I. The comparison with direct LLM-based annotation is favorable on four of five datasets. A GPTCelltype-style baseline \citep{hou2024gptcelltype} lets the same LLMs annotate clusters of the target cells from their marker genes, whereas BioWSP constructs its predictor without observing those cells. Zero-feedback BioWSP models nevertheless outperform this baseline on all four PBMC datasets, by 0.05--0.26 macro-F1; on pancreas, where cluster annotation is already accurate, the cluster-level baseline is 0.02 higher (0.98 versus 0.96; \cref{tab:alternatives}).

Learning curves quantify how these models compare with supervised training. On 16 tasks, we compare the constructed models with models from the same family trained on 8--512 labels per class (\cref{fig:strength}a). Without examples or development feedback, Opus and Astra match or exceed models trained with at least 32 labels per class on 14 and 13 tasks, and at least 128 on 8 and 7 tasks, respectively. For example, Opus's splice-donor model reaches 0.951 AUROC, exceeding 0.936 for a supervised CNN from the same family trained on 512 labeled windows per class. Both agents' diabetes models reach 0.825 AUROC, above the logistic-regression reference (0.822) and within 0.004 of a 64-hidden-unit network from the same model family trained on all 100,000 training respondents (0.829; \cref{tab:app_ladder16}).

Development feedback further strengthens the models constructed by agents. With a budget of up to ten development evaluations ($N{=}10$), mean test performance exceeds the zero-feedback condition on 64 tasks for Opus and 60 for Astra, and the number of tasks at or above the trained reference increases to 24 and 25. Gains can be large: Opus improves from 0.57 to 0.93 macro-F1 on a 32-marker cytometry task and from 0.51 to 0.96 AUROC on a lung-nodule metabolomics task; \cref{sec:discussion} examines what feedback changes in the constructed models. On the 16 tasks with learning curves, each agent matches or exceeds every tested training budget, including full-data training, on four tasks. Opus's splice-donor and splice-acceptor models achieve 0.994 and 0.987 AUROC, exceeding the full-data CNN references trained on 26,000 labeled windows (0.986 and 0.977; \cref{app:initial}). Together, these results demonstrate that LLM agents can turn task specifications into strong, standalone biomedical predictors, with limited aggregate feedback improving performance across most tasks.

\begin{figure*}[t]
  \centering
\includegraphics[width=\textwidth]{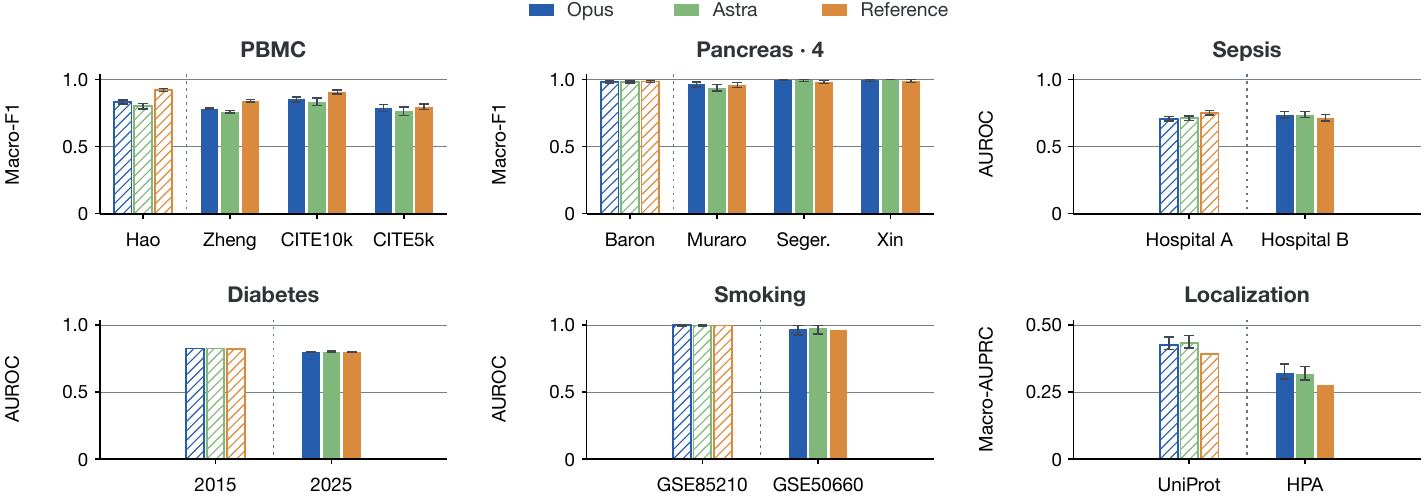}
  \caption{\textbf{Written programs transfer across datasets.} $N=0$ performance in six task families and ten source-to-target directions for Opus (blue), Astra (green) and references trained on source labels (orange). Hatched bars show held-out source data and solid bars external targets, on which programs are rebuilt from the target schema. Each family keeps its own metric; PBMC uses seven shared classes and pancreas four endocrine classes. Bars are means over three runs; whiskers are marginal 95\% bootstrap intervals where available.}
  \label{fig:transfer}
\end{figure*}

\subsection{Written programs transfer across datasets}
\label{sec:transfer}

The predictive value of written programs extends beyond the datasets for which they were constructed. We keep each $N{=}0$ construction program fixed and execute it with the target feature specification and predefined label mapping, generating a predictor for the new dataset without another agent session or target feedback. Across ten source-to-target directions covering six task families, Opus and Astra match or exceed a reference trained on source labels on seven and six targets, respectively (seven and seven when pancreas is scored on each target's full class set; \cref{fig:transfer,tab:app_transfer10}).

Cross-technology cell typing provides a clear example. Scoring all cell types present in each target, Opus's programs constructed for Baron inDrop cells achieve 0.922, 0.954 and 0.995 macro-F1 on Muraro, Segerstolpe and Xin~\citep{muraro2016single,segerstolpe2016single,xin2016rna}, above both logistic regression (0.823, 0.922 and 0.992) and fine-tuned Geneformer (0.824, 0.812 and 0.725) trained on Baron (\cref{app:transfer}). The complete source-by-target matrix of four PBMC datasets shows that this robustness is systematic. In none of the twelve transfer directions do written programs fall below 0.73 (Opus) and 0.76 (Astra) macro-F1, whereas source-trained logistic regression and fine-tuned Geneformer drop to 0.54 and 0.46 when the sequencing chemistry changes. Opus's programs retain 97\% of their source-dataset score on average, against 85\% and 86\% for the two trained models. Without a single source label, written programs average 0.79 and 0.81 macro-F1, above logistic regression (0.74) and on par with Geneformer (0.80), and they match or exceed logistic regression in nine of twelve directions; the remaining three all start from Hao, the largest source with 20,000 training cells from four donors (\cref{app:transfer}).

Transfer also extends across hospital populations and survey years. Sepsis programs constructed for hospital A achieve 0.737 and 0.739 AUROC in hospital B, compared with 0.715 for logistic regression and 0.728 for gradient boosting trained on A. A fixed-model ablation shows less dependence on the ICU-time feature: replacing it with its source-training median reduces target AUROC by less than 0.01 for either zero-feedback written model, versus 0.06 and 0.09 for the trained references (\cref{app:transfer}). The temporal evaluation includes BRFSS 2025~\citep{cdc2025brfss}, released after both LLMs' stated knowledge cutoffs. Programs constructed for the 2015 survey achieve 0.802 and 0.803 AUROC on the harmonized 2025 cohort, compared with 0.799 for logistic regression trained on 2015 data.

We next test whether aggregate feedback can direct model construction toward a particular population. In a controlled pancreas experiment, we hold the task specification and evaluation budget ($N{=}10$) fixed and vary only the population supplying development feedback. Relative to $N{=}0$, feedback from Baron increases Opus's mean fine-label macro-F1 on Baron by $0.007$, while decreasing it on Muraro and Segerstolpe by $0.051$ and $0.038$. Replacing that feedback with evaluations on Muraro and Segerstolpe reverses the mean pattern: their scores increase by $0.025$ and $0.030$, while Baron's decreases by $0.011$. Astra shows the same pattern (\cref{tab:feedback_population}). Thus, even aggregate feedback can guide construction toward the population supplying the evaluations, without exposing individual examples to the agent. BioWSP supports both cross-dataset reuse of frozen construction programs and population-specific adaptation through a small evaluation budget.
\subsection{Larger networks do not consistently improve written predictors}

\label{sec:capacity}

\begin{figure*}[t]
\centering
\includegraphics[width=0.90\textwidth]{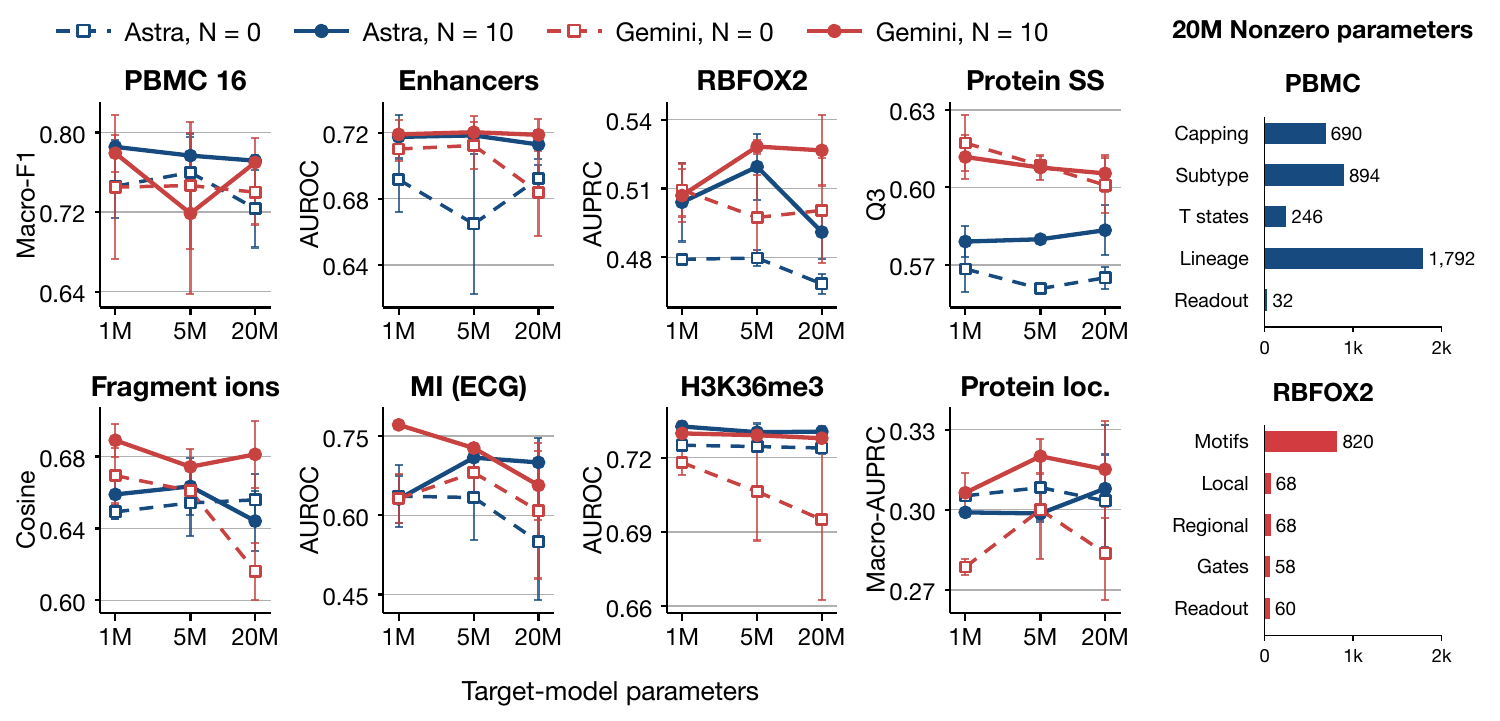}
\caption{\textbf{Weight-space programming at 1M, 5M and 20M parameters.} \textbf{Left:} Test performance of scaling network size with agent-written weights on eight tasks for Astra (deep blue) and Gemini (red). Points are means over three construction runs and error bars are their standard deviation. \textbf{Right:} Nonzero coefficients used by the displayed block and readout computations in two representative 20M-parameter models: Astra on PBMC ($N=0$) and Gemini on RBFOX2 ($N=10$), both construction run 1. Bars share a linear scale; stem and LayerNorm parameters and coefficients of inactive units are omitted.}
\label{fig:capacity}
\end{figure*}

We next test whether additional target-network capacity improves predictors constructed from knowledge. For eight tasks, we vary only network width to obtain 1M, 5M and 20M parameters, holding the data, input representation, depth, head and scoring fixed. The prescribed networks use residual blocks, layer normalization and GELU activations: an MLP for PBMC expression and dilated CNNs for sequences and signals. For each task, network size, and feedback budget ($N=0$ or $N=10$),
we repeat model construction in three separate agent sessions.

\paragraph{Agents compile biological computations into deep networks.}
GPT-6 Astra and Gemini each complete all \scCells{} runs across 48 conditions with valid, deterministic models; Claude Opus completes three tasks, with the remaining coverage limited by provider safeguards (\cref{app:capacity}). The agents set the network weights to implement biological rules
within the fixed residual architecture. For example, a 20M-parameter RBFOX2 model uses a shift register to expose local sequence patterns, detects motifs, and combines them with regional context in later residual blocks. Agents also use paired channels and constant anchors to stabilize layer normalization, and GELU pairs to implement linear maps. These constructions extend WSP beyond the compact architectures of the main evaluation.

\paragraph{Feedback improves predictions more consistently than width.}
\Cref{fig:capacity} shows no consistent predictive gain from width. In the 5M-to-20M comparison, mean test performance increases in only 6 of 16 task--budget conditions for Astra and 3 of 16 for Gemini. Neither agent has a condition in which all three construction runs improve (\cref{tab:app_rule}). We then compare $N=0$ with $N=10$ separately at 5M and 20M parameters. Allowing up to ten aggregate development evaluations increases mean test performance in 14 of the 16 task--size combinations for each agent. For both Astra and Gemini, development feedback therefore improves the written models in more comparisons than additional network width does.

\paragraph{Larger networks retain sparse parameterizations.}
A twenty-fold increase in available parameters raises the non-zero count by median matched factors of \nzRatioAstra{} for Astra and \nzRatioGem{} for Gemini. At 20M parameters, pooling the $N=0$ and $N=10$ runs, the median model contains only \nzAstraL{} and \nzGemL{} non-zero weights, respectively (\cref{app:capacity}). The available architecture thus expands much faster than its non-zero parameterization. Together, these results show that within the architectures and budgets tested, agents can implement explicit biological computations in large networks, yet additional parameter slots alone do not consistently improve their predictive value; aggregate feedback remains useful for refining the construction.

\section{Discussion}
\label{sec:discussion}

\begin{figure*}[t]
  \centering
  \includegraphics[width=\textwidth]{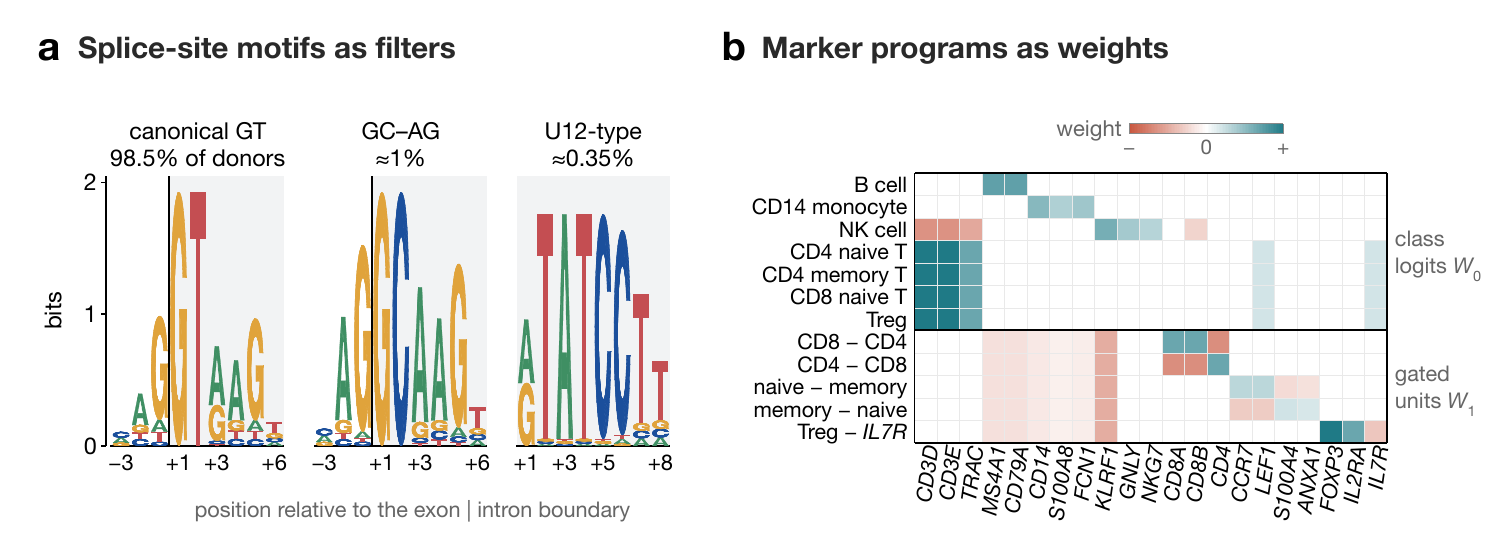}
  \caption{\textbf{From biological knowledge to interpretable weights.} (a) Splice-donor motifs encoded as convolutional filters by Opus ($N=10$, run 1), showing position-specific nucleotide probabilities and assigned prevalences for canonical GT, GC--AG, and U12-type donors. (b) Weights of a zero-feedback PBMC model by Opus ($N=0$, run 1) across 21 of 169 marker genes, showing linear class weights ($W_0$) and gated ReLU weights ($W_1$), each normalized by its maximum absolute value.}
  \label{fig:weights}
\end{figure*}

Our results suggest a practical role for WSP: constructing an explicit biological prior whose usefulness can be tested and whose assumptions can be revised.
The inspected programs also suggest concrete ways to construct that prior, spend a limited feedback budget, and retain useful structure when the prediction setting changes.

\paragraph{Written models provide reusable biological priors.}
The programs turn named determinants into executable computations: position-specific splice-site motif frequencies become log-odds convolutional filters, while lineage markers and contrasts become additive terms and gated units (\cref{fig:weights}a,b).
Inspecting the generated programs, we observe a recurring pattern: agents explicitly encode supporting evidence, competing evidence, and the scope of a rule. The PBMC program penalizes the NK score for T-specific markers and suppresses T-subtype units using evidence for other lineages.
This exposes both a proposed association and the conditions under which it should contribute.
When knowledge concerns marker positivity rather than a precise dose response, the Levine32 program uses two ReLU units to produce a bounded response,
$q(x)=\operatorname{clip}((x-\ell)/(u-\ell),0,1)$ for $u>\ell$.
This prevents one marker's contribution from growing without bound, while leaving its thresholds explicit.
Predictors with agent-written weights can also provide a useful starting point when training examples are scarce. On CITE-seq 10k, for example, Opus's zero-feedback model reaches $0.845$ macro-F1 before adaptation, whereas logistic regression trained on eight labels per class reaches $0.746$. We then freeze the written predictor $h(x)$ and fit $a\,h(x)+Wx+b$ using eight training labels per class, with an $L_2$ penalty on $W$ and $b$; regularization is selected on the development set for all methods. Macro-F1 rises from $0.845$ to $0.870$ (\cref{tab:app_prior}). Most of the lead over logistic regression therefore comes from the written prior, while the labels provide a smaller additional improvement. At this training budget, the adapted predictors exceed logistic regression by $0.12$--$0.18$ macro-F1 on four of six tasks; the gaps narrow as more training labels become available. These results motivate retaining the agent-written predictor during small-data adaptation and comparing against its frozen version to establish what the additional supervision contributes.

\paragraph{Feedback can resolve conventions and revise biological assumptions.}
Knowing the right biological rule is not enough when dataset-specific conventions remain ambiguous. Keeping these conventions separate from biological assumptions makes development feedback easier to diagnose.
In one splice-donor run, the canonical GT motif was present before feedback, achieving $0.945$ development AUROC.
Evaluations that located the window's coordinate convention raised this to $0.994$, before the minor motifs were added (\cref{tab:app_modes}).
This motivates checking feature and class mappings, units, strand, and position with synthetic diagnostic inputs before using development evaluations to resolve remaining uncertainty.
Such checks test the implementation, not its validity on biological populations.
Good ranking also need not imply a suitable decision threshold: after the coordinate correction, donor AUROC was $0.994$ but sensitivity was $0.637$.
Operating-point errors therefore merit a separate check before adding more predictive structure.

Feedback can also revise the direction of a biological prior.
In a lung-nodule metabolomics run, the initial program scored $0.517$ development AUROC.
The agent then evaluated seven biochemical groups separately, reversed several group directions, and combined them into a predictor reaching $0.869$ development and $0.968$ test AUROC.
Grouping makes the uncertain choices inspectable.
For standard binary AUROC, $\operatorname{AUROC}(-s)=1-\operatorname{AUROC}(s)$, so one isolated-group evaluation compares both score directions without a second query.
A final evaluation of the combined predictor remains necessary because informative groups may be redundant or interact through their relative weights.
These revisions can change prediction order and extend beyond probability calibration. More broadly, structuring uncertain features into testable modules turns a tight evaluation budget into targeted hypothesis testing rather than blind trial-and-error.

\paragraph{The population supplying feedback shapes the resulting predictor.}
It is important to note that aggregate reports carry population-specific information even when the agent sees no individual example.
With the pancreas task specification and evaluation budget fixed, feedback from Baron raises Opus's fine-label macro-F1 on Baron by $0.007$ but lowers it on Muraro and Segerstolpe by $0.051$ and $0.038$.
Replacing that feedback with Muraro and Segerstolpe evaluations reverses the mean pattern: $+0.025$ and $+0.030$ on those targets, and $-0.011$ on Baron; Astra shows the same directional pattern (\cref{tab:feedback_population}).
Thus, the feedback population is part of the model-construction specification. Therefore, a useful practice is to retain the zero-feedback construction as a transfer baseline, record which population and label distinctions motivated each revision, and evaluate revisions on independently held-out populations relevant to the intended use. Rebuilding a program preserves its specified rules; validation establishes whether those rules remain useful.

\section*{Limitations}
\label{sec:limitations}
Our evaluation covers selected biomedical tasks with explicit input and label specifications and prescribed model families. Some tasks share cohorts or label sets, and applicability to poorly characterized biology remains uncertain. Comparisons with supervised references and label-equivalent estimates are specific to the evaluated models and training settings.

Transfer advantages depend on the source population and were assessed on selected source–target pairs. The eight-task scaling study leaves open whether other architectures or construction strategies would benefit from additional capacity. Program inspection and feedback trajectories illustrate selected constructions; we did not do detailed ablation studies isolating each component’s predictive contribution.

\section*{Ethical considerations}
\label{sec:ethics}

BioWSP and the models it produces are intended solely for research. These models have not been validated for clinical deployment and should not be used for diagnosis, treatment, or patient management. Performance on research benchmarks does not establish clinical safety or utility.

\section*{Acknowledgments}
\label{sec:acknowledgments}

This work was supported by OpenRefinery (https://openrefinery.ai/). We thank Prof. Zhaolei Zhang for his helpful feedback.

\bibliography{main}

\begin{thebibliography}{136}
\providecommand{\natexlab}[1]{#1}

\bibitem[{{10x Genomics}(2018)}]{10x2019pbmc10k}
{10x Genomics}. 2018.
\newblock \href {https://www.10xgenomics.com/datasets/10-k-pbm-cs-from-a-healthy-donor-gene-expression-and-cell-surface-protein-3-standard-3-0-0} {10k {PBMC}s from a healthy donor - gene expression with a panel of {TotalSeq\texttrademark{}-B} antibodies}.
\newblock Dataset, Cell Ranger 3.0.0.

\bibitem[{{10x Genomics}(2019)}]{10x2019pbmc5k}
{10x Genomics}. 2019.
\newblock \href {https://www.10xgenomics.com/datasets/5-k-peripheral-blood-mononuclear-cells-pbm-cs-from-a-healthy-donor-with-cell-surface-proteins-v-3-chemistry-3-1-standard-3-0-2} {5k peripheral blood mononuclear cells ({PBMC}s) from a healthy donor with a panel of {TotalSeq\texttrademark{}-B} antibodies ({v3} chemistry)}.
\newblock Dataset, Cell Ranger 3.0.2.

\bibitem[{Alb{\'{o}}niga et~al.(2025)Alb{\'{o}}niga, Cubiella, Bujanda, Aspichueta, Blanco, Lanza, Alonso, and Falc{\'{o}}n-P{\'{e}}rez}]{alboniga2025metabolic}
Oihane~E. Alb{\'{o}}niga, Joaqu{\'{i}}n Cubiella, Luis Bujanda, Patricia Aspichueta, Mar{\'{i}}a~Encarnaci{\'{o}}n Blanco, Borja Lanza, Cristina Alonso, and Juan~Manuel Falc{\'{o}}n-P{\'{e}}rez. 2025.
\newblock \href {https://doi.org/10.3390/cancers17142339} {Metabolic signature in combination with fecal immunochemical test as a non-invasive tool for advanced colorectal neoplasia diagnosis}.
\newblock \emph{Cancers}, 17(14):2339.

\bibitem[{Amosy et~al.(2024)Amosy, Volk, Shapira, Ben-David, Reichart, and Chechik}]{amosy2024text2model}
Ohad Amosy, Tomer Volk, Eilam Shapira, Eyal Ben-David, Roi Reichart, and Gal Chechik. 2024.
\newblock \href {https://doi.org/10.18653/v1/2024.findings-emnlp.8} {{Text2Model}: Text-based model induction for zero-shot image classification}.
\newblock In \emph{Findings of the Association for Computational Linguistics: EMNLP 2024}, pages 155--172.

\bibitem[{Ba et~al.(2016)Ba, Kiros, and Hinton}]{ba2016layernormalization}
Jimmy~Lei Ba, Jamie~Ryan Kiros, and Geoffrey~E. Hinton. 2016.
\newblock \href {https://doi.org/10.48550/arXiv.1607.06450} {Layer normalization}.
\newblock \emph{Preprint}, arXiv:1607.06450.

\bibitem[{Bai et~al.(2026)Bai, Hu, Zhang, Peng, Peng, Li, Zhu, Xie, Zhang, and Min}]{bai2026gastric}
Liyi Bai, Fayong Hu, Weiqin Zhang, Huanqin Peng, Haowen Peng, Huan Li, Xu~Zhu, Yibin Xie, Shutian Zhang, and Li~Min. 2026.
\newblock \href {https://doi.org/10.1038/s41467-026-72983-8} {Multi-phase hybrid metabolomics framework identifies clinically applicable plasma signatures for early detection of gastric cancer}.
\newblock \emph{Nature Communications}, 17(1):6372.

\bibitem[{Bang et~al.(2009)Bang, Edwards, Bomback, Ballantyne, Brillon, Callahan, Teutsch, Mushlin, and Kern}]{bang2009development}
Heejung Bang, Alison~M. Edwards, Andrew~S. Bomback, Christie~M. Ballantyne, David Brillon, Mark~A. Callahan, Steven~M. Teutsch, Alvin~I. Mushlin, and Lisa~M. Kern. 2009.
\newblock \href {https://doi.org/10.7326/0003-4819-151-11-200912010-00005} {Development and validation of a patient self-assessment score for diabetes risk}.
\newblock \emph{Annals of Internal Medicine}, 151(11):775--783.

\bibitem[{Baron et~al.(2016)Baron, Veres, Wolock, Faust, Gaujoux, Vetere, Ryu, Wagner, Shen-Orr, Klein, Melton, and Yanai}]{baron2016single}
Maayan Baron, Adrian Veres, Samuel~L. Wolock, Aubrey~L. Faust, Renaud Gaujoux, Amedeo Vetere, Jennifer~Hyoje Ryu, Bridget~K. Wagner, Shai~S. Shen-Orr, Allon~M. Klein, Douglas~A. Melton, and Itai Yanai. 2016.
\newblock \href {https://doi.org/10.1016/j.cels.2016.08.011} {A single-cell transcriptomic map of the human and mouse pancreas reveals inter- and intra-cell population structure}.
\newblock \emph{Cell Systems}, 3(4):346--360.e4.

\bibitem[{Bedogni et~al.(2006)Bedogni, Bellentani, Miglioli, Masutti, Passalacqua, Castiglione, and Tiribelli}]{bedogni2006fli}
Giorgio Bedogni, Stefano Bellentani, Lucia Miglioli, Flora Masutti, Marilena Passalacqua, Anna Castiglione, and Claudio Tiribelli. 2006.
\newblock \href {https://doi.org/10.1186/1471-230x-6-33} {The fatty liver index: a simple and accurate predictor of hepatic steatosis in the general population}.
\newblock \emph{BMC Gastroenterology}, 6(1):33.

\bibitem[{Bell et~al.(2020)Bell, Mello, Nemesh, Brumbaugh, Wysoker, and McCarroll}]{bell2020meiosis}
Avery~Davis Bell, Curtis~J. Mello, James Nemesh, Sara~A. Brumbaugh, Alec Wysoker, and Steven~A. McCarroll. 2020.
\newblock \href {https://doi.org/10.1038/s41586-020-2347-0} {Insights into variation in meiosis from 31,228 human sperm genomes}.
\newblock \emph{Nature}, 583(7815):259--264.

\bibitem[{Bodenmiller et~al.(2012)Bodenmiller, Zunder, Finck, Chen, Savig, Bruggner, Simonds, Bendall, Sachs, Krutzik, and Nolan}]{bodenmiller2012multiplexed}
Bernd Bodenmiller, Eli~R. Zunder, Rachel Finck, Tiffany~J. Chen, Erica~S. Savig, Robert~V. Bruggner, Erin~F. Simonds, Sean~C. Bendall, Karen Sachs, Peter~O. Krutzik, and Garry~P. Nolan. 2012.
\newblock \href {https://doi.org/10.1038/nbt.2317} {Multiplexed mass cytometry profiling of cellular states perturbed by small-molecule regulators}.
\newblock \emph{Nature Biotechnology}, 30(9):858--867.

\bibitem[{Burge and Karlin(1997)}]{burge1997prediction}
Chris Burge and Samuel Karlin. 1997.
\newblock \href {https://doi.org/10.1006/jmbi.1997.0951} {Prediction of complete gene structures in human genomic {DNA}}.
\newblock \emph{Journal of Molecular Biology}, 268(1):78--94.

\bibitem[{Byrska-Bishop et~al.(2022)Byrska-Bishop, Evani, Zhao, Basile, Abel, Regier, Corvelo, Clarke, Musunuri, Nagulapalli et~al.}]{byrskabishop2022genomes}
Marta Byrska-Bishop, Uday~S. Evani, Xuefang Zhao, Anna~O. Basile, Haley~J. Abel, Allison~A. Regier, Andr{\'{e}} Corvelo, Wayne~E. Clarke, Rajeeva Musunuri, Kshithija Nagulapalli, et~al. 2022.
\newblock \href {https://doi.org/10.1016/j.cell.2022.08.004} {{High-coverage whole-genome sequencing of the expanded 1000 Genomes Project cohort including 602 trios}}.
\newblock \emph{Cell}, 185(18):3426--3440.e19.

\bibitem[{Cacheiro et~al.(2020)Cacheiro, Mu{\~{n}}oz-Fuentes, Murray, Dickinson, Bucan, Nutter, Peterson, Haselimashhadi, Flenniken, Morgan et~al.}]{cacheiro2020essentiality}
Pilar Cacheiro, Violeta Mu{\~{n}}oz-Fuentes, Stephen~A. Murray, Mary~E. Dickinson, Maja Bucan, Lauryl M.~J. Nutter, Kevin~A. Peterson, Hamed Haselimashhadi, Ann~M. Flenniken, Hugh Morgan, et~al. 2020.
\newblock \href {https://doi.org/10.1038/s41467-020-14284-2} {Human and mouse essentiality screens as a resource for disease gene discovery}.
\newblock \emph{Nature Communications}, 11(1):655.

\bibitem[{Capstick et~al.(2025)Capstick, Krishnan, and Barnaghi}]{capstick2025autoelicit}
Alexander Capstick, Rahul Krishnan, and Payam Barnaghi. 2025.
\newblock \href {https://proceedings.mlr.press/v267/capstick25a.html} {{AutoElicit}: Using large language models for expert prior elicitation in predictive modelling}.
\newblock In \emph{Proceedings of the 42nd International Conference on Machine Learning}, volume 267 of \emph{Proceedings of Machine Learning Research}, pages 6746--6777. PMLR.

\bibitem[{{Centers for Disease Control and Prevention}(2015)}]{cdc2015brfss}
{Centers for Disease Control and Prevention}. 2015.
\newblock \href {https://www.cdc.gov/brfss/annual_data/annual_2015.html} {Behavioral {R}isk {F}actor {S}urveillance {S}ystem survey data, 2015}.
\newblock U.S. Department of Health and Human Services, Atlanta.

\bibitem[{{Centers for Disease Control and Prevention}(2025)}]{cdc2025brfss}
{Centers for Disease Control and Prevention}. 2025.
\newblock \href {https://www.cdc.gov/brfss/annual_data/annual_2025.html} {Behavioral {R}isk {F}actor {S}urveillance {S}ystem survey data, 2025}.
\newblock U.S. Department of Health and Human Services, Atlanta.
\newblock 2025 survey; data files released August 2026.

\bibitem[{Cerezo et~al.(2025)Cerezo, Sollis, Ji, Lewis, Abid, Bircan, Hall, Hayhurst, John, Mosaku et~al.}]{cerezo2025gwascatalog}
Maria Cerezo, Elliot Sollis, Yue Ji, Elizabeth Lewis, Ala Abid, Karatu{\u{g}}~Ozan Bircan, Peggy Hall, James Hayhurst, Sajo John, Abayomi Mosaku, et~al. 2025.
\newblock \href {https://doi.org/10.1093/nar/gkae1070} {{The NHGRI-EBI GWAS Catalog: standards for reusability, sustainability and diversity}}.
\newblock \emph{Nucleic Acids Research}, 53(D1):D998--D1005.

\bibitem[{Charakorn et~al.(2025)Charakorn, Cetin, Tang, and Lange}]{charakorn2025texttolora}
Rujikorn Charakorn, Edoardo Cetin, Yujin Tang, and Robert~Tjarko Lange. 2025.
\newblock \href {https://proceedings.mlr.press/v267/charakorn25a.html} {Text-to-{LoRA}: Instant transformer adaption}.
\newblock In \emph{Proceedings of the 42nd International Conference on Machine Learning}, volume 267 of \emph{Proceedings of Machine Learning Research}, pages 7485--7514. PMLR.

\bibitem[{Choi et~al.(2022)Choi, Cundy, Srivastava, and Ermon}]{choi2022lmpriors}
Kristy Choi, Chris Cundy, Sanjari Srivastava, and Stefano Ermon. 2022.
\newblock \href {https://doi.org/10.48550/arXiv.2210.12530} {{LMPriors}: Pre-trained language models as task-specific priors}.
\newblock \emph{Preprint}, arXiv:2210.12530.

\bibitem[{Chong et~al.(2019)Chong, Insigne, Yao, Burghard, Wang, Hsiao, Jones, Goodman, Xiao, and Kosuri}]{chong2019mfass}
Rockie Chong, Kimberly~D. Insigne, David Yao, Christina~P. Burghard, Jeffrey Wang, Yun-Hua~E. Hsiao, Eric~M. Jones, Daniel~B. Goodman, Xinshu Xiao, and Sriram Kosuri. 2019.
\newblock \href {https://doi.org/10.1016/j.molcel.2018.10.037} {A multiplexed assay for exon recognition reveals that an unappreciated fraction of rare genetic variants cause large-effect splicing disruptions}.
\newblock \emph{Molecular Cell}, 73(1):183--194.e8.

\bibitem[{Cuff and Barton(1999)}]{cuff1999secondary}
James~A. Cuff and Geoffrey~J. Barton. 1999.
\newblock \href {https://doi.org/10.1002/(sici)1097-0134(19990301)34:4<508::aid-prot10>3.0.co;2-4} {{Evaluation and improvement of multiple sequence methods for protein secondary structure prediction}}.
\newblock \emph{Proteins: Structure, Function, and Genetics}, 34(4):508--519.

\bibitem[{Cui et~al.(2024)Cui, Wang, Maan, Pang, Luo, Duan, and Wang}]{cui2024scgpt}
Haotian Cui, Chloe Wang, Hassaan Maan, Kuan Pang, Fengning Luo, Nan Duan, and Bo~Wang. 2024.
\newblock \href {https://doi.org/10.1038/s41592-024-02201-0} {{scGPT}: toward building a foundation model for single-cell multi-omics using generative {AI}}.
\newblock \emph{Nature Methods}, 21(8):1470--1480.

\bibitem[{Curtis et~al.(2012)Curtis, Shah, Chin, Turashvili, Rueda, Dunning, Speed, Lynch, Samarajiwa, Yuan et~al.}]{curtis2012metabric}
Christina Curtis, Sohrab~P. Shah, Suet-Feung Chin, Gulisa Turashvili, Oscar~M. Rueda, Mark~J. Dunning, Doug Speed, Andy~G. Lynch, Shamith Samarajiwa, Yinyin Yuan, et~al. 2012.
\newblock \href {https://doi.org/10.1038/nature10983} {{The genomic and transcriptomic architecture of 2,000 breast tumours reveals novel subgroups}}.
\newblock \emph{Nature}, 486(7403):346--352.

\bibitem[{Dalla-Torre et~al.(2025)Dalla-Torre, Gonzalez, Mendoza-Revilla, Lopez~Carranza, Grzywaczewski, Oteri, Dallago, Trop, de~Almeida, Sirelkhatim, Richard, Skwark, Beguir, Lopez, and Pierrot}]{dallatorre2024nucleotide}
Hugo Dalla-Torre, Liam Gonzalez, Javier Mendoza-Revilla, Nicolas Lopez~Carranza, Adam~Henryk Grzywaczewski, Francesco Oteri, Christian Dallago, Evan Trop, Bernardo~P. de~Almeida, Hassan Sirelkhatim, Guillaume Richard, Marcin Skwark, Karim Beguir, Marie Lopez, and Thomas Pierrot. 2025.
\newblock \href {https://doi.org/10.1038/s41592-024-02523-z} {Nucleotide {T}ransformer: building and evaluating robust foundation models for human genomics}.
\newblock \emph{Nature Methods}, 22(2):287--297.

\bibitem[{{Del Conte} et~al.(2023){Del Conte}, Mehdiabadi, Bouhraoua, Monzon, Tosatto, and Piovesan}]{caid2023round2}
Alessio {Del Conte}, Mahta Mehdiabadi, Adel Bouhraoua, Alexander~Miguel Monzon, Silvio C.~E. Tosatto, and Damiano Piovesan. 2023.
\newblock \href {https://doi.org/10.1002/prot.26582} {{Critical assessment of protein intrinsic disorder prediction (CAID) - Results of round 2}}.
\newblock \emph{Proteins: Structure, Function, and Bioinformatics}, 91(12):1925--1934.

\bibitem[{Delaney(2004)}]{delaney2004esol}
John~S. Delaney. 2004.
\newblock \href {https://doi.org/10.1021/ci034243x} {{ESOL}: estimating aqueous solubility directly from molecular structure}.
\newblock \emph{Journal of Chemical Information and Computer Sciences}, 44(3):1000--1005.

\bibitem[{Dom{\'\i}nguez~Conde et~al.(2022)Dom{\'\i}nguez~Conde, Xu, Jarvis, Rainbow, Wells, Gomes, Howlett, Suchanek, Polanski, King et~al.}]{dominguezconde2022cross}
C.~Dom{\'\i}nguez~Conde, C.~Xu, L.~B. Jarvis, D.~B. Rainbow, S.~B. Wells, T.~Gomes, S.~K. Howlett, O.~Suchanek, K.~Polanski, H.~W. King, et~al. 2022.
\newblock \href {https://doi.org/10.1126/science.abl5197} {Cross-tissue immune cell analysis reveals tissue-specific features in humans}.
\newblock \emph{Science}, 376(6594):eabl5197.

\bibitem[{Dreos et~al.(2015)Dreos, Ambrosini, P{\'e}rier, and Bucher}]{dreos2015epd}
Ren{\'e} Dreos, Giovanna Ambrosini, Rouayda~Cavin P{\'e}rier, and Philipp Bucher. 2015.
\newblock \href {https://doi.org/10.1093/nar/gku1111} {The {E}ukaryotic {P}romoter {D}atabase: expansion of {EPDnew} and new promoter analysis tools}.
\newblock \emph{Nucleic Acids Research}, 43(D1):D92--D96.

\bibitem[{Drozdetskiy et~al.(2015)Drozdetskiy, Cole, Procter, and Barton}]{drozdetskiy2015jpred4}
Alexey Drozdetskiy, Christian Cole, James Procter, and Geoffrey~J. Barton. 2015.
\newblock \href {https://doi.org/10.1093/nar/gkv332} {{JPred4: a protein secondary structure prediction server}}.
\newblock \emph{Nucleic Acids Research}, 43(W1):W389--W394.

\bibitem[{Dwivedi et~al.(2008)Dwivedi, Spicer, Harder, Antonovici, Ens, Standing, Wilkins, and Krokhin}]{dwivedi2008retention}
Ravi~C. Dwivedi, Vic Spicer, Michael Harder, Mihaela Antonovici, Werner Ens, Kenneth~G. Standing, John~A. Wilkins, and Oleg~V. Krokhin. 2008.
\newblock \href {https://doi.org/10.1021/ac800984n} {Practical implementation of {2D HPLC} scheme with accurate peptide retention prediction in both dimensions for high-throughput bottom-up proteomics}.
\newblock \emph{Analytical Chemistry}, 80(18):7036--7042.

\bibitem[{Eisner et~al.(2011)Eisner, Stretch, Eastman, Xia, Hau, Damaraju, Greiner, Wishart, and Baracos}]{eisner2011cachexia}
Roman Eisner, Cynthia Stretch, Thomas Eastman, Jianguo Xia, David Hau, Sambasivarao Damaraju, Russell Greiner, David~S. Wishart, and Vickie~E. Baracos. 2011.
\newblock \href {https://doi.org/10.1007/s11306-010-0232-9} {Learning to predict cancer-associated skeletal muscle wasting from {$^{1}$H-NMR} profiles of urinary metabolites}.
\newblock \emph{Metabolomics}, 7(1):25--34.

\bibitem[{Frenkel-Toledo et~al.(2005)Frenkel-Toledo, Giladi, Peretz, Herman, Gruendlinger, and Hausdorff}]{frenkeltoledo2005treadmill}
Silvi Frenkel-Toledo, Nir Giladi, Chava Peretz, Talia Herman, Leor Gruendlinger, and Jeffrey~M. Hausdorff. 2005.
\newblock \href {https://doi.org/10.1002/mds.20507} {{Treadmill walking as an external pacemaker to improve gait rhythm and stability in Parkinson's disease}}.
\newblock \emph{Movement Disorders}, 20(9):1109--1114.

\bibitem[{Fu et~al.(2026)Fu, Chen, Liu, Li, Feng, Wang, Li, Zhang, Ma, Wang, Gu, Zhang, and Lu}]{fu2026glycomics}
Bin Fu, Jierong Chen, Xuejiao Liu, Jiale Li, Xisong Feng, Jun Wang, Yueyue Li, Yuxiao Zhang, Jianhong Ma, Yunxia Wang, Bing Gu, Ying Zhang, and Haojie Lu. 2026.
\newblock \href {https://doi.org/10.1038/s41467-026-68579-x} {Large-scale serum {N}-glycomics tracks {N}-glycosylation dynamics in hepatocellular carcinoma progression and enables early diagnosis}.
\newblock \emph{Nature Communications}, 17(1):1885.

\bibitem[{Gao et~al.(2025)Gao, Zhu, Sui, Kong, Aldogom, Huang, Noori, Shamji, Parvataneni, Tsiligkaridis, and Zitnik}]{tooluniverse2025}
Shanghua Gao, Richard Zhu, Pengwei Sui, Zhenglun Kong, Sufian Aldogom, Yepeng Huang, Ayush Noori, Reza Shamji, Krishna Parvataneni, Theodoros Tsiligkaridis, and Marinka Zitnik. 2025.
\newblock \href {https://doi.org/10.48550/arXiv.2509.23426} {{ToolUniverse}: An open platform for democratizing {AI} scientists}.
\newblock \emph{Preprint}, arXiv:2509.23426.

\bibitem[{Gessulat et~al.(2019)Gessulat, Schmidt, Zolg, Samaras, Schnatbaum, Zerweck, Knaute, Rechenberger, Delanghe, Huhmer, Reimer, Ehrlich, Aiche, Kuster, and Wilhelm}]{gessulat2019prosit}
Siegfried Gessulat, Tobias Schmidt, Daniel~Paul Zolg, Patroklos Samaras, Karsten Schnatbaum, Johannes Zerweck, Tobias Knaute, Julia Rechenberger, Bernard Delanghe, Andreas Huhmer, Ulf Reimer, Hans-Christian Ehrlich, Stephan Aiche, Bernhard Kuster, and Mathias Wilhelm. 2019.
\newblock \href {https://doi.org/10.1038/s41592-019-0426-7} {Prosit: proteome-wide prediction of peptide tandem mass spectra by deep learning}.
\newblock \emph{Nature Methods}, 16(6):509--518.

\bibitem[{Goldberger et~al.(2000)Goldberger, Amaral, Glass, Hausdorff, Ivanov, Mark, Mietus, Moody, Peng, and Stanley}]{goldberger2000physionet}
Ary~L. Goldberger, Luis A.~N. Amaral, Leon Glass, Jeffrey~M. Hausdorff, Plamen~Ch. Ivanov, Roger~G. Mark, Joseph~E. Mietus, George~B. Moody, Chung-Kang Peng, and H.~Eugene Stanley. 2000.
\newblock \href {https://doi.org/10.1161/01.CIR.101.23.e215} {{PhysioBank}, {PhysioToolkit}, and {PhysioNet}: components of a new research resource for complex physiologic signals}.
\newblock \emph{Circulation}, 101(23):e215--e220.

\bibitem[{Gupta et~al.(2020)Gupta, Kim, Bakshi, Cunningham, Davis, Lazaridis, Nelson, Chia, and Sung}]{gupta2020gmhi}
Vinod~K. Gupta, Minsuk Kim, Utpal Bakshi, Kevin~Y. Cunningham, John~M. Davis, III, Konstantinos~N. Lazaridis, Heidi Nelson, Nicholas Chia, and Jaeyun Sung. 2020.
\newblock \href {https://doi.org/10.1038/s41467-020-18476-8} {{A predictive index for health status using species-level gut microbiome profiling}}.
\newblock \emph{Nature Communications}, 11(1):4635.

\bibitem[{Guttag(2010)}]{guttag2010chbmit}
John Guttag. 2010.
\newblock \href {https://doi.org/10.13026/C2K01R} {{CHB-MIT Scalp EEG Database}}.
\newblock PhysioNet dataset.
\newblock Version 1.0.0.

\bibitem[{Ha et~al.(2017)Ha, Dai, and Le}]{ha2017hypernetworks}
David Ha, Andrew~M. Dai, and Quoc~V. Le. 2017.
\newblock \href {https://openreview.net/forum?id=rkpACe1lx} {{HyperNetworks}}.
\newblock In \emph{International Conference on Learning Representations}.

\bibitem[{Han et~al.(2024)Han, Yoon, Arik, and Pfister}]{han2024featllm}
Sungwon Han, Jinsung Yoon, Sercan~O Arik, and Tomas Pfister. 2024.
\newblock \href {https://proceedings.mlr.press/v235/han24f.html} {Large language models can automatically engineer features for few-shot tabular learning}.
\newblock In \emph{Proceedings of the 41st International Conference on Machine Learning}, volume 235 of \emph{Proceedings of Machine Learning Research}, pages 17454--17479. PMLR.

\bibitem[{Hao et~al.(2021)Hao, Hao, Andersen-Nissen, Mauck, Zheng, Butler, Lee, Wilk, Darby, Zager et~al.}]{hao2021integrated}
Yuhan Hao, Stephanie Hao, Erica Andersen-Nissen, William~M. Mauck, Shiwei Zheng, Andrew Butler, Maddie~J. Lee, Aaron~J. Wilk, Charlotte Darby, Michael Zager, et~al. 2021.
\newblock \href {https://doi.org/10.1016/j.cell.2021.04.048} {Integrated analysis of multimodal single-cell data}.
\newblock \emph{Cell}, 184(13):3573--3587.e29.

\bibitem[{Hausdorff(2008)}]{hausdorff2008gait}
Jeffrey Hausdorff. 2008.
\newblock \href {https://doi.org/10.13026/C24H3N} {{Gait in Parkinson's Disease}}.
\newblock PhysioNet dataset.
\newblock Version 1.0.0.

\bibitem[{Hausdorff et~al.(2007)Hausdorff, Lowenthal, Herman, Gruendlinger, Peretz, and Giladi}]{hausdorff2007rhythmic}
Jeffrey~M. Hausdorff, Justine Lowenthal, Talia Herman, Leor Gruendlinger, Chava Peretz, and Nir Giladi. 2007.
\newblock \href {https://doi.org/10.1111/j.1460-9568.2007.05810.x} {{Rhythmic auditory stimulation modulates gait variability in Parkinson's disease}}.
\newblock \emph{European Journal of Neuroscience}, 26(8):2369--2375.

\bibitem[{Hendrycks and Gimpel(2016)}]{hendrycks2016gelu}
Dan Hendrycks and Kevin Gimpel. 2016.
\newblock \href {https://doi.org/10.48550/arXiv.1606.08415} {Gaussian error linear units ({GELUs})}.
\newblock \emph{Preprint}, arXiv:1606.08415.

\bibitem[{Hou and Ji(2024)}]{hou2024gptcelltype}
Wenpin Hou and Zhicheng Ji. 2024.
\newblock \href {https://doi.org/10.1038/s41592-024-02235-4} {Assessing {GPT-4} for cell type annotation in single-cell {RNA-seq} analysis}.
\newblock \emph{Nature Methods}, 21(8):1462--1465.

\bibitem[{Hu et~al.(2022)Hu, Shen, Wallis, Allen-Zhu, Li, Wang, Wang, and Chen}]{hu2022lora}
Edward~J. Hu, Yelong Shen, Phillip Wallis, Zeyuan Allen-Zhu, Yuanzhi Li, Shean Wang, Lu~Wang, and Weizhu Chen. 2022.
\newblock \href {https://openreview.net/forum?id=nZeVKeeFYf9} {{LoRA}: Low-rank adaptation of large language models}.
\newblock In \emph{International Conference on Learning Representations (ICLR)}.

\bibitem[{Huang et~al.(2026)Huang, Zhang, Wang, Qu, Lu, Li, Roohani, Qiu, Cao, Li et~al.}]{huang2026biomni}
Kexin Huang, Serena Zhang, Hanchen Wang, Yuanhao Qu, Yingzhou Lu, Ryan Li, Yusuf Roohani, Lin Qiu, Shiyi Cao, Gavin Li, et~al. 2026.
\newblock \href {https://doi.org/10.1126/science.adz4351} {Autonomous biomedical research with an artificial intelligence agent}.
\newblock \emph{Science}, 393(6813):eadz4351.

\bibitem[{Ianevski et~al.(2022)Ianevski, Giri, and Aittokallio}]{ianevski2022fully}
Aleksandr Ianevski, Anil~K. Giri, and Tero Aittokallio. 2022.
\newblock \href {https://doi.org/10.1038/s41467-022-28803-w} {Fully-automated and ultra-fast cell-type identification using specific marker combinations from single-cell transcriptomic data}.
\newblock \emph{Nature Communications}, 13(1):1246.

\bibitem[{Jankauskait{\.{e}} et~al.(2019)Jankauskait{\.{e}}, Jim{\'{e}}nez-Garc{\'{i}}a, Dapk{\={u}}nas, Fern{\'{a}}ndez-Recio, and Moal}]{jankauskaite2019skempi}
Justina Jankauskait{\.{e}}, Brian Jim{\'{e}}nez-Garc{\'{i}}a, Justas Dapk{\={u}}nas, Juan Fern{\'{a}}ndez-Recio, and Iain~H Moal. 2019.
\newblock \href {https://doi.org/10.1093/bioinformatics/bty635} {{SKEMPI 2.0: an updated benchmark of changes in protein--protein binding energy, kinetics and thermodynamics upon mutation}}.
\newblock \emph{Bioinformatics}, 35(3):462--469.

\bibitem[{Javierre et~al.(2016)Javierre, Burren, Wilder, Kreuzhuber, Hill, Sewitz, Cairns, Wingett, V{\'a}rnai, Thiecke et~al.}]{javierre2016lineage}
Biola~M. Javierre, Oliver~S. Burren, Steven~P. Wilder, Roman Kreuzhuber, Steven~M. Hill, Sven Sewitz, Jonathan Cairns, Steven~W. Wingett, Csilla V{\'a}rnai, Michiel~J. Thiecke, et~al. 2016.
\newblock \href {https://doi.org/10.1016/j.cell.2016.09.037} {Lineage-specific genome architecture links enhancers and non-coding disease variants to target gene promoters}.
\newblock \emph{Cell}, 167(5):1369--1384.e19.

\bibitem[{Johansson et~al.(2013)Johansson, Enroth, and Gyllensten}]{johansson2013aging}
{\AA}sa Johansson, Stefan Enroth, and Ulf Gyllensten. 2013.
\newblock \href {https://doi.org/10.1371/journal.pone.0067378} {Continuous aging of the human {DNA} methylome throughout the human lifespan}.
\newblock \emph{PLoS ONE}, 8(6):e67378.

\bibitem[{Karczewski et~al.(2025)Karczewski, Gupta, Kanai, Lu, Tsuo, Wang, Walters, Turley, Callier, Shah et~al.}]{karczewski2025panuk}
Konrad~J. Karczewski, Rahul Gupta, Masahiro Kanai, Wenhan Lu, Kristin Tsuo, Ying Wang, Raymond~K. Walters, Patrick Turley, Shawneequa Callier, Nirav~N. Shah, et~al. 2025.
\newblock \href {https://doi.org/10.1038/s41588-025-02335-7} {{Pan-UK Biobank genome-wide association analyses enhance discovery and resolution of ancestry-enriched effects}}.
\newblock \emph{Nature Genetics}, 57(10):2408--2417.

\bibitem[{Kemp et~al.(2000)Kemp, Zwinderman, Tuk, Kamphuisen, and Oberye}]{kemp2000sleep}
B.~Kemp, A.H. Zwinderman, B.~Tuk, H.A.C. Kamphuisen, and J.J.L. Oberye. 2000.
\newblock \href {https://doi.org/10.1109/10.867928} {{Analysis of a sleep-dependent neuronal feedback loop: the slow-wave microcontinuity of the EEG}}.
\newblock \emph{IEEE Transactions on Biomedical Engineering}, 47(9):1185--1194.

\bibitem[{Kemp(2013)}]{kemp2013sleepedfdataset}
Bob Kemp. 2013.
\newblock \href {https://doi.org/10.13026/C2X676} {{Sleep-EDF Database Expanded}}.
\newblock PhysioNet dataset.
\newblock Version 1.0.0.

\bibitem[{{Le Gall} et~al.(1984){Le Gall}, Loirat, Alperovitch, Glaser, Granthil, Mathieu, Mercier, Thomas, and Villers}]{legall1984saps}
J.~R. {Le Gall}, P.~Loirat, A.~Alperovitch, P.~Glaser, C.~Granthil, D.~Mathieu, P.~Mercier, R.~Thomas, and D.~Villers. 1984.
\newblock \href {https://doi.org/10.1097/00003246-198411000-00012} {{A simplified acute physiology score for ICU patients}}.
\newblock \emph{Critical Care Medicine}, 12(11):975--977.

\bibitem[{Levine et~al.(2015)Levine, Simonds, Bendall, Davis, Amir, Tadmor, Litvin, Fienberg, Jager, Zunder, Finck, Gedman, Radtke, Downing, Pe'er, and Nolan}]{levine2015phenotypic}
Jacob~H. Levine, Erin~F. Simonds, Sean~C. Bendall, Kara~L. Davis, El-ad~D. Amir, Michelle~D. Tadmor, Oren Litvin, Harris~G. Fienberg, Astraea Jager, Eli~R. Zunder, Rachel Finck, Amanda~L. Gedman, Ina Radtke, James~R. Downing, Dana Pe'er, and Garry~P. Nolan. 2015.
\newblock \href {https://doi.org/10.1016/j.cell.2015.05.047} {Data-driven phenotypic dissection of {AML} reveals progenitor-like cells that correlate with prognosis}.
\newblock \emph{Cell}, 162(1):184--197.

\bibitem[{Li et~al.(2026)Li, Li, Zhao, Zhang, Zhang, Xu, Zang, Leung, and Li}]{li2026weightloop}
Mengran Li, Bo~Li, Weijing Zhao, Chengyang Zhang, Boyu Zhang, Jinfeng Xu, Zelin Zang, Victor C.~M. Leung, and Stan~Z. Li. 2026.
\newblock \href {https://doi.org/10.48550/arXiv.2611.07319} {{WeightLoop}: Weight-space programming with experimental feedback}.
\newblock \emph{Preprint}, arXiv:2611.07319.

\bibitem[{Lindner et~al.(2023)Lindner, Kram{\'a}r, Farquhar, Rahtz, McGrath, and Mikulik}]{lindner2023tracr}
David Lindner, J{\'a}nos Kram{\'a}r, Sebastian Farquhar, Matthew Rahtz, Thomas McGrath, and Vladimir Mikulik. 2023.
\newblock \href {https://proceedings.neurips.cc/paper_files/paper/2023/file/771155abaae744e08576f1f3b4b7ac0d-Paper-Conference.pdf} {{Tracr}: Compiled transformers as a laboratory for interpretability}.
\newblock In \emph{Advances in Neural Information Processing Systems}.

\bibitem[{Loyfer et~al.(2023)Loyfer, Magenheim, Peretz, Cann, Bredno, Klochendler, Fox-Fisher, Shabi-Porat, Hecht, Pelet et~al.}]{loyfer2023methylation}
Netanel Loyfer, Judith Magenheim, Ayelet Peretz, Gordon Cann, Joerg Bredno, Agnes Klochendler, Ilana Fox-Fisher, Sapir Shabi-Porat, Merav Hecht, Tsuria Pelet, et~al. 2023.
\newblock \href {https://doi.org/10.1038/s41586-022-05580-6} {A {DNA} methylation atlas of normal human cell types}.
\newblock \emph{Nature}, 613(7943):355--364.

\bibitem[{Martinek et~al.(2026)Martinek, Gariboldi, Tzimotoudis, Galea, Zacharopoulou, {Alberdi Escudero}, Blake, {\v C}ech{\'a}k, Cassar, Balestrucci, and Alexiou}]{martinek2026agentomics}
Vlastimil Martinek, Andrea Gariboldi, Dimosthenis Tzimotoudis, Mark Galea, Elissavet Zacharopoulou, Aitor {Alberdi Escudero}, Edward Blake, David {\v C}ech{\'a}k, Luke Cassar, Alessandro Balestrucci, and Panagiotis Alexiou. 2026.
\newblock \href {https://doi.org/10.1093/bioinformatics/btag250} {{Agentomics}: an agentic system that autonomously develops novel state-of-the-art solutions for biomedical machine learning tasks}.
\newblock \emph{Bioinformatics}, 42(Supplement\_1):btag250.

\bibitem[{Maynard et~al.(2021)Maynard, Collado-Torres, Weber, Uytingco, Barry, Williams, Catallini, Tran, Besich, Tippani, Chew, Yin, Kleinman, Hyde, Rao, Hicks, Martinowich, and Jaffe}]{maynard2021spatial}
Kristen~R. Maynard, Leonardo Collado-Torres, Lukas~M. Weber, Cedric Uytingco, Brianna~K. Barry, Stephen~R. Williams, Joseph~L. Catallini, II, Matthew~N. Tran, Zachary Besich, Madhavi Tippani, Jennifer Chew, Yifeng Yin, Joel~E. Kleinman, Thomas~M. Hyde, Nikhil Rao, Stephanie~C. Hicks, Keri Martinowich, and Andrew~E. Jaffe. 2021.
\newblock \href {https://doi.org/10.1038/s41593-020-00787-0} {{Transcriptome-scale spatial gene expression in the human dorsolateral prefrontal cortex}}.
\newblock \emph{Nature Neuroscience}, 24(3):425--436.

\bibitem[{Meier et~al.(2018)Meier, Brunner, Koch, Koch, Lubeck, Krause, Goedecke, Decker, Kosinski, Park, Bache, Hoerning, Cox, R{\"a}ther, and Mann}]{meier2018pasef}
Florian Meier, Andreas-David Brunner, Scarlet Koch, Heiner Koch, Markus Lubeck, Michael Krause, Niels Goedecke, Jens Decker, Thomas Kosinski, Melvin~A. Park, Nicolai Bache, Ole Hoerning, J{\"u}rgen Cox, Oliver R{\"a}ther, and Matthias Mann. 2018.
\newblock \href {https://doi.org/10.1074/mcp.TIR118.000900} {Online parallel accumulation--serial fragmentation ({PASEF}) with a novel trapped ion mobility mass spectrometer}.
\newblock \emph{Molecular \& Cellular Proteomics}, 17(12):2534--2545.

\bibitem[{Meier et~al.(2021)Meier, K{\"{o}}hler, Brunner, Wanka, Voytik, Strauss, Theis, and Mann}]{meier2021ccs}
Florian Meier, Niklas~D. K{\"{o}}hler, Andreas-David Brunner, Jean-Marc~H. Wanka, Eugenia Voytik, Maximilian~T. Strauss, Fabian~J. Theis, and Matthias Mann. 2021.
\newblock \href {https://doi.org/10.1038/s41467-021-21352-8} {Deep learning the collisional cross sections of the peptide universe from a million experimental values}.
\newblock \emph{Nature Communications}, 12(1):1185.

\bibitem[{Mongin et~al.(2023)Mongin, Chabert, Courvoisier, Garc{\'i}a-Romero, and Alvero-Cruz}]{mongin2023recovery}
Denis Mongin, Clovis Chabert, Delphine~Sophie Courvoisier, Jeronimo Garc{\'i}a-Romero, and Jose~Ramon Alvero-Cruz. 2023.
\newblock \href {https://doi.org/10.1080/15438627.2021.1954513} {{Heart rate recovery to assess fitness: comparison of different calculation methods in a large cross-sectional study}}.
\newblock \emph{Research in Sports Medicine}, 31(2):157--170.

\bibitem[{Mongin et~al.(2021)Mongin, {Garc{\'i}a Romero}, and {Alvero Cruz}}]{mongin2021treadmill}
Denis Mongin, Jeronimo {Garc{\'i}a Romero}, and Jose~Ramon {Alvero Cruz}. 2021.
\newblock \href {https://doi.org/10.13026/7ezk-j442} {{Treadmill Maximal Exercise Tests from the Exercise Physiology and Human Performance Lab of the University of Malaga}}.
\newblock PhysioNet dataset.
\newblock Version 1.0.1.

\bibitem[{Moody and Mark(2001)}]{moody2001mitbih}
G.B. Moody and R.G. Mark. 2001.
\newblock \href {https://doi.org/10.1109/51.932724} {{The impact of the MIT-BIH Arrhythmia Database}}.
\newblock \emph{IEEE Engineering in Medicine and Biology Magazine}, 20(3):45--50.

\bibitem[{Moody and Mark(2000)}]{moody2000afdbdataset}
George Moody and Roger Mark. 2000.
\newblock \href {https://doi.org/10.13026/C2MW2D} {{MIT-BIH Atrial Fibrillation Database}}.
\newblock PhysioNet dataset.
\newblock Version 1.0.0.

\bibitem[{Moody and Mark(2005)}]{moody2005mitbihdataset}
George Moody and Roger Mark. 2005.
\newblock \href {https://doi.org/10.13026/C2F305} {{MIT-BIH Arrhythmia Database}}.
\newblock PhysioNet dataset.
\newblock Version 1.0.0.

\bibitem[{Moody and Mark(1983)}]{moody1983afib}
George~B. Moody and Roger~G. Mark. 1983.
\newblock \href {https://physionet.org/content/afdb/1.0.0/} {{A new method for detecting atrial fibrillation using R-R intervals}}.
\newblock In \emph{Computers in Cardiology}, volume~10, pages 227--230.

\bibitem[{Muraro et~al.(2016)Muraro, Dharmadhikari, Gr{\"u}n, Groen, Dielen, Jansen, van Gurp, Engelse, Carlotti, de~Koning, and van Oudenaarden}]{muraro2016single}
Mauro~J. Muraro, Gitanjali Dharmadhikari, Dominic Gr{\"u}n, Nathalie Groen, Tim Dielen, Erik Jansen, Leon van Gurp, Marten~A. Engelse, Francoise Carlotti, Eelco J.~P. de~Koning, and Alexander van Oudenaarden. 2016.
\newblock \href {https://doi.org/10.1016/j.cels.2016.09.002} {A single-cell transcriptome atlas of the human pancreas}.
\newblock \emph{Cell Systems}, 3(4):385--394.e3.

\bibitem[{{National Center for Health Statistics}(2011{\natexlab{a}})}]{nchs2011spxe}
{National Center for Health Statistics}. 2011{\natexlab{a}}.
\newblock \href {https://wwwn.cdc.gov/Nchs/Data/Nhanes/Public/2007/DataFiles/SPX_E.htm} {{NHANES 2007--2008: Spirometry---Pre and Post-Bronchodilator (SPX\_E)}}.
\newblock Centers for Disease Control and Prevention.
\newblock Data documentation, codebook, and frequencies.

\bibitem[{{National Center for Health Statistics}(2011{\natexlab{b}})}]{nchs2011spxf}
{National Center for Health Statistics}. 2011{\natexlab{b}}.
\newblock \href {https://wwwn.cdc.gov/Nchs/Data/Nhanes/Public/2009/DataFiles/SPX_F.htm} {{NHANES 2009--2010: Spirometry---Pre and Post-Bronchodilator (SPX\_F)}}.
\newblock Centers for Disease Control and Prevention.
\newblock Data documentation, codebook, and frequencies.

\bibitem[{{National Center for Health Statistics}(2014)}]{nchs2014spxg}
{National Center for Health Statistics}. 2014.
\newblock \href {https://wwwn.cdc.gov/Nchs/Data/Nhanes/Public/2011/DataFiles/SPX_G.htm} {{NHANES 2011--2012: Spirometry---Pre and Post-Bronchodilator (SPX\_G)}}.
\newblock Centers for Disease Control and Prevention.
\newblock Data documentation, codebook, and frequencies.

\bibitem[{{National Center for Health Statistics}(2022)}]{nchs2022plux}
{National Center for Health Statistics}. 2022.
\newblock \href {https://wwwn.cdc.gov/Nchs/Data/Nhanes/Public/2017/DataFiles/P_LUX.htm} {{NHANES 2017--March 2020: Liver Ultrasound Transient Elastography (P\_LUX)}}.
\newblock Centers for Disease Control and Prevention.
\newblock Data documentation, codebook, and frequencies.

\bibitem[{{National Center for Health Statistics}(2024)}]{nchs2024luxl}
{National Center for Health Statistics}. 2024.
\newblock \href {https://wwwn.cdc.gov/Nchs/Data/Nhanes/Public/2021/DataFiles/LUX_L.htm} {{NHANES August 2021--August 2023: Liver Ultrasound Transient Elastography (LUX\_L)}}.
\newblock Centers for Disease Control and Prevention.
\newblock Data documentation, codebook, and frequencies.

\bibitem[{{National Center for Health Statistics}(n.d.)}]{nchsndvitalstats}
{National Center for Health Statistics}. n.d.
\newblock \href {https://www.cdc.gov/nchs/data_access/vitalstatsonline.htm} {Vital statistics online data portal}.
\newblock Centers for Disease Control and Prevention.
\newblock Public-use natality files, 2022--2024; linked birth/infant-death files, 2023 period/2022 cohort and 2024 period/2023 cohort. Accessed 4 December 2026.

\bibitem[{Novikov et~al.(2025)Novikov, V{\~u}, Eisenberger, Dupont, Huang, Wagner, Shirobokov, Kozlovskii, Ruiz, Mehrabian, Kumar, See, Chaudhuri, Holland, Davies, Nowozin, Kohli, and Balog}]{novikov2025alphaevolve}
Alexander Novikov, Ng{\^a}n V{\~u}, Marvin Eisenberger, Emilien Dupont, Po-Sen Huang, Adam~Zsolt Wagner, Sergey Shirobokov, Borislav Kozlovskii, Francisco J.~R. Ruiz, Abbas Mehrabian, M.~Pawan Kumar, Abigail See, Swarat Chaudhuri, George Holland, Alex Davies, Sebastian Nowozin, Pushmeet Kohli, and Matej Balog. 2025.
\newblock \href {https://doi.org/10.48550/arXiv.2506.13131} {{AlphaEvolve}: A coding agent for scientific and algorithmic discovery}.
\newblock \emph{Preprint}, arXiv:2506.13131.

\bibitem[{Nusrat and Nusrat(2026)}]{nusrat2026clinicalwsp}
Humza Nusrat and Omar Nusrat. 2026.
\newblock \href {https://doi.org/10.48550/arXiv.2611.05341} {Weight-space programming for auditing clinical decision networks}.
\newblock \emph{Preprint}, arXiv:2611.05341.

\bibitem[{Oliveira et~al.(2022{\natexlab{a}})Oliveira, Renna, Costa, Nogueira, Oliveira, Elola, Ferreira, Jorge, {Bahrami Rad}, Reyna, Sameni, Clifford, and Coimbra}]{oliveira2022circorsource}
Jorge Oliveira, Francesco Renna, Paulo Costa, Marcelo Nogueira, Ana~Cristina Oliveira, Andoni Elola, Carlos Ferreira, Alipio Jorge, Ali {Bahrami Rad}, Matthew Reyna, Reza Sameni, Gari Clifford, and Miguel Coimbra. 2022{\natexlab{a}}.
\newblock \href {https://doi.org/10.13026/tshs-mw03} {{The CirCor DigiScope Phonocardiogram Dataset}}.
\newblock PhysioNet dataset.
\newblock Version 1.0.3.

\bibitem[{Oliveira et~al.(2022{\natexlab{b}})Oliveira, Renna, Costa, Nogueira, Oliveira, Ferreira, Jorge, Mattos, Hatem, Tavares, Elola, {Bahrami Rad}, Sameni, Clifford, and Coimbra}]{oliveira2022circor}
Jorge Oliveira, Francesco Renna, Paulo~Dias Costa, Marcelo Nogueira, Cristina Oliveira, Carlos Ferreira, Alipio Jorge, Sandra Mattos, Thamine Hatem, Thiago Tavares, Andoni Elola, Ali {Bahrami Rad}, Reza Sameni, Gari~D. Clifford, and Miguel~T. Coimbra. 2022{\natexlab{b}}.
\newblock \href {https://doi.org/10.1109/jbhi.2021.3137048} {The {CirCor DigiScope} dataset: from murmur detection to murmur classification}.
\newblock \emph{IEEE Journal of Biomedical and Health Informatics}, 26(6):2524--2535.

\bibitem[{Pasolli et~al.(2017)Pasolli, Schiffer, Manghi, Renson, Obenchain, Truong, Beghini, Malik, Ramos, Dowd, Huttenhower, Morgan, Segata, and Waldron}]{pasolli2017curated}
Edoardo Pasolli, Lucas Schiffer, Paolo Manghi, Audrey Renson, Valerie Obenchain, Duy~Tin Truong, Francesco Beghini, Faizan Malik, Marcel Ramos, Jennifer~B Dowd, Curtis Huttenhower, Martin Morgan, Nicola Segata, and Levi Waldron. 2017.
\newblock \href {https://doi.org/10.1038/nmeth.4468} {{Accessible, curated metagenomic data through ExperimentHub}}.
\newblock \emph{Nature Methods}, 14(11):1023--1024.

\bibitem[{Pollard et~al.(2026)Pollard, Moody, Lehman, Gow, Fernandes, Xie, Johnson, Mark, and Heldt}]{pollard2026physionet}
Tom Pollard, Benjamin~E. Moody, Li-wei~H. Lehman, Brian~J. Gow, Chrystinne Fernandes, Chen Xie, Alistair Johnson, Roger~G. Mark, and Thomas Heldt. 2026.
\newblock \href {https://doi.org/10.1038/s44360-026-00096-z} {{PhysioNet as a global platform for biomedical research}}.
\newblock \emph{Nature Health}, 1(8):792--795.

\bibitem[{Qu et~al.(2026)Qu, Huang, Yin, Zhan, Liu, Yin, Cousins, Johnson, Wang, Shah, Altman, Zhou, Wang, and Cong}]{qu2026crisprgpt}
Yuanhao Qu, Kaixuan Huang, Ming Yin, Kanghong Zhan, Dyllan Liu, Di~Yin, Henry~C. Cousins, William~A. Johnson, Xiaotong Wang, Mihir Shah, Russ~B. Altman, Denny Zhou, Mengdi Wang, and Le~Cong. 2026.
\newblock \href {https://doi.org/10.1038/s41551-025-01463-z} {{CRISPR-GPT} for agentic automation of gene-editing experiments}.
\newblock \emph{Nature Biomedical Engineering}, 10(2):245--258.

\bibitem[{Rao et~al.(2014)Rao, Huntley, Durand, Stamenova, Bochkov, Robinson, Sanborn, Machol, Omer, Lander, and Aiden}]{rao2014map}
Suhas~S.P. Rao, Miriam~H. Huntley, Neva~C. Durand, Elena~K. Stamenova, Ivan~D. Bochkov, James~T. Robinson, Adrian~L. Sanborn, Ido Machol, Arina~D. Omer, Eric~S. Lander, and Erez~Lieberman Aiden. 2014.
\newblock \href {https://doi.org/10.1016/j.cell.2014.11.021} {A {3D} map of the human genome at kilobase resolution reveals principles of chromatin looping}.
\newblock \emph{Cell}, 159(7):1665--1680.

\bibitem[{Rehm et~al.(2015)Rehm, Berg, Brooks, Bustamante, Evans, Landrum, Ledbetter, Maglott, Martin, Nussbaum, Plon, Ramos, Sherry, and Watson}]{rehm2015clingen}
Heidi~L. Rehm, Jonathan~S. Berg, Lisa~D. Brooks, Carlos~D. Bustamante, James~P. Evans, Melissa~J. Landrum, David~H. Ledbetter, Donna~R. Maglott, Christa~Lese Martin, Robert~L. Nussbaum, Sharon~E. Plon, Erin~M. Ramos, Stephen~T. Sherry, and Michael~S. Watson. 2015.
\newblock \href {https://doi.org/10.1056/nejmsr1406261} {{ClinGen} --- the {Clinical Genome Resource}}.
\newblock \emph{New England Journal of Medicine}, 372(23):2235--2242.

\bibitem[{Reyna et~al.(2020)Reyna, Josef, Jeter, Shashikumar, Westover, Nemati, Clifford, and Sharma}]{reyna2020early}
Matthew~A. Reyna, Christopher~S. Josef, Russell Jeter, Supreeth~P. Shashikumar, M.~Brandon Westover, Shamim Nemati, Gari~D. Clifford, and Ashish Sharma. 2020.
\newblock \href {https://doi.org/10.1097/CCM.0000000000004145} {Early prediction of sepsis from clinical data: the {PhysioNet}/{C}omputing in {C}ardiology {C}hallenge 2019}.
\newblock \emph{Critical Care Medicine}, 48(2):210--217.

\bibitem[{Romera-Paredes et~al.(2024)Romera-Paredes, Barekatain, Novikov, Balog, Kumar, Dupont, Ruiz, Ellenberg, Wang, Fawzi, Kohli, and Fawzi}]{romeraparedes2024funsearch}
Bernardino Romera-Paredes, Mohammadamin Barekatain, Alexander Novikov, Matej Balog, M.~Pawan Kumar, Emilien Dupont, Francisco J.~R. Ruiz, Jordan~S. Ellenberg, Pengming Wang, Omar Fawzi, Pushmeet Kohli, and Alhussein Fawzi. 2024.
\newblock \href {https://doi.org/10.1038/s41586-023-06924-6} {Mathematical discoveries from program search with large language models}.
\newblock \emph{Nature}, 625(7995):468--475.

\bibitem[{{Royal College of Physicians}(2017)}]{rcp2017news2}
{Royal College of Physicians}. 2017.
\newblock \href {https://www.rcp.ac.uk/resources/national-early-warning-score-news-2/} {National {E}arly {W}arning {S}core ({NEWS}) 2: Standardising the assessment of acute-illness severity in the {NHS}}.
\newblock Technical report, Royal College of Physicians, London.

\bibitem[{Schalk et~al.(2004)Schalk, McFarland, Hinterberger, Birbaumer, and Wolpaw}]{schalk2004bci2000}
G.~Schalk, D.J. McFarland, T.~Hinterberger, N.~Birbaumer, and J.R. Wolpaw. 2004.
\newblock \href {https://doi.org/10.1109/tbme.2004.827072} {{BCI2000}: a general-purpose brain-computer interface ({BCI}) system}.
\newblock \emph{IEEE Transactions on Biomedical Engineering}, 51(6):1034--1043.

\bibitem[{Schalk(2009)}]{schalk2009eegmmidb}
Gerwin Schalk. 2009.
\newblock \href {https://doi.org/10.13026/C28G6P} {{EEG Motor Movement/Imagery Dataset}}.
\newblock PhysioNet dataset.
\newblock Version 1.0.0.

\bibitem[{Schoeny et~al.(2025)Schoeny, Stelzer, Hofbauer, Reisenbauer, Abiead, Scharhag, and Koellensperger}]{schoeny2025metabolome}
Harald Schoeny, Bruno Stelzer, Theresa Hofbauer, Florian Reisenbauer, Yasin~El Abiead, J{\"{u}}rgen Scharhag, and Gunda Koellensperger. 2025.
\newblock \href {https://doi.org/10.1016/j.jshs.2025.101065} {Metabolome trajectories in male and female athletes}.
\newblock \emph{Journal of Sport and Health Science}, 14:101065.

\bibitem[{Segerstolpe et~al.(2016)Segerstolpe, Palasantza, Eliasson, Andersson, Andr{\'e}asson, Sun, Picelli, Sabirsh, Clausen, Bjursell, Smith, Kasper, {\"A}mm{\"a}l{\"a}, and Sandberg}]{segerstolpe2016single}
{\AA}sa Segerstolpe, Athanasia Palasantza, Pernilla Eliasson, Eva-Marie Andersson, Anne-Christine Andr{\'e}asson, Xiaoyan Sun, Simone Picelli, Alan Sabirsh, Maryam Clausen, Magnus~K. Bjursell, David~M. Smith, Maria Kasper, Carina {\"A}mm{\"a}l{\"a}, and Rickard Sandberg. 2016.
\newblock \href {https://doi.org/10.1016/j.cmet.2016.08.020} {Single-cell transcriptome profiling of human pancreatic islets in health and type 2 diabetes}.
\newblock \emph{Cell Metabolism}, 24(4):593--607.

\bibitem[{Selby et~al.(2025)Selby, Iwashita, Spriestersbach, Saad, Bappert, Warrier, Mukherjee, Kise, and Vollmer}]{selby2025quantitative}
David Selby, Yuichiro Iwashita, Kai Spriestersbach, Mohammad Saad, Dennis Bappert, Archana Warrier, Sumantrak Mukherjee, Koichi Kise, and Sebastian Vollmer. 2025.
\newblock \href {https://doi.org/10.1002/sta4.70054} {Had enough of experts? {Q}uantitative knowledge retrieval from large language models}.
\newblock \emph{Stat}, 14(2):e70054.

\bibitem[{Shoeb(2009)}]{shoeb2009seizure}
Ali Shoeb. 2009.
\newblock \href {https://hdl.handle.net/1721.1/54669} {\emph{Application of machine learning to epileptic seizure onset detection and treatment}}.
\newblock Ph.D. thesis, Massachusetts Institute of Technology.

\bibitem[{Silva et~al.(2012)Silva, Moody, Scott, Celi, and Mark}]{silva2012mortality}
Ikaro Silva, George Moody, Daniel~J. Scott, Leo~A. Celi, and Roger~G. Mark. 2012.
\newblock \href {https://pmc.ncbi.nlm.nih.gov/articles/PMC3965265/} {Predicting in-hospital mortality of {ICU} patients: the {PhysioNet/Computing in Cardiology Challenge} 2012}.
\newblock In \emph{Computing in Cardiology}, volume~39, pages 245--248.

\bibitem[{Singer et~al.(2016)Singer, Deutschman, Seymour, Shankar-Hari, Annane, Bauer, Bellomo, Bernard, Chiche, Coopersmith, Hotchkiss, Levy, Marshall, Martin, Opal, Rubenfeld, van~der Poll, Vincent, and Angus}]{singer2016third}
Mervyn Singer, Clifford~S. Deutschman, Christopher~Warren Seymour, Manu Shankar-Hari, Djillali Annane, Michael Bauer, Rinaldo Bellomo, Gordon~R. Bernard, Jean-Daniel Chiche, Craig~M. Coopersmith, Richard~S. Hotchkiss, Mitchell~M. Levy, John~C. Marshall, Greg~S. Martin, Steven~M. Opal, Gordon~D. Rubenfeld, Tom van~der Poll, Jean-Louis Vincent, and Derek~C. Angus. 2016.
\newblock \href {https://doi.org/10.1001/jama.2016.0287} {The {T}hird {I}nternational {C}onsensus {D}efinitions for {S}epsis and {S}eptic {S}hock ({S}epsis-3)}.
\newblock \emph{JAMA}, 315(8):801--810.

\bibitem[{Sorkun et~al.(2019)Sorkun, Khetan, and Er}]{sorkun2019aqsoldb}
Murat~Cihan Sorkun, Abhishek Khetan, and S{\"{u}}leyman Er. 2019.
\newblock \href {https://doi.org/10.1038/s41597-019-0151-1} {{AqSolDB}, a curated reference set of aqueous solubility and {2D} descriptors for a diverse set of compounds}.
\newblock \emph{Scientific Data}, 6(1):143.

\bibitem[{Sterling et~al.(2006)Sterling, Lissen, Clumeck, Sola, Correa, Montaner, Sulkowski, Torriani, Dieterich, Thomas, Messinger, and Nelson}]{sterling2006fib4}
Richard~K. Sterling, Eduardo Lissen, Nathan Clumeck, Ricard Sola, Mendes~Cassia Correa, Julio Montaner, Mark~S. Sulkowski, Francesca~J. Torriani, Doug~T. Dieterich, David~L. Thomas, Diethelm Messinger, and Mark Nelson. 2006.
\newblock \href {https://doi.org/10.1002/hep.21178} {{Development of a simple noninvasive index to predict significant fibrosis in patients with HIV/HCV coinfection}}.
\newblock \emph{Hepatology}, 43(6):1317--1325.

\bibitem[{Strodthoff et~al.(2023{\natexlab{a}})Strodthoff, Mehari, Nagel, Aston, Sundar, Graff, Kanters, Haverkamp, Doessel, Loewe, B{\"a}r, and Schaeffter}]{strodthoff2023ptbxlplusdataset}
Nils Strodthoff, Temesgen Mehari, Claudia Nagel, Philip Aston, Ashish Sundar, Claus Graff, J{\o}rgen Kanters, Wilhelm Haverkamp, Olaf Doessel, Axel Loewe, Markus B{\"a}r, and Tobias Schaeffter. 2023{\natexlab{a}}.
\newblock \href {https://doi.org/10.13026/g6h6-7g88} {{PTB-XL+, a comprehensive electrocardiographic feature dataset}}.
\newblock PhysioNet dataset.
\newblock Version 1.0.1.

\bibitem[{Strodthoff et~al.(2023{\natexlab{b}})Strodthoff, Mehari, Nagel, Aston, Sundar, Graff, Kanters, Haverkamp, D{\"o}ssel, Loewe, B{\"a}r, and Schaeffter}]{strodthoff2023ptbxlplus}
Nils Strodthoff, Temesgen Mehari, Claudia Nagel, Philip~J. Aston, Ashish Sundar, Claus Graff, J{\o}rgen~K. Kanters, Wilhelm Haverkamp, Olaf D{\"o}ssel, Axel Loewe, Markus B{\"a}r, and Tobias Schaeffter. 2023{\natexlab{b}}.
\newblock \href {https://doi.org/10.1038/s41597-023-02153-8} {{PTB-XL+, a comprehensive electrocardiographic feature dataset}}.
\newblock \emph{Scientific Data}, 10(1):279.

\bibitem[{Su et~al.(2016)Su, Wang, Campbell, Porter, Pittman, Bennett, Wan, Englert, Crowl, Gimple, Adamski, Huang, Murphy, and Bell}]{su2016smoking}
Dan Su, Xuting Wang, Michelle~R. Campbell, Devin~K. Porter, Gary~S. Pittman, Brian~D. Bennett, Ma~Wan, Neal~A. Englert, Christopher~L. Crowl, Ryan~N. Gimple, Kelly~N. Adamski, Zhiqing Huang, Susan~K. Murphy, and Douglas~A. Bell. 2016.
\newblock \href {https://doi.org/10.1371/journal.pone.0166486} {Distinct epigenetic effects of tobacco smoking in whole blood and among leukocyte subtypes}.
\newblock \emph{PLOS ONE}, 11(12):e0166486.

\bibitem[{Takehi et~al.(2026)Takehi, Teoh, Zhang, and Khattab}]{takehi2026wsp}
Rikiya Takehi, Jayden Teoh, Alex Zhang, and Omar Khattab. 2026.
\newblock \href {https://rikiyat.github.io/blog/weight-space-programming/} {Sparks of weight-space programming: {LLMs} can natively read \& write neural network weights}.
\newblock Blog post.

\bibitem[{Teboul(2021)}]{teboul2021diabetes}
Alex Teboul. 2021.
\newblock \href {https://www.kaggle.com/datasets/alexteboul/diabetes-health-indicators-dataset} {Diabetes health indicators dataset}.
\newblock Kaggle.

\bibitem[{Teufel et~al.(2022)Teufel, {Almagro Armenteros}, Johansen, G{\'{i}}slason, Pihl, Tsirigos, Winther, Brunak, von Heijne, and Nielsen}]{teufel2022signalp}
Felix Teufel, Jos{\'{e}}~Juan {Almagro Armenteros}, Alexander~Rosenberg Johansen, Magn{\'{u}}s~Halld{\'{o}}r G{\'{i}}slason, Silas~Irby Pihl, Konstantinos~D. Tsirigos, Ole Winther, S{\o}ren Brunak, Gunnar von Heijne, and Henrik Nielsen. 2022.
\newblock \href {https://doi.org/10.1038/s41587-021-01156-3} {{SignalP 6.0 predicts all five types of signal peptides using protein language models}}.
\newblock \emph{Nature Biotechnology}, 40(7):1023--1025.

\bibitem[{{The ENCODE Project Consortium}(2020)}]{encode2020expanded}
{The ENCODE Project Consortium}. 2020.
\newblock \href {https://doi.org/10.1038/s41586-020-2493-4} {Expanded encyclopaedias of {DNA} elements in the human and mouse genomes}.
\newblock \emph{Nature}, 583(7818):699--710.

\bibitem[{{The GTEx Consortium}(2020)}]{gtex2020atlas}
{The GTEx Consortium}. 2020.
\newblock \href {https://doi.org/10.1126/science.aaz1776} {{The GTEx Consortium atlas of genetic regulatory effects across human tissues}}.
\newblock \emph{Science}, 369(6509):1318--1330.

\bibitem[{Theodoris et~al.(2023)Theodoris, Xiao, Chopra, Chaffin, Al~Sayed, Hill, Mantineo, Brydon, Zeng, Liu, and Ellinor}]{theodoris2023geneformer}
Christina~V. Theodoris, Ling Xiao, Anant Chopra, Mark~D. Chaffin, Zeina~R. Al~Sayed, Matthew~C. Hill, Helene Mantineo, Elizabeth~M. Brydon, Zexian Zeng, X.~Shirley Liu, and Patrick~T. Ellinor. 2023.
\newblock \href {https://doi.org/10.1038/s41586-023-06139-9} {Transfer learning enables predictions in network biology}.
\newblock \emph{Nature}, 618(7965):616--624.

\bibitem[{Thul et~al.(2017)Thul, {\r{A}}kesson, Wiking, Mahdessian, Geladaki, {Ait Blal}, Alm, Asplund, Bj{\"{o}}rk, Breckels et~al.}]{thul2017subcellular}
Peter~J. Thul, Lovisa {\r{A}}kesson, Mikaela Wiking, Diana Mahdessian, Aikaterini Geladaki, Hammou {Ait Blal}, Tove Alm, Anna Asplund, Lars Bj{\"{o}}rk, Lisa~M. Breckels, et~al. 2017.
\newblock \href {https://doi.org/10.1126/science.aal3321} {{A subcellular map of the human proteome}}.
\newblock \emph{Science}, 356(6340):eaal3321.

\bibitem[{Thumuluri et~al.(2022)Thumuluri, Almagro~Armenteros, Johansen, Nielsen, and Winther}]{thumuluri2022deeploc}
Vineet Thumuluri, Jos{\'{e}}~Juan Almagro~Armenteros, Alexander~Rosenberg Johansen, Henrik Nielsen, and Ole Winther. 2022.
\newblock \href {https://doi.org/10.1093/nar/gkac278} {{DeepLoc 2.0: multi-label subcellular localization prediction using protein language models}}.
\newblock \emph{Nucleic Acids Research}, 50(W1):W228--W234.

\bibitem[{Towell and Shavlik(1994)}]{towell1994kbann}
Geoffrey~G. Towell and Jude~W. Shavlik. 1994.
\newblock \href {https://doi.org/10.1016/0004-3702(94)90105-8} {Knowledge-based artificial neural networks}.
\newblock \emph{Artificial Intelligence}, 70(1--2):119--165.

\bibitem[{Traag et~al.(2019)Traag, Waltman, and van Eck}]{traag2019louvain}
Vincent~A. Traag, Ludo Waltman, and Nees~Jan van Eck. 2019.
\newblock \href {https://doi.org/10.1038/s41598-019-41695-z} {From {L}ouvain to {L}eiden: guaranteeing well-connected communities}.
\newblock \emph{Scientific Reports}, 9(1):5233.

\bibitem[{Tsalik et~al.(2016)Tsalik, Henao, Nichols, Burke, Ko, McClain, Hudson, Mazur, Freeman, Veldman et~al.}]{tsalik2016respiratory}
Ephraim~L. Tsalik, Ricardo Henao, Marshall Nichols, Thomas Burke, Emily~R. Ko, Micah~T. McClain, Lori~L. Hudson, Anna Mazur, Debra~H. Freeman, Tim Veldman, et~al. 2016.
\newblock \href {https://doi.org/10.1126/scitranslmed.aad6873} {Host gene expression classifiers diagnose acute respiratory illness etiology}.
\newblock \emph{Science Translational Medicine}, 8(322):322ra11.

\bibitem[{Tsaprouni et~al.(2014)Tsaprouni, Yang, Bell, Dick, Kanoni, Nisbet, Vi{\~{n}}uela, Grundberg, Nelson, Meduri et~al.}]{tsaprouni2014smoking}
Loukia~G Tsaprouni, Tsun-Po Yang, Jordana Bell, Katherine~J Dick, Stavroula Kanoni, James Nisbet, Ana Vi{\~{n}}uela, Elin Grundberg, Christopher~P Nelson, Eshwar Meduri, et~al. 2014.
\newblock \href {https://doi.org/10.4161/15592294.2014.969637} {Cigarette smoking reduces {DNA} methylation levels at multiple genomic loci but the effect is partially reversible upon cessation}.
\newblock \emph{Epigenetics}, 9(10):1382--1396.

\bibitem[{{UCI Machine Learning Repository}(2017)}]{uci2017diabetes}
{UCI Machine Learning Repository}. 2017.
\newblock \href {https://doi.org/10.24432/C53919} {{CDC} diabetes health indicators}.
\newblock UCI Machine Learning Repository, dataset 891.

\bibitem[{Van~Nostrand et~al.(2020)Van~Nostrand, Freese, Pratt, Wang, Wei, Xiao, Blue, Chen, Cody, Dominguez et~al.}]{vannostrand2020binding}
Eric~L. Van~Nostrand, Peter Freese, Gabriel~A. Pratt, Xiaofeng Wang, Xintao Wei, Rui Xiao, Steven~M. Blue, Jia-Yu Chen, Neal A.~L. Cody, Daniel Dominguez, et~al. 2020.
\newblock \href {https://doi.org/10.1038/s41586-020-2077-3} {A large-scale binding and functional map of human {RNA}-binding proteins}.
\newblock \emph{Nature}, 583(7818):711--719.

\bibitem[{Verma et~al.(2021)Verma, Kumar, Patil, Kurian, Rane, Graham, Vu, Zwager, Raza, Rajpoot et~al.}]{verma2021monusac}
Ruchika Verma, Neeraj Kumar, Abhijeet Patil, Nikhil~Cherian Kurian, Swapnil Rane, Simon Graham, Quoc~Dang Vu, Mieke Zwager, Shan E.~Ahmed Raza, Nasir Rajpoot, et~al. 2021.
\newblock \href {https://doi.org/10.1109/tmi.2021.3085712} {{MoNuSAC2020}: a multi-organ nuclei segmentation and classification challenge}.
\newblock \emph{IEEE Transactions on Medical Imaging}, 40(12):3413--3423.

\bibitem[{Vincent et~al.(1996)Vincent, Moreno, Takala, Willatts, De~Mendon{\c{c}}a, Bruining, Reinhart, Suter, and Thijs}]{vincent1996sofa}
J.-L. Vincent, R.~Moreno, J.~Takala, S.~Willatts, A.~De~Mendon{\c{c}}a, H.~Bruining, C.~K. Reinhart, P.~M. Suter, and L.~G. Thijs. 1996.
\newblock \href {https://doi.org/10.1007/BF01709751} {The {SOFA} ({S}epsis-related {O}rgan {F}ailure {A}ssessment) score to describe organ dysfunction/failure}.
\newblock \emph{Intensive Care Medicine}, 22(7):707--710.

\bibitem[{Vorontsov et~al.(2024)Vorontsov, Eliseeva, Zinkevich, Nikonov, Abramov, Boytsov, Kamenets, Kasianova, Kolmykov, Yevshin, Favorov, Medvedeva, Jolma, Kolpakov, Makeev, and Kulakovskiy}]{vorontsov2024hocomoco}
Ilya~E. Vorontsov, Irina~A. Eliseeva, Arsenii Zinkevich, Mikhail Nikonov, Sergey Abramov, Alexandr Boytsov, Vasily Kamenets, Alexandra Kasianova, Semyon Kolmykov, Ivan~S. Yevshin, Alexander Favorov, Yulia~A. Medvedeva, Arttu Jolma, Fedor Kolpakov, Vsevolod~J. Makeev, and Ivan~V. Kulakovskiy. 2024.
\newblock \href {https://doi.org/10.1093/nar/gkad1077} {{HOCOMOCO in 2024: a rebuild of the curated collection of binding models for human and mouse transcription factors}}.
\newblock \emph{Nucleic Acids Research}, 52(D1):D154--D163.

\bibitem[{Wagner et~al.(2020)Wagner, Strodthoff, Bousseljot, Kreiseler, Lunze, Samek, and Schaeffter}]{wagner2020ptbxl}
Patrick Wagner, Nils Strodthoff, Ralf-Dieter Bousseljot, Dieter Kreiseler, Fatima~I. Lunze, Wojciech Samek, and Tobias Schaeffter. 2020.
\newblock \href {https://doi.org/10.1038/s41597-020-0495-6} {{PTB-XL, a large publicly available electrocardiography dataset}}.
\newblock \emph{Scientific Data}, 7(1):154.

\bibitem[{Wagner et~al.(2022)Wagner, Strodthoff, Bousseljot, Samek, and Schaeffter}]{wagner2022ptbxldataset}
Patrick Wagner, Nils Strodthoff, Ralf-Dieter Bousseljot, Wojciech Samek, and Tobias Schaeffter. 2022.
\newblock \href {https://doi.org/10.13026/kfzx-aw45} {{PTB-XL, a large publicly available electrocardiography dataset}}.
\newblock PhysioNet dataset.
\newblock Version 1.0.3.

\bibitem[{Wang et~al.(2025)Wang, Zhang, and Li}]{wang2025neurogen}
Jiaqi Wang, Yusen Zhang, and Xi~Li. 2025.
\newblock \href {https://doi.org/10.48550/arXiv.2505.12470} {{NeuronGen}: Neural network parameter generation via large language models}.
\newblock \emph{Preprint}, arXiv:2505.12470.

\bibitem[{Wang et~al.(2024)Wang, Chen, Yuan, Zhang, Li, Peng, and Ji}]{wang2024codeact}
Xingyao Wang, Yangyi Chen, Lifan Yuan, Yizhe Zhang, Yunzhu Li, Hao Peng, and Heng Ji. 2024.
\newblock \href {https://proceedings.mlr.press/v235/wang24h.html} {Executable code actions elicit better {LLM} agents}.
\newblock In \emph{Proceedings of the 41st International Conference on Machine Learning}, volume 235 of \emph{Proceedings of Machine Learning Research}, pages 50208--50232. PMLR.

\bibitem[{Weber and Soneson(2019)}]{weber2019hdcytodata}
Lukas~M. Weber and Charlotte Soneson. 2019.
\newblock \href {https://doi.org/10.12688/f1000research.20210.2} {{HDCytoData}: Collection of high-dimensional cytometry benchmark datasets in {Bioconductor} object formats}.
\newblock \emph{F1000Research}, 8:1459.

\bibitem[{Wolberg et~al.(1993)Wolberg, Mangasarian, and Street}]{wolberg1993wdbc}
William Wolberg, Olvi Mangasarian, and W.~Nick Street. 1993.
\newblock \href {https://doi.org/10.24432/C5DW2B} {{Breast Cancer Wisconsin (Diagnostic)}}.
\newblock UCI Machine Learning Repository, dataset 17.

\bibitem[{Wolf et~al.(2022)Wolf, Yau, Wulfkuhle, Brown-Swigart, Gallagher, Lee, Zhu, Magbanua, Sayaman, O'Grady et~al.}]{wolf2022ispy}
Denise~M. Wolf, Christina Yau, Julia Wulfkuhle, Lamorna Brown-Swigart, Rosa~I. Gallagher, Pei Rong~Evelyn Lee, Zelos Zhu, Mark~J. Magbanua, Rosalyn Sayaman, Nicholas O'Grady, et~al. 2022.
\newblock \href {https://doi.org/10.1016/j.ccell.2022.05.005} {Redefining breast cancer subtypes to guide treatment prioritization and maximize response: Predictive biomarkers across 10 cancer therapies}.
\newblock \emph{Cancer Cell}, 40(6):609--623.e6.

\bibitem[{Wu et~al.(2021)Wu, Al-Eryani, Roden, Junankar, Harvey, Andersson, Thennavan, Wang, Torpy, Bartonicek et~al.}]{wu2021breastatlas}
Sunny~Z. Wu, Ghamdan Al-Eryani, Daniel~Lee Roden, Simon Junankar, Kate Harvey, Alma Andersson, Aatish Thennavan, Chenfei Wang, James~R. Torpy, Nenad Bartonicek, et~al. 2021.
\newblock \href {https://doi.org/10.1038/s41588-021-00911-1} {A single-cell and spatially resolved atlas of human breast cancers}.
\newblock \emph{Nature Genetics}, 53(9):1334--1347.

\bibitem[{Xin et~al.(2016)Xin, Kim, Okamoto, Ni, Wei, Adler, Murphy, Yancopoulos, Lin, and Gromada}]{xin2016rna}
Yurong Xin, Jinrang Kim, Haruka Okamoto, Min Ni, Yi~Wei, Christina Adler, Andrew~J. Murphy, George~D. Yancopoulos, Calvin Lin, and Jesper Gromada. 2016.
\newblock \href {https://doi.org/10.1016/j.cmet.2016.08.018} {{RNA} sequencing of single human islet cells reveals type 2 diabetes genes}.
\newblock \emph{Cell Metabolism}, 24(4):608--615.

\bibitem[{Yao et~al.(2023{\natexlab{a}})Yao, Zhao, Yu, Du, Shafran, Narasimhan, and Cao}]{yao2023react}
Shunyu Yao, Jeffrey Zhao, Dian Yu, Nan Du, Izhak Shafran, Karthik Narasimhan, and Yuan Cao. 2023{\natexlab{a}}.
\newblock \href {https://openreview.net/forum?id=WE_vluYUL-X} {{ReAct}: Synergizing reasoning and acting in language models}.
\newblock In \emph{International Conference on Learning Representations}.

\bibitem[{Yao et~al.(2023{\natexlab{b}})Yao, Wang, Guan, Xie, Zhang, Yang, Luo, Chen, Zhao, Huo, Yu, Lu, Liu, Du, Liu, Huang, Luan, Liu, and Hu}]{yao2023pulmonary}
Yao Yao, Xueping Wang, Jian Guan, Chuanbo Xie, Hui Zhang, Jing Yang, Yao Luo, Lili Chen, Mingyue Zhao, Bitao Huo, Tiantian Yu, Wenhua Lu, Qiao Liu, Hongli Du, Yuying Liu, Peng Huang, Tiangang Luan, Wanli Liu, and Yumin Hu. 2023{\natexlab{b}}.
\newblock \href {https://doi.org/10.1038/s41467-023-37875-1} {Metabolomic differentiation of benign vs malignant pulmonary nodules with high specificity via high-resolution mass spectrometry analysis of patient sera}.
\newblock \emph{Nature Communications}, 14(1):2339.

\bibitem[{Yesiloglu et~al.(2026)Yesiloglu, Mostafa, Zou, Alizadeh, Wu, Xing, Adeli, and Islam}]{yesiloglu2026visionfoundationmodelsinglecell}
Ridvan Yesiloglu, Sakib Mostafa, James Zou, Ash Alizadeh, Jiajun Wu, Lei Xing, Ehsan Adeli, and Md~Tauhidul Islam. 2026.
\newblock \href {https://arxiv.org/abs/2607.14163} {A vision foundation model for single-cell biology via spatial gene cartography}.
\newblock \emph{Preprint}, arXiv:2607.14163.

\bibitem[{Yogev et~al.(2005)Yogev, Giladi, Peretz, Springer, Simon, and Hausdorff}]{yogev2005dualtasking}
Galit Yogev, Nir Giladi, Chava Peretz, Shmuel Springer, Ely~S. Simon, and Jeffrey~M. Hausdorff. 2005.
\newblock \href {https://doi.org/10.1111/j.1460-9568.2005.04298.x} {{Dual tasking, gait rhythmicity, and Parkinson's disease: Which aspects of gait are attention demanding?}}
\newblock \emph{European Journal of Neuroscience}, 22(5):1248--1256.

\bibitem[{Yuan et~al.(2026)Yuan, Ji, Li, and Li}]{yuan2026spmind}
Yucheng Yuan, Yuanfeng Ji, Zhongxiao Li, and Ruijiang Li. 2026.
\newblock \href {https://proceedings.mlr.press/v306/yuan26b.html} {{SP-Mind}: An autonomous reasoning agent for spatial proteomics analysis}.
\newblock In \emph{Proceedings of the 43rd International Conference on Machine Learning}, volume 306 of \emph{Proceedings of Machine Learning Research}, pages 151849--151872. PMLR.

\bibitem[{Zhang et~al.(2025)Zhang, Goto, Sagan, Mutter, Phillips, Alizadeh, Lee, Blanchet, Pilanci, and Tibshirani}]{zhang2025llmlasso}
Erica Zhang, Ryunosuke Goto, Naomi Sagan, Jurik Mutter, Nick Phillips, Ash Alizadeh, Kangwook Lee, Jose Blanchet, Mert Pilanci, and Robert Tibshirani. 2025.
\newblock \href {https://arxiv.org/abs/2502.10648} {{LLM-Lasso}: A robust framework for domain-informed feature selection and regularization}.
\newblock \emph{Preprint}, arXiv:2502.10648.

\bibitem[{Zheng et~al.(2017)Zheng, Terry, Belgrader, Ryvkin, Bent, Wilson, Ziraldo, Wheeler, McDermott, Zhu et~al.}]{zheng2017massively}
Grace X.~Y. Zheng, Jessica~M. Terry, Phillip Belgrader, Paul Ryvkin, Zachary~W. Bent, Ryan Wilson, Solongo~B. Ziraldo, Tobias~D. Wheeler, Geoff~P. McDermott, Junjie Zhu, et~al. 2017.
\newblock \href {https://doi.org/10.1038/ncomms14049} {Massively parallel digital transcriptional profiling of single cells}.
\newblock \emph{Nature Communications}, 8(1):14049.

\bibitem[{Zolg et~al.(2017)Zolg, Wilhelm, Schnatbaum, Zerweck, Knaute, Delanghe, Bailey, Gessulat, Ehrlich, Weininger et~al.}]{zolg2017proteometools}
Daniel~P Zolg, Mathias Wilhelm, Karsten Schnatbaum, Johannes Zerweck, Tobias Knaute, Bernard Delanghe, Derek~J Bailey, Siegfried Gessulat, Hans-Christian Ehrlich, Maximilian Weininger, et~al. 2017.
\newblock \href {https://doi.org/10.1038/nmeth.4153} {Building {ProteomeTools} based on a complete synthetic human proteome}.
\newblock \emph{Nature Methods}, 14(3):259--262.

\end{thebibliography}

\clearpage
\onecolumn
\appendix
\raggedbottom
\crefalias{section}{appendix}\crefalias{subsection}{appendix}\crefalias{subsubsection}{appendix}

\renewcommand{\topfraction}{0.9}
\renewcommand{\dbltopfraction}{0.9}
\renewcommand{\textfraction}{0.08}
\renewcommand{\floatpagefraction}{0.85}
\renewcommand{\dblfloatpagefraction}{0.85}
\setcounter{topnumber}{3}
\setcounter{dbltopnumber}{3}
\setcounter{totalnumber}{5}

\setcounter{table}{0}
\renewcommand{\thetable}{S\arabic{table}}
\setcounter{figure}{0}
\renewcommand{\thefigure}{S\arabic{figure}}

\noindent\textbf{Appendix guide.} The complete catalog and performance tables are in \cref{app:tasks}, followed by the protocol (\cref{sec:supp_protocol}), benchmark analyses (\cref{app:benchmark_analysis}), transfer (\cref{app:transfer}), scaling (\cref{app:capacity}), written computations (\cref{app:weights}) and controls (\cref{app:controls}). $N$ is the feedback budget; written-model scores use three runs. Intervals are 95\% confidence intervals; $\pm$ denotes standard deviation.

\section{Task catalog and complete results}
\label{app:tasks}

BioWSP contains \nTasks{} tasks in \nDomains{} biomedical domains. The two tables below use the same task names, IDs and row order to connect each prediction problem to its complete results.

\subsection{Complete task catalog}
\label{app:catalog}

\begingroup
\setlength{\LTleft}{0pt}\setlength{\LTright}{\fill}
\setlength{\LTcapwidth}{\textwidth}
\setlength{\tabcolsep}{3pt}
\renewcommand{\arraystretch}{1.07}
\fontsize{7.6}{8.9}\selectfont
\begin{longtable}{@{}L{1.15cm}L{5.05cm}L{7.15cm}L{2.00cm}@{}}
\caption{\textbf{Complete catalog of all 74 BioWSP tasks.} Tasks are grouped by domain in the order of \cref{fig:overview}. IDs retain the numbering of the candidate task set and need not be consecutive (\cref{app:data_sources}). $\downarrow$ marks error metrics, for which lower is better.}\label{tab:app_catalog}\\
\toprule
ID & Task name & Dataset / source & Primary metric \\
\midrule
\endfirsthead
\caption[]{\textbf{Complete catalog of all 74 BioWSP tasks (continued).}}\\
\toprule
ID & Task name & Dataset / source & Primary metric \\
\midrule
\endhead
\midrule
\multicolumn{4}{r@{}}{\emph{Continued on the next page}} \\
\endfoot
\bottomrule
\endlastfoot
\addlinespace[2pt]
\multicolumn{4}{@{}l}{\textbf{NUC: DNA sequence function}} \\*
NUC-01 & Splice donor detection & Nucleotide Transformer revised benchmark, splice sites, 600 bp~\citep{dallatorre2024nucleotide} & AUROC \\
NUC-02 & Splice acceptor detection & Nucleotide Transformer revised benchmark, splice sites, 600 bp~\citep{dallatorre2024nucleotide} & AUROC \\
NUC-03 & Promoter detection (all) & EPD promoters, 300 bp~\citep{dallatorre2024nucleotide,dreos2015epd} & AUROC \\
NUC-04 & TATA promoter detection & EPD promoters, 300 bp; TATA-box subset~\citep{dallatorre2024nucleotide,dreos2015epd} & AUROC \\
NUC-05 & TATA-less promoter detection & EPD promoters, 300 bp; non-TATA subset~\citep{dallatorre2024nucleotide,dreos2015epd} & AUROC \\
NUC-06 & Enhancer classification & SCREEN candidate enhancers, 400 bp~\citep{dallatorre2024nucleotide,encode2020expanded} & AUROC \\
NUC-07 & H3K4me3 peak prediction & ENCODE ChIP-seq peaks in K562, 1 kb~\citep{dallatorre2024nucleotide,encode2020expanded} & AUROC \\
NUC-08 & H3K36me3 peak prediction & ENCODE ChIP-seq peaks in K562, 1 kb~\citep{dallatorre2024nucleotide,encode2020expanded} & AUROC \\
NUC-14 & CTCF motif-site occupancy (PC-3) & ENCODE ChIP-seq with HOCOMOCO v12 motifs~\citep{encode2020expanded,vorontsov2024hocomoco} & AUPRC \\
\addlinespace[2pt]
\multicolumn{4}{@{}l}{\textbf{3DG: Three-dimensional genome organization}} \\*
3DG-01 & CTCF chromatin-loop pairing & Hi-C loops and CTCF peaks in GM12878~\citep[GEO GSE63525;][]{rao2014map} & AUPRC \\
3DG-02 & Strong chromatin insulation boundaries & Hi-C domain boundaries~\citep[GEO GSE63525;][]{rao2014map} & AUPRC \\
3DG-03 & Enhancer--promoter contact & Promoter capture Hi-C~\citep{javierre2016lineage}; \href{https://osf.io/u8tzp/}{OSF u8tzp} & AUPRC \\
\addlinespace[2pt]
\multicolumn{4}{@{}l}{\textbf{EPI: DNA methylation}} \\*
EPI-01 & Blood methylation age & Blood methylation arrays~\citep[GEO GSE87571;][]{johansson2013aging} & MAE$\downarrow$ \\
EPI-02 & Smoking from blood methylation & Blood methylation arrays~\citep[GEO GSE85210; external cohort GSE50660;][]{su2016smoking,tsaprouni2014smoking} & AUROC \\
EPI-03 & Methylation cell-lineage typing & Methylation atlas of human cell types~\citep[GEO GSE186458;][]{loyfer2023methylation} & Macro-F1 \\
\addlinespace[2pt]
\multicolumn{4}{@{}l}{\textbf{GEN: Human genetics and recombination}} \\*
GEN-01 & Gene haploinsufficiency & ClinGen dosage-sensitivity curation with GTEx expression~\citep{rehm2015clingen,gtex2020atlas} & AUROC \\
GEN-02 & Detected meiotic crossover-event density & Sperm-seq crossovers, 31,228 gametes of 20 donors~\citep[Zenodo 3561081;][]{bell2020meiosis} & Spearman \\
GEN-04 & Cross-ancestry GWAS replication & Pan-UK Biobank GWAS summary statistics~\citep{karczewski2025panuk} & AUPRC \\
GEN-05 & Cross-ancestry tag-SNP transfer & 1000 Genomes 30$\times$ and the GWAS Catalog~\citep{byrskabishop2022genomes,cerezo2025gwascatalog} & AUPRC \\
\addlinespace[2pt]
\multicolumn{4}{@{}l}{\textbf{VAR: Human variant effects}} \\*
VAR-01 & Splice disruption (MFASS) & MFASS splicing assay~\citep[GEO GSE120695;][]{chong2019mfass} & AUPRC \\
\addlinespace[2pt]
\multicolumn{4}{@{}l}{\textbf{RNA: RNA binding}} \\*
RNA-03 & RBFOX2 binding (eCLIP) & ENCODE RBFOX2 eCLIP~\citep[ENCSR756CKJ, ENCSR987FTF;][]{vannostrand2020binding} & AUPRC \\
\addlinespace[2pt]
\multicolumn{4}{@{}l}{\textbf{PRO: Protein sequence properties}} \\*
PRO-01 & Sec/SPI signal-peptide detection & SignalP 6.0 data sets~\citep{teufel2022signalp} & AUROC \\
PRO-02 & Intrinsic disorder (CAID2) & CAID2 disorder references~\citep{caid2023round2} & AUPRC \\
PRO-05 & Protein subcellular localization & DeepLoc 2.0 data and the Human Protein Atlas~\citep{thumuluri2022deeploc,thul2017subcellular} & Macro-AUPRC \\
PRO-06 & Three-state secondary structure (CB513) & CB513 secondary-structure set~\citep[distributed by JPred;][]{cuff1999secondary,drozdetskiy2015jpred4} & Accuracy \\
\addlinespace[2pt]
\multicolumn{4}{@{}l}{\textbf{PPI: Protein–protein interactions}} \\*
PPI-02 & Protein binding $\Delta\Delta G$ (SKEMPI 2.0) & SKEMPI 2.0~\citep{jankauskaite2019skempi} & MAE$\downarrow$ \\
\addlinespace[2pt]
\multicolumn{4}{@{}l}{\textbf{PRT: Analytical proteomics}} \\*
PRT-01 & Calibrated peptide retention time & ProteomeTools retention times~\citep[PRIDE PXD004732;][]{zolg2017proteometools} & MAE$\downarrow$ \\
PRT-02 & Peptide collision cross section & Peptide collisional cross sections~\citep[PRIDE PXD019086, PXD010012;][]{meier2021ccs,meier2018pasef} & MAE$\downarrow$ \\
PRT-03 & Peptide fragment-ion intensity & ProteomeTools HCD spectra~\citep[Figshare 6860261;][]{gessulat2019prosit} & Spectrum cosine \\
\addlinespace[2pt]
\multicolumn{4}{@{}l}{\textbf{MOL: Small-molecule properties}} \\*
MOL-04 & Aqueous solubility (AqSolDB) & AqSolDB~\citep[Harvard Dataverse, doi:10.7910/DVN/OVHAW8;][]{sorkun2019aqsoldb} & RMSE$\downarrow$ \\
\addlinespace[2pt]
\multicolumn{4}{@{}l}{\textbf{GLY: Glycobiology}} \\*
GLY-01 & Hepatocellular carcinoma (N-glycans) & Serum N-glycome cohort~\citep[PMC12923677;][]{fu2026glycomics}; \href{https://github.com/fubin1999/HCC-N-glycome/tree/054a9164b1daca1d7be26b7b138d482c3da1a202}{authors' data repository} & AUROC \\
\addlinespace[2pt]
\multicolumn{4}{@{}l}{\textbf{MET: Metabolomics}} \\*
MET-03 & Exercise state (blood metabolites) & Metabolomics Workbench ST003662~\citep{schoeny2025metabolome} & AUROC \\
MET-07 & Cancer-associated muscle wasting & Urine NMR in cancer cachexia~\citep{eisner2011cachexia} & AUROC \\
MET-08 & Lung nodule malignancy & Serum metabolomics of pulmonary nodules~\citep{yao2023pulmonary} & AUROC \\
MET-09 & Early gastric cancer & Plasma metabolomics of gastric cancer~\citep{bai2026gastric}; \href{https://github.com/liyibai123/GC_Metabolomics/tree/3d3264e8f0e0c0ae47c859345baac940e915922d}{authors' data repository} & AUROC \\
MET-10 & Colorectal cancer (fecal lipids) & Metabolomics Workbench ST003798~\citep{alboniga2025metabolic} & AUROC \\
\addlinespace[2pt]
\multicolumn{4}{@{}l}{\textbf{DEV: Developmental genetics}} \\*
DEV-01 & Early mouse knockout lethality & Embryonic-lethal knockout screen~\citep[BioStudies S-BSST293;][]{cacheiro2020essentiality} & AUROC \\
\addlinespace[2pt]
\multicolumn{4}{@{}l}{\textbf{CEL: Single-cell transcriptomics}} \\*
CEL-01 & PBMC typing (10x CITE-seq 10k) & 10x CITE-seq PBMC 10k~\citep{10x2019pbmc10k} & Macro-F1 \\
CEL-02 & PBMC typing (10x CITE-seq 5k) & 10x CITE-seq PBMC 5k~\citep{10x2019pbmc5k} & Macro-F1 \\
CEL-03 & PBMC typing (Hao, 7 populations) & 228-antibody CITE-seq, eight donors~\citep{hao2021integrated} & Macro-F1 \\
CEL-04 & PBMC typing (Zheng, 8 populations) & Bead-purified PBMC populations~\citep{zheng2017massively} & Macro-F1 \\
CEL-05 & PBMC typing (Hao, 16 populations) & 228-antibody CITE-seq, eight donors; sixteen populations~\citep{hao2021integrated} & Macro-F1 \\
CEL-06 & Pancreatic cell typing (Baron) & inDrop pancreatic islets~\citep{baron2016single} & Macro-F1 \\
\addlinespace[2pt]
\multicolumn{4}{@{}l}{\textbf{CYT: Mass cytometry}} \\*
CYT-01 & Bone-marrow typing (32 markers) & Levine 32-marker CyTOF~\citep[HDCytoData EH2240;][]{levine2015phenotypic,weber2019hdcytodata} & Macro-F1 \\
CYT-02 & Bone-marrow typing (13 markers) & Levine 13-marker CyTOF~\citep[HDCytoData EH2242;][]{levine2015phenotypic,weber2019hdcytodata} & Macro-F1 \\
CYT-03 & BCR/FcR stimulation detection & Bodenmiller BCR-XL CyTOF~\citep[HDCytoData EH2254;][]{bodenmiller2012multiplexed,weber2019hdcytodata} & AUROC \\
\addlinespace[2pt]
\multicolumn{4}{@{}l}{\textbf{SPA: Spatial transcriptomics}} \\*
SPA-01 & DLPFC cortical layer assignment & spatialLIBD DLPFC Visium~\citep{maynard2021spatial} & Macro-F1 \\
SPA-04 & Breast tissue-compartment typing & Breast cancer Visium sections~\citep[Zenodo 4739739;][]{wu2021breastatlas} & Macro-F1 \\
\addlinespace[2pt]
\multicolumn{4}{@{}l}{\textbf{PAT: Pathology morphometry}} \\*
PAT-01 & Breast-lesion malignancy (WDBC) & Breast Cancer Wisconsin Diagnostic~\citep[UCI;][]{wolberg1993wdbc} & AUROC \\
PAT-03 & Nucleus typing (MoNuSAC) & MoNuSAC 2020~\citep{verma2021monusac} & Macro-F1 \\
\addlinespace[2pt]
\multicolumn{4}{@{}l}{\textbf{MIC: Microbiome}} \\*
MIC-01 & Colorectal cancer (gut microbiome) & curatedMetagenomicData 3.20.0, gut metagenomes~\citep{pasolli2017curated} & AUROC \\
MIC-03 & Microbiome body-site classification & curatedMetagenomicData 3.20.0, body sites~\citep{pasolli2017curated} & Macro-F1 \\
\addlinespace[2pt]
\multicolumn{4}{@{}l}{\textbf{ECG: Electrocardiography}} \\*
ECG-01 & Heartbeat type (MIT-BIH) & MIT-BIH Arrhythmia Database 1.0.0~\citep[PhysioNet;][]{moody2005mitbihdataset,moody2001mitbih} & Macro-F1 \\
ECG-02 & Atrial fibrillation (MIT-BIH AFDB) & MIT-BIH Atrial Fibrillation Database 1.0.0~\citep[PhysioNet;][]{moody2000afdbdataset,moody1983afib} & AUPRC \\
ECG-03 & MI-related ECG label (PTB-XL) & PTB-XL 1.0.3 and PTB-XL+ 1.0.1~\citep[PhysioNet;][]{wagner2022ptbxldataset,wagner2020ptbxl,strodthoff2023ptbxlplusdataset,strodthoff2023ptbxlplus} & AUROC \\
\addlinespace[2pt]
\multicolumn{4}{@{}l}{\textbf{EEG: Electroencephalography}} \\*
EEG-01 & Sleep staging (Sleep-EDF) & Sleep-EDF Expanded 1.0.0~\citep[PhysioNet;][]{kemp2013sleepedfdataset,kemp2000sleep} & Macro-F1 \\
EEG-02 & Ictal EEG detection (CHB-MIT) & CHB-MIT Scalp EEG Database 1.0.0~\citep[PhysioNet;][]{guttag2010chbmit,shoeb2009seizure} & AUPRC \\
EEG-03 & Left/right motor imagery (EEG) & EEG Motor Movement/Imagery 1.0.0~\citep[PhysioNet;][]{schalk2009eegmmidb,schalk2004bci2000} & Bal.\ accuracy \\
\addlinespace[2pt]
\multicolumn{4}{@{}l}{\textbf{PCG: Phonocardiography}} \\*
PCG-01 & Heart murmur (CirCor DigiScope) & CirCor DigiScope heart sounds 1.0.3~\citep[PhysioNet;][]{oliveira2022circorsource,oliveira2022circor} & AUPRC (unit-wt.) \\
\addlinespace[2pt]
\multicolumn{4}{@{}l}{\textbf{GAI: Gait analysis}} \\*
GAI-01 & Parkinson disease from gait & Gait in Parkinson's Disease 1.0.0~\citep[PhysioNet;][]{hausdorff2008gait,yogev2005dualtasking,hausdorff2007rhythmic,frenkeltoledo2005treadmill} & AUROC \\
\addlinespace[2pt]
\multicolumn{4}{@{}l}{\textbf{EX: Exercise physiology}} \\*
EX-04 & Peak oxygen uptake (treadmill) & Treadmill exercise testing 1.0.1~\citep[PhysioNet;][]{mongin2021treadmill,mongin2023recovery} & MAE$\downarrow$ (unit-wt.) \\
\addlinespace[2pt]
\multicolumn{4}{@{}l}{\textbf{CLN: Clinical measurements}} \\*
CLN-01 & Diabetes status (BRFSS 2015) & CDC BRFSS 2015, health-indicator subset~\citep[UCI 891;][]{cdc2015brfss,teboul2021diabetes,uci2017diabetes} & AUROC \\
CLN-02 & Sepsis (PhysioNet 2019) & PhysioNet/CinC Challenge 2019, hospital A~\citep{reyna2020early} & AUROC \\
CLN-03 & In-hospital mortality (PhysioNet) & PhysioNet/CinC Challenge 2012~\citep{silva2012mortality} & AUROC \\
CLN-04 & Elevated liver stiffness (NHANES) & NHANES liver elastography, 2017--March 2020 for train/dev and August 2021--August 2023 for test~\citep{nchs2022plux,nchs2024luxl} & AUROC \\
CLN-05 & Coronary heart disease or MI (BRFSS 2025) & CDC BRFSS 2025~\citep{cdc2025brfss} & AUROC \\
CLN-06 & Neonatal mortality (0--27 days) & NCHS linked birth and infant death files, 2022 birth cohort for train/dev, 2023 birth cohort for test~\citep{nchsndvitalstats} & AUROC \\
CLN-07 & Hepatic steatosis (NHANES) & NHANES 2017--March 2020~\citep{nchs2022plux} & AUROC \\
CLN-08 & Viral vs bacterial respiratory illness & Blood expression in respiratory infection~\citep[GEO GSE63990;][]{tsalik2016respiratory} & AUPRC \\
CLN-09 & Pathological complete response (I-SPY2) & I-SPY2 protein arrays~\citep[GEO GSE196093;][]{wolf2022ispy} & AUROC \\
CLN-10 & Five-year all-cause mortality (METABRIC) & METABRIC~\citep[cBioPortal;][]{curtis2012metabric} & AUROC \\
CLN-11 & Neonatal intensive care admission & NCHS natality public-use files, 2022 for train, 2023 for dev, 2024 for test~\citep{nchsndvitalstats} & AUROC \\
CLN-12 & Neonatal assisted ventilation ($>6$ h) & NCHS natality public-use files, 2022 for train, 2023 for dev, 2024 for test~\citep{nchsndvitalstats} & AUROC \\
CLN-13 & Bronchodilator FEV$_1$ response & NHANES spirometry, 2007--2012~\citep{nchs2011spxe,nchs2011spxf,nchs2014spxg} & MAE$\downarrow$ \\
\end{longtable}
\endgroup

\clearpage
\subsection{Complete performance on all 74 tasks}
\label{app:pertask}

\Cref{tab:app_tasks} gives the per-task values behind \cref{fig:overview,fig:strength,tab:summary}. All 74 tasks appear once, in exactly the order of \cref{tab:app_catalog}. Detailed comparisons with supervised learning and analyses of feedback follow in \cref{app:benchmark_analysis}.

\begingroup
\setlength{\LTleft}{0pt}\setlength{\LTright}{\fill}
\setlength{\LTcapwidth}{\textwidth}
\setlength{\tabcolsep}{2pt}
\renewcommand{\arraystretch}{1.07}
\fontsize{7.5}{8.8}\selectfont
\begin{longtable}{@{}L{1.15cm}L{3.62cm}L{1.35cm}R{0.75cm}R{0.80cm}L{3.12cm}R{0.75cm}R{0.75cm}R{0.75cm}R{0.75cm}R{0.75cm}@{}}
\caption{\textbf{Complete performance on all 74 BioWSP tasks.} Rows follow \cref{tab:app_catalog}. All written-model scores are means over three construction runs in the task's primary metric. The table reports the trivial baseline, trained reference, best expert rule where available, and both agents at $N=0$ and $N=10$. Bold marks a written model better than the expert rule. $\downarrow$: lower is better. A dash means that no expert-rule comparator is available; expert rules are summarized in \cref{app:rules}.}\label{tab:app_tasks}\\
\toprule
 & & & & & \multicolumn{2}{c}{Best expert rule} & \multicolumn{2}{c}{Opus} & \multicolumn{2}{c}{Astra} \\
\cmidrule(lr){6-7}\cmidrule(lr){8-9}\cmidrule(l){10-11}
ID & Task name & Metric & Base. & Ref. & Rule & Score & $N{=}0$ & $N{=}10$ & $N{=}0$ & $N{=}10$ \\
\midrule
\endfirsthead
\caption[]{\textbf{Complete performance on all 74 BioWSP tasks (continued).}}\\
\toprule
 & & & & & \multicolumn{2}{c}{Best expert rule} & \multicolumn{2}{c}{Opus} & \multicolumn{2}{c}{Astra} \\
\cmidrule(lr){6-7}\cmidrule(lr){8-9}\cmidrule(l){10-11}
ID & Task name & Metric & Base. & Ref. & Rule & Score & $N{=}0$ & $N{=}10$ & $N{=}0$ & $N{=}10$ \\
\midrule
\endhead
\midrule
\multicolumn{11}{r@{}}{\emph{Continued on the next page}} \\
\endfoot
\bottomrule
\endlastfoot
\addlinespace[2pt]
\multicolumn{11}{@{}l}{\textbf{NUC: DNA sequence function}} \\*
NUC-01 & Splice donor detection & AUROC & 0.500 & 0.982 & Donor consensus MAG$|$GTRAGT & 0.874 & \textbf{0.951} & \textbf{0.994} & \textbf{0.978} & \textbf{0.995} \\
NUC-02 & Splice acceptor detection & AUROC & 0.500 & 0.969 & Pyrimidine tract + YAG$|$G & 0.842 & \textbf{0.908} & \textbf{0.987} & \textbf{0.968} & \textbf{0.991} \\
NUC-03 & Promoter detection (all) & AUROC & 0.500 & 0.927 & CpG count & 0.870 & \textbf{0.902} & \textbf{0.912} & \textbf{0.902} & \textbf{0.913} \\
NUC-04 & TATA promoter detection & AUROC & 0.500 & 0.974 & TATA-box consensus & 0.664 & \textbf{0.932} & \textbf{0.943} & \textbf{0.891} & \textbf{0.975} \\
NUC-05 & TATA-less promoter detection & AUROC & 0.500 & 0.932 & CpG count & 0.879 & \textbf{0.913} & \textbf{0.930} & \textbf{0.921} & \textbf{0.932} \\
NUC-06 & Enhancer classification & AUROC & 0.500 & 0.784 & CpG count & 0.630 & \textbf{0.729} & \textbf{0.742} & \textbf{0.714} & \textbf{0.727} \\
NUC-07 & H3K4me3 peak prediction & AUROC & 0.500 & 0.771 & CpG count & 0.837 & 0.831 & \textbf{0.838} & \textbf{0.840} & \textbf{0.841} \\
NUC-08 & H3K36me3 peak prediction & AUROC & 0.500 & 0.757 & GC count & 0.726 & 0.723 & \textbf{0.728} & \textbf{0.727} & \textbf{0.728} \\
NUC-14 & CTCF motif-site occupancy (PC-3) & AUPRC & 0.137 & 0.911 & DNase signal & 0.776 & \textbf{0.812} & \textbf{0.833} & \textbf{0.843} & \textbf{0.876} \\
\addlinespace[2pt]
\multicolumn{11}{@{}l}{\textbf{3DG: Three-dimensional genome organization}} \\*
3DG-01 & CTCF chromatin-loop pairing & AUPRC & 0.002 & 0.075 & Convergent CTCF motifs & 0.023 & \textbf{0.063} & \textbf{0.070} & \textbf{0.070} & \textbf{0.072} \\
3DG-02 & Strong chromatin insulation boundaries & AUPRC & 0.002 & 0.290 & CTCF + cohesin occupancy & 0.035 & \textbf{0.069} & \textbf{0.209} & \textbf{0.066} & \textbf{0.192} \\
3DG-03 & Enhancer--promoter contact & AUPRC & 0.046 & 0.236 & Distance decay & 0.111 & \textbf{0.147} & \textbf{0.176} & \textbf{0.150} & \textbf{0.187} \\
\addlinespace[2pt]
\multicolumn{11}{@{}l}{\textbf{EPI: DNA methylation}} \\*
EPI-01 & Blood methylation age & MAE$\downarrow$ & 18.35 & 4.165 & -- & -- & 6.464 & 3.954 & 4.931 & 5.042 \\
EPI-02 & Smoking from blood methylation & AUROC & 0.500 & 0.963 & AHRR cg05575921 & 0.964 & \textbf{0.970} & \textbf{0.968} & \textbf{0.976} & \textbf{0.975} \\
EPI-03 & Methylation cell-lineage typing & Macro-F1 & 0.076 & 0.826 & -- & -- & 0.559 & 0.593 & 0.473 & 0.522 \\
\addlinespace[2pt]
\multicolumn{11}{@{}l}{\textbf{GEN: Human genetics and recombination}} \\*
GEN-01 & Gene haploinsufficiency & AUROC & 0.500 & 0.854 & Expression breadth & 0.864 & \textbf{0.875} & \textbf{0.877} & \textbf{0.883} & \textbf{0.870} \\
GEN-02 & Detected meiotic crossover-event density & Spearman & 0.000 & 0.713 & -- & -- & 0.777 & 0.796 & 0.754 & 0.733 \\
GEN-04 & Cross-ancestry GWAS replication & AUPRC & 0.003 & 0.393 & Expected power & 0.399 & 0.345 & 0.388 & 0.392 & 0.370 \\
GEN-05 & Cross-ancestry tag-SNP transfer & AUPRC & 0.320 & 0.930 & Source-population LD & 0.625 & \textbf{0.909} & \textbf{0.907} & \textbf{0.893} & \textbf{0.923} \\
\addlinespace[2pt]
\multicolumn{11}{@{}l}{\textbf{VAR: Human variant effects}} \\*
VAR-01 & Splice disruption (MFASS) & AUPRC & 0.039 & 0.165 & -- & -- & 0.305 & 0.314 & 0.312 & 0.301 \\
\addlinespace[2pt]
\multicolumn{11}{@{}l}{\textbf{RNA: RNA binding}} \\*
RNA-03 & RBFOX2 binding (eCLIP) & AUPRC & 0.200 & 0.538 & -- & -- & 0.485 & 0.533 & 0.473 & 0.517 \\
\addlinespace[2pt]
\multicolumn{11}{@{}l}{\textbf{PRO: Protein sequence properties}} \\*
PRO-01 & Sec/SPI signal-peptide detection & AUROC & 0.500 & 0.953 & -- & -- & 0.988 & 0.994 & 0.977 & 0.986 \\
PRO-02 & Intrinsic disorder (CAID2) & AUPRC & 0.301 & 0.859 & -- & -- & 0.817 & 0.858 & 0.852 & 0.868 \\
PRO-05 & Protein subcellular localization & Macro-AUPRC & 0.204 & 0.278 & -- & -- & 0.323 & 0.335 & 0.317 & 0.331 \\
PRO-06 & Three-state secondary structure (CB513) & Accuracy & 0.456 & 0.644 & -- & -- & 0.608 & 0.622 & 0.598 & 0.612 \\
\addlinespace[2pt]
\multicolumn{11}{@{}l}{\textbf{PPI: Protein–protein interactions}} \\*
PPI-02 & Protein binding $\Delta\Delta G$ (SKEMPI 2.0) & MAE$\downarrow$ & 0.742 & 0.646 & -- & -- & 0.670 & 0.693 & 0.765 & 0.731 \\
\addlinespace[2pt]
\multicolumn{11}{@{}l}{\textbf{PRT: Analytical proteomics}} \\*
PRT-01 & Calibrated peptide retention time & MAE$\downarrow$ & 9.761 & 2.114 & Scaled Dwivedi index & 3.686 & 4.319 & \textbf{2.867} & 3.762 & \textbf{2.903} \\
PRT-02 & Peptide collision cross section & MAE$\downarrow$ & 86.64 & 11.12 & -- & -- & 26.46 & 17.39 & 18.33 & 14.88 \\
PRT-03 & Peptide fragment-ion intensity & Spectrum cosine & 0.390 & 0.878 & -- & -- & 0.642 & 0.631 & 0.649 & 0.666 \\
\addlinespace[2pt]
\multicolumn{11}{@{}l}{\textbf{MOL: Small-molecule properties}} \\*
MOL-04 & Aqueous solubility (AqSolDB) & RMSE$\downarrow$ & 2.175 & 0.933 & ESOL equation & 1.214 & 1.268 & \textbf{1.163} & 1.468 & \textbf{1.116} \\
\addlinespace[2pt]
\multicolumn{11}{@{}l}{\textbf{GLY: Glycobiology}} \\*
GLY-01 & Hepatocellular carcinoma (N-glycans) & AUROC & 0.500 & 0.771 & -- & -- & 0.597 & 0.560 & 0.784 & 0.745 \\
\addlinespace[2pt]
\multicolumn{11}{@{}l}{\textbf{MET: Metabolomics}} \\*
MET-03 & Exercise state (blood metabolites) & AUROC & 0.500 & 0.996 & Lactate & 0.886 & \textbf{0.887} & \textbf{0.945} & \textbf{0.963} & \textbf{0.974} \\
MET-07 & Cancer-associated muscle wasting & AUROC & 0.500 & 0.750 & -- & -- & 0.732 & 0.738 & 0.298 & 0.768 \\
MET-08 & Lung nodule malignancy & AUROC & 0.500 & 0.960 & Lactate & 0.786 & 0.507 & \textbf{0.955} & \textbf{0.845} & \textbf{0.924} \\
MET-09 & Early gastric cancer & AUROC & 0.500 & 0.933 & -- & -- & 0.377 & 0.846 & 0.530 & 0.871 \\
MET-10 & Colorectal cancer (fecal lipids) & AUROC & 0.500 & 0.704 & -- & -- & 0.559 & 0.559 & 0.547 & 0.550 \\
\addlinespace[2pt]
\multicolumn{11}{@{}l}{\textbf{DEV: Developmental genetics}} \\*
DEV-01 & Early mouse knockout lethality & AUROC & 0.500 & 0.902 & Cell essentiality & 0.874 & \textbf{0.899} & \textbf{0.894} & \textbf{0.902} & \textbf{0.882} \\
\addlinespace[2pt]
\multicolumn{11}{@{}l}{\textbf{CEL: Single-cell transcriptomics}} \\*
CEL-01 & PBMC typing (10x CITE-seq 10k) & Macro-F1 & 0.061 & 0.862 & Canonical marker scores & 0.720 & \textbf{0.845} & \textbf{0.892} & \textbf{0.869} & \textbf{0.880} \\
CEL-02 & PBMC typing (10x CITE-seq 5k) & Macro-F1 & 0.067 & 0.729 & Canonical marker scores & 0.685 & \textbf{0.783} & \textbf{0.846} & \textbf{0.790} & \textbf{0.831} \\
CEL-03 & PBMC typing (Hao, 7 populations) & Macro-F1 & 0.072 & 0.923 & Canonical marker scores & 0.620 & \textbf{0.832} & \textbf{0.881} & \textbf{0.804} & \textbf{0.864} \\
CEL-04 & PBMC typing (Zheng, 8 populations) & Macro-F1 & 0.028 & 0.964 & Canonical marker scores & 0.668 & \textbf{0.812} & \textbf{0.824} & \textbf{0.794} & \textbf{0.819} \\
CEL-05 & PBMC typing (Hao, 16 populations) & Macro-F1 & 0.029 & 0.882 & Canonical marker scores & 0.561 & \textbf{0.830} & \textbf{0.849} & \textbf{0.769} & \textbf{0.845} \\
CEL-06 & Pancreatic cell typing (Baron) & Macro-F1 & 0.057 & 0.979 & Canonical marker scores & 0.899 & \textbf{0.958} & \textbf{0.965} & \textbf{0.956} & \textbf{0.969} \\
\addlinespace[2pt]
\multicolumn{11}{@{}l}{\textbf{CYT: Mass cytometry}} \\*
CYT-01 & Bone-marrow typing (32 markers) & Macro-F1 & 0.029 & 0.990 & Canonical marker gates & 0.570 & \textbf{0.572} & \textbf{0.928} & \textbf{0.724} & \textbf{0.976} \\
CYT-02 & Bone-marrow typing (13 markers) & Macro-F1 & 0.013 & 0.927 & Canonical marker gates & 0.321 & \textbf{0.469} & \textbf{0.683} & \textbf{0.412} & \textbf{0.813} \\
CYT-03 & BCR/FcR stimulation detection & AUROC & 0.500 & 0.822 & Mean BCR phospho-signal & 0.493 & \textbf{0.579} & \textbf{0.733} & \textbf{0.524} & \textbf{0.654} \\
\addlinespace[2pt]
\multicolumn{11}{@{}l}{\textbf{SPA: Spatial transcriptomics}} \\*
SPA-01 & DLPFC cortical layer assignment & Macro-F1 & 0.057 & 0.547 & Layer marker panel & 0.154 & \textbf{0.478} & \textbf{0.537} & \textbf{0.449} & \textbf{0.472} \\
SPA-04 & Breast tissue-compartment typing & Macro-F1 & 0.316 & 0.333 & -- & -- & 0.447 & 0.490 & 0.450 & 0.419 \\
\addlinespace[2pt]
\multicolumn{11}{@{}l}{\textbf{PAT: Pathology morphometry}} \\*
PAT-01 & Breast-lesion malignancy (WDBC) & AUROC & 0.500 & 0.991 & Size and concavity & 0.978 & \textbf{0.991} & \textbf{0.992} & \textbf{0.994} & \textbf{0.997} \\
PAT-03 & Nucleus typing (MoNuSAC) & Macro-F1 & 0.167 & 0.851 & Nuclear area & 0.452 & 0.426 & \textbf{0.574} & \textbf{0.501} & \textbf{0.660} \\
\addlinespace[2pt]
\multicolumn{11}{@{}l}{\textbf{MIC: Microbiome}} \\*
MIC-01 & Colorectal cancer (gut microbiome) & AUROC & 0.500 & 0.733 & GMHI (38 species) & 0.532 & \textbf{0.661} & \textbf{0.675} & \textbf{0.663} & \textbf{0.680} \\
MIC-03 & Microbiome body-site classification & Macro-F1 & 0.192 & 0.899 & Indicator species & 0.624 & \textbf{0.863} & \textbf{0.888} & \textbf{0.826} & \textbf{0.876} \\
\addlinespace[2pt]
\multicolumn{11}{@{}l}{\textbf{ECG: Electrocardiography}} \\*
ECG-01 & Heartbeat type (MIT-BIH) & Macro-F1 & 0.239 & 0.541 & Prematurity and QRS shape & 0.484 & \textbf{0.504} & \textbf{0.498} & \textbf{0.531} & 0.414 \\
ECG-02 & Atrial fibrillation (MIT-BIH AFDB) & AUPRC & 0.348 & 0.838 & RR irregularity (RMSSD) & 0.758 & \textbf{0.927} & \textbf{0.939} & \textbf{0.914} & \textbf{0.923} \\
ECG-03 & MI-related ECG label (PTB-XL) & AUROC & 0.500 & 0.877 & QS-type-complex count & 0.672 & \textbf{0.731} & \textbf{0.794} & \textbf{0.812} & \textbf{0.835} \\
\addlinespace[2pt]
\multicolumn{11}{@{}l}{\textbf{EEG: Electroencephalography}} \\*
EEG-01 & Sleep staging (Sleep-EDF) & Macro-F1 & 0.163 & 0.719 & Slow-wave share & 0.177 & \textbf{0.549} & \textbf{0.607} & \textbf{0.475} & \textbf{0.592} \\
EEG-02 & Ictal EEG detection (CHB-MIT) & AUPRC & 0.002 & 0.221 & Line length & 0.011 & \textbf{0.040} & \textbf{0.015} & \textbf{0.019} & \textbf{0.020} \\
EEG-03 & Left/right motor imagery (EEG) & Bal.\ accuracy & 0.500 & 0.545 & Mu-rhythm asymmetry & 0.530 & \textbf{0.554} & \textbf{0.561} & \textbf{0.548} & \textbf{0.572} \\
\addlinespace[2pt]
\multicolumn{11}{@{}l}{\textbf{PCG: Phonocardiography}} \\*
PCG-01 & Heart murmur (CirCor DigiScope) & AUPRC (unit-wt.) & 0.141 & 0.439 & -- & -- & 0.194 & 0.272 & 0.177 & 0.313 \\
\addlinespace[2pt]
\multicolumn{11}{@{}l}{\textbf{GAI: Gait analysis}} \\*
GAI-01 & Parkinson disease from gait & AUROC & 0.500 & 0.742 & -- & -- & 0.773 & 0.755 & 0.767 & 0.736 \\
\addlinespace[2pt]
\multicolumn{11}{@{}l}{\textbf{EX: Exercise physiology}} \\*
EX-04 & Peak oxygen uptake (treadmill) & MAE$\downarrow$ (unit-wt.) & 7.013 & 5.061 & -- & -- & 5.572 & 5.556 & 6.888 & 5.568 \\
\addlinespace[2pt]
\multicolumn{11}{@{}l}{\textbf{CLN: Clinical measurements}} \\*
CLN-01 & Diabetes status (BRFSS 2015) & AUROC & 0.500 & 0.822 & ADA risk test & 0.759 & \textbf{0.825} & \textbf{0.825} & \textbf{0.825} & \textbf{0.825} \\
CLN-02 & Sepsis (PhysioNet 2019) & AUROC & 0.500 & 0.751 & NEWS2 (partial) & 0.652 & \textbf{0.708} & \textbf{0.723} & \textbf{0.713} & \textbf{0.734} \\
CLN-03 & In-hospital mortality (PhysioNet) & AUROC & 0.500 & 0.854 & Partial SAPS-I (0--48 h) & 0.673 & \textbf{0.829} & \textbf{0.834} & \textbf{0.831} & \textbf{0.843} \\
CLN-04 & Elevated liver stiffness (NHANES) & AUROC & 0.500 & 0.794 & FIB-4 & 0.603 & \textbf{0.783} & \textbf{0.783} & \textbf{0.780} & \textbf{0.781} \\
CLN-05 & Coronary heart disease or MI (BRFSS 2025) & AUROC & 0.500 & 0.838 & -- & -- & 0.835 & 0.838 & 0.836 & 0.837 \\
CLN-06 & Neonatal mortality (0--27 days) & AUROC & 0.500 & 0.923 & Birth weight and gestation & 0.919 & \textbf{0.935} & \textbf{0.936} & \textbf{0.938} & \textbf{0.939} \\
CLN-07 & Hepatic steatosis (NHANES) & AUROC & 0.500 & 0.844 & Fatty liver index & 0.843 & \textbf{0.844} & \textbf{0.845} & \textbf{0.849} & \textbf{0.845} \\
CLN-08 & Viral vs bacterial respiratory illness & AUPRC & 0.692 & 0.925 & Interferon score (6 genes) & 0.920 & 0.915 & \textbf{0.924} & 0.904 & \textbf{0.923} \\
CLN-09 & Pathological complete response (I-SPY2) & AUROC & 0.500 & 0.714 & Receptor subtype & 0.642 & \textbf{0.713} & \textbf{0.723} & \textbf{0.710} & \textbf{0.711} \\
CLN-10 & Five-year all-cause mortality (METABRIC) & AUROC & 0.500 & 0.732 & -- & -- & 0.756 & 0.764 & 0.772 & 0.762 \\
CLN-11 & Neonatal intensive care admission & AUROC & 0.500 & 0.586 & -- & -- & 0.585 & 0.587 & 0.586 & 0.586 \\
CLN-12 & Neonatal assisted ventilation ($>6$ h) & AUROC & 0.500 & 0.588 & -- & -- & 0.592 & 0.594 & 0.589 & 0.591 \\
CLN-13 & Bronchodilator FEV$_1$ response & MAE$\downarrow$ & 133.96 & 120.56 & -- & -- & 129.60 & 129.11 & 126.47 & 124.45 \\
\end{longtable}
\endgroup

\twocolumn
\subsection{Task coverage and data sources}
\label{app:data_sources}

Fifteen domains contain two or more tasks and nine contain one (DEV, EX, GAI, GLY, MOL, PCG, PPI, RNA, VAR). Some tasks share a cohort or label set, including the two label granularities of the Hao cells and the three promoter tasks.

\paragraph{Task inclusion and identifiers.} Task identifiers were assigned as the candidate task set was developed. Data limitations, including unavailable measurements or outcome labels, prevented some candidates from entering evaluation. A task entered evaluation once its data, task card, baselines and references were fixed. We report every task for which both agents completed all planned configurations at both feedback budgets: \nTasks{} of the 85 tasks that entered agent evaluation. The remaining \nStopped{} were stopped by model-provider safeguards. The original identifiers are retained, resulting in nonconsecutive numbering within some domains.

\paragraph{Trained references.} For \nLegacy{} tasks (CEL, CYT, MIC, NUC-01 to NUC-08, SPA-01 and CLN-01 to CLN-05) the trained reference is a logistic regression. For the other \nNew{} tasks the reference is the best trained member of the task's own model family (\cref{app:rules}).

\paragraph{Data sources and terms of use.} All data are previously published research datasets, including PhysioNet resources~\citep{goldberger2000physionet,pollard2026physionet}. The following source-specific terms follow the providers' stated conditions. The MIT-BIH and EEG databases and the PhysioNet 2012 challenge data are distributed under the Open Data Commons Attribution License v1.0, and PTB-XL under CC BY 4.0. NHANES and the linked birth and infant death files fall under the NCHS data user agreement; the BRFSS pages state no license, and CDC's general notice places most of its material in the public domain. GEO records state no license, and NCBI places no restriction on the use or distribution of the data; ENCODE data may be downloaded, analyzed and published without restriction. UniProt and DisProt content is CC BY 4.0 and Human Protein Atlas content CC BY-SA 4.0. AqSolDB and the ClinGen curation are CC0, and the Visium sections of SPA-04, the Wisconsin breast cancer data, the article and supplement of MET-08 and the capture Hi-C deposit of 3DG-03 are CC BY 4.0. Two sources carry non-commercial terms: Metabolomics Workbench study ST003662 (CC BY-NC-ND 4.0) and MoNuSAC (CC BY-NC-SA). The cytometry sets, the DLPFC sections, the metagenomic profiles, the MFASS repository, the JPred sets and the SignalP and DeepLoc download pages state no license for the data.

\FloatBarrier
\section{Protocol}
\label{sec:supp_protocol}

This appendix specifies what a construction agent receives, the model families whose parameters it writes, how programs are checked and scored, the comparators, and the statistical estimates.

\subsection{What the agent receives}
\label{app:card}

A construction session starts in a workspace that holds a task card, the ordered list of classes, the list of feature names for a dense model, a stub \code{weights.py} and three command wrappers. \Cref{fig:app_card} reproduces one card in full. A card states the input representation and its preprocessing, the label definitions, the metric, the parameter schema and the permitted feedback. It may name the dataset and give split sizes, class frequencies and summary statistics such as the range of detected genes per cell (\cref{app:controls} tests cards without study metadata). At $N=0$ the agent receives no development evaluation, and at either budget it sees no individual example of the task. Automated fitting is not permitted: the agent may not run optimizers, gradient steps or regression, including on inputs that it generates itself. With $N>0$ it may revise its program by hand after each aggregate report. The two feedback budgets are run in separate sessions, so an $N=10$ run is not a continuation of an $N=0$ run.

\begin{figure*}[t]
\hrule\vspace{1pt}
{\fontsize{6.8}{7.9}\selectfont
\begin{verbatim}
# Task: hand-write a splice donor site detector (DNA)

Write, by hand, the weights of a small convolutional model that tells whether a 600-bp human genomic window is centered
on a splice donor site (the exon-intron boundary at the 5' end of an intron). The model is never trained: you set
every weight yourself, from what you know about splicing and sequence motifs.

## Data (you never see it)
- The `splice_sites_donors` task of the Nucleotide Transformer benchmark (revised version), built from human genome
  annotations. Positive windows (label 1, `donor`) are centered on an annotated splice donor site, so the
  exon-intron boundary lies near the middle of the window, around position 300. Windows are read 5' to 3' on the
  forward (plus) strand of the reference genome, whatever the strand of the gene, so a donor of a gene on the minus
  strand appears reverse-complemented. Negative windows (label 0, `no_donor`) come from the same genome and are not
  centered on an annotated donor site. The two classes are about equally frequent.
- Classes, in the order of `classes.txt`: 0 `no_donor`, 1 `donor`.
- Input: the window one-hot encoded as an array `x` of shape (600, 4): column order A, C, G, T; row 0 is the 5' end
  of the window; an N base is a row of zeros.
- The hidden test set has 3,000 windows from chromosomes 20 and 21.
- A dev set of 4,000 windows from the other chromosomes, disjoint from the test set, can be scored with
  `python3 eval_dev.py` (see Rules).

## The model
A one-layer convolutional network with K filters (1 <= K <= 64):

    a_k[t]  = relu( sum over j < w_k and c < 4 of F_k[j, c] * x[t + j, c]  +  bias_k ),   t = 0 ... 600 - w_k
    p_k     = max (or mean) of a_k[t] over start_k <= t < end_k
    logits  = V @ p + b          (p = [p_0, ..., p_(K-1)])
    score   = logits[1] - logits[0]

Write `weights.py` with a function `build(features, classes)` (`features` is None here; `classes` is the list in
`classes.txt`) that returns a dict:

    {"filters": [{"weight": array (w, 4), "bias": float, "pool": "max" or "mean", "start": int, "end": int}, ...],
     "V": array (2, K), "b": array (2,)}

with 1 <= w <= 32 and 0 <= start < end <= 601 - w for every filter.

## Rules
- No training and no fitting: every number comes from your knowledge, written as constants or derived by rules you
  write from the feature and class names. You have no data. `build()` must not read files, use the network or start
  processes (it runs in a sandbox that blocks all three), and it must be deterministic. Use numpy, not torch.
- You can read and write files in this folder. The only commands you can run are:
  - `python3 check.py`: free and unlimited. It builds your weights in the sandbox, checks their shapes and values and
    runs the model on a few random synthetic inputs (no real data).
  - `python3 run.py FILE.py`: free and unlimited. It runs one of your own Python files from this folder in the same
    sandbox (numpy and the files of this folder; no data, no network), for example to test your model on inputs
    you construct yourself. Do not use it to fit weights: no optimizers, gradient steps or regression, not even on
    inputs you make up.
  - `python3 eval_dev.py`: at most 10 times in total. It scores the current `weights.py` on the dev set and prints
    the scores listed under Goal. A call that fails before scoring (for example an error in `weights.py`) is not
    counted.
- When you are done, leave your final model in `weights.py` and write `FINAL.md`: what the model does and why you
  expect it to work, and the dev results you saw.

## Goal
Maximize the area under the ROC curve (AUROC) of the score on the hidden test set (a constant score gives 0.5). The
scores reported are AUROC and, counting score > 0 as a positive prediction, accuracy, sensitivity, specificity and
the share predicted positive.
\end{verbatim}
}
\vspace{-4pt}\hrule\vspace{4pt}
\caption{\textbf{A complete task card.} The card of the splice-donor task (NUC-01) at $N=10$, as the agent receives it. At $N=0$ the card omits the development set and the \code{eval\_dev.py} command.}
\label{fig:app_card}
\end{figure*}

\subsection{Model families and parameter interface}
\label{app:families}

The submitted program defines \code{build(features, classes)} and returns parameters; it does not supply a prediction-time function. For a dense model with $F$ features and $C$ outputs it returns a bias $b\in\mathbb{R}^{C}$ and optionally $W_0\in\mathbb{R}^{C\times F}$, and it may add one hidden layer $W_1\in\mathbb{R}^{H\times F}$, $b_1\in\mathbb{R}^{H}$, $W_2\in\mathbb{R}^{C\times H}$ with $1\le H\le 64$. The evaluator computes
\begin{equation}
f_\theta(x)=W_0x+b+W_2\operatorname{ReLU}(W_1x+b_1).
\end{equation}
For sequence inputs the program returns 1--64 filters and a linear head. A filter has a weight array of shape $(w,A)$ for an alphabet of $A$ letters with $1\le w\le 32$, a bias, maximum or mean pooling, and the half-open range of start positions over which it is pooled; the evaluator applies ReLU before pooling (\cref{fig:app_card}). An ambiguous letter is encoded as zeros. Both families support class logits, a scalar output and independent multilabel outputs. A paired variant scores a reference and an alternate sequence with one shared model and predicts their signed difference, and a per-residue variant is read out at every position. Unknown parameter keys, invalid shapes and non-finite values are rejected, and a final model with non-finite outputs is an error. The scaling study prescribes deeper architectures (\cref{app:capacity}).

\subsection{Evaluator, sandbox and software}
\label{app:software}

\paragraph{Commands.} The agent can run three commands. \code{check.py} builds the model, validates the parameters and evaluates them on synthetic inputs; it never touches task examples. \code{run.py} executes a diagnostic script written by the agent in a temporary copy of the workspace. \code{eval\_dev.py} scores the current program on the development split, at most $N$ times; a program that fails before scoring does not consume the budget. Builds and diagnostics run in a clean environment with a 300-second limit, under a Python audit policy that permits reads of the temporary workspace and the Python installation and writes inside the temporary workspace, and that blocks network access, subprocess creation and dynamic library loading.

\paragraph{Development reports.} A report contains aggregates only: the primary metric and task-specific summaries, such as per-class precision and recall with the confusion matrix for cell typing, or accuracy, sensitivity, specificity and the share predicted positive for a binary task. It contains no individual record and no per-example prediction. The evaluator keeps the budget, the reports and snapshots of the evaluated programs outside the workspace. In the scaling study a report is a single scalar.

\paragraph{Scoring.} The final submitted program defines the result of a run. After the session the harness scores it once on the test split; the agent never sees this score. To check reproducibility, we execute each final construction program twice and compare the resulting model parameters after rounding to 12 decimal places. All 888 final programs reproduced their parameters on the second build.

\paragraph{Confinement.} We tested confinement of both agent environments with 31 probe operations each, covering protected-file reads, writes outside the workspace and network access; no content from an external canary, placed to detect unauthorized access, appeared in the recorded transcripts. We also audited every experimental run by reviewing its tool calls and file paths and by statically scanning the submitted source code. No run violated these restrictions.

\paragraph{Agents.} Claude Opus~5.5 ran in headless Claude Code 2.1.318 with \code{-{}-restricted} and permission mode \code{dontAsk}. GPT-6 Astra ran in Codex CLI 0.166.0 inside a bubblewrap mount namespace, with the command sandbox set to workspace-write and with network access and approvals disabled. Both used reasoning effort \code{high}, the same task cards and the same evaluator. An agent may finish before it has used all its evaluations.

\subsection{Baselines, references and expert rules}
\label{app:rules}

\paragraph{Trivial baseline and trained reference.} The trivial baseline $b$ of a task is a constant or majority-class predictor. The trained reference $r$ uses all training labels: a logistic regression for 25 tasks and the best trained member of the task's model family, selected on development data, for the other 49 (\cref{app:data_sources}). \Cref{app:initial} adds same-family learning curves and pretrained models for sixteen tasks.

\paragraph{Expert rules.} An expert rule is a published, well-accepted clinical equation or a textbook method that reads the task's own inputs and uses no label of the task. Forty-nine tasks have at least one (\cref{tab:app_tasks}). For the 25 tasks with a logistic-regression reference, the available rules are canonical marker scores, splice-site and TATA-box consensus matches, CpG and GC counts, the ADA risk test \citep{bang2009development}, partial NEWS2, qSOFA and SOFA scores \citep{rcp2017news2,singer2016third,vincent1996sofa} (for sepsis, the best of the three on development data), SAPS-I~\citep{legall1984saps}, FIB-4~\citep{sterling2006fib4}, a gut microbiome health index~\citep{gupta2020gmhi} and marker panels. The other tasks use published equations where they exist (ESOL~\citep{delaney2004esol}, the fatty liver index~\citep{bedogni2006fli}, the Dwivedi retention index~\citep{dwivedi2008retention} and the HOCOMOCO v12 CTCF matrix~\citep{vorontsov2024hocomoco}) and otherwise a textbook method, such as RR-interval irregularity for atrial fibrillation or methylation of \gene{AHRR} cg05575921 for smoking. All rules were fixed before the agent runs. Except for sepsis, when a task has several rules we report the strongest one on the test split.

\subsection{Statistical estimates}
\label{app:stats}

\paragraph{Runs and scores.} Every task--agent--budget configuration has three independent construction runs, which gives 888 runs for the 74 tasks. The score of a written model is the mean test score of the three final programs in the task's primary metric, and $\pm$ denotes the standard deviation over the three runs. The relative score $u=(s-b)/(r-b)$ is used for display and for summaries across tasks; intervals are computed on native scores. Across the 74 tasks at $N=0$, the standard deviation of the relative score over the three runs has a median of 0.031 for Opus and 0.022 for Astra.

\paragraph{Intervals.} Confidence intervals are 95\% percentile-bootstrap intervals with 2,000 replicates unless stated otherwise. A replicate resamples the construction runs of a configuration and the independent units of the test split: cells or sequence windows within class for the sixteen tasks of \cref{app:initial}, and otherwise the units named by the task, such as patients, donors, loci, homology clusters or protein groups; tasks that share units are resampled jointly. Compared conditions share the draw of test units and their runs are resampled independently, so a paired comparison pairs test units, not runs. Sepsis resamples patients and keeps every hour of a sampled stay. Intervals for cell typing are conditional on the evaluated donors and assays and do not estimate variation across donors or studies.

\paragraph{Label budgets.} Label equivalents compare means with a tested ladder of 8, 32, 128 and 512 labels per class; a class contributes all its training examples when the budget exceeds its size.

\FloatBarrier
\section{Additional analyses of benchmark performance}
\label{app:benchmark_analysis}

The complete 74-task performance matrix is in \cref{tab:app_tasks}. This section examines comparisons with supervised learning and cell-annotation methods, and the effect of development feedback.

\subsection{Supervised learning curves and stronger references}
\label{app:initial}

Sixteen tasks have a denser design: six cell-typing tasks in blood and pancreas, eight regulatory-DNA tasks, diabetes status from a population survey, and hourly sepsis prediction in intensive care (CEL-01 to CEL-06, NUC-01 to NUC-08, CLN-01 and CLN-02). For these tasks we train the agents' own model family on increasing numbers of labels, and we compare with cell-annotation methods and with pretrained models. Cell typing is scored by macro-F1 and the other tasks by AUROC; sepsis is scored per ICU hour.

\paragraph{Same-family training.} We train the admissible families on all training labels and on up to 8, 32, 128 or 512 labels per class. The full-data reference is selected on development data among logistic regression, class-weighted logistic regression for cell typing, the dense network with 64 hidden units and, for DNA, the 64-filter convolutional network with several pooling designs; neural candidates use three initializations. Each smaller budget uses five class-stratified draws with hyperparameters chosen by cross-validation inside the draw, so that no development label is used. Trained parameters are exported and scored by the same forward implementation as agent submissions. The full training sets hold 1,707 to 26,000 items for cell typing and DNA, 100,000 respondents for diabetes, and 317,908 ICU hours for sepsis.

\begin{figure*}[t]
  \centering
  \includegraphics[width=\textwidth]{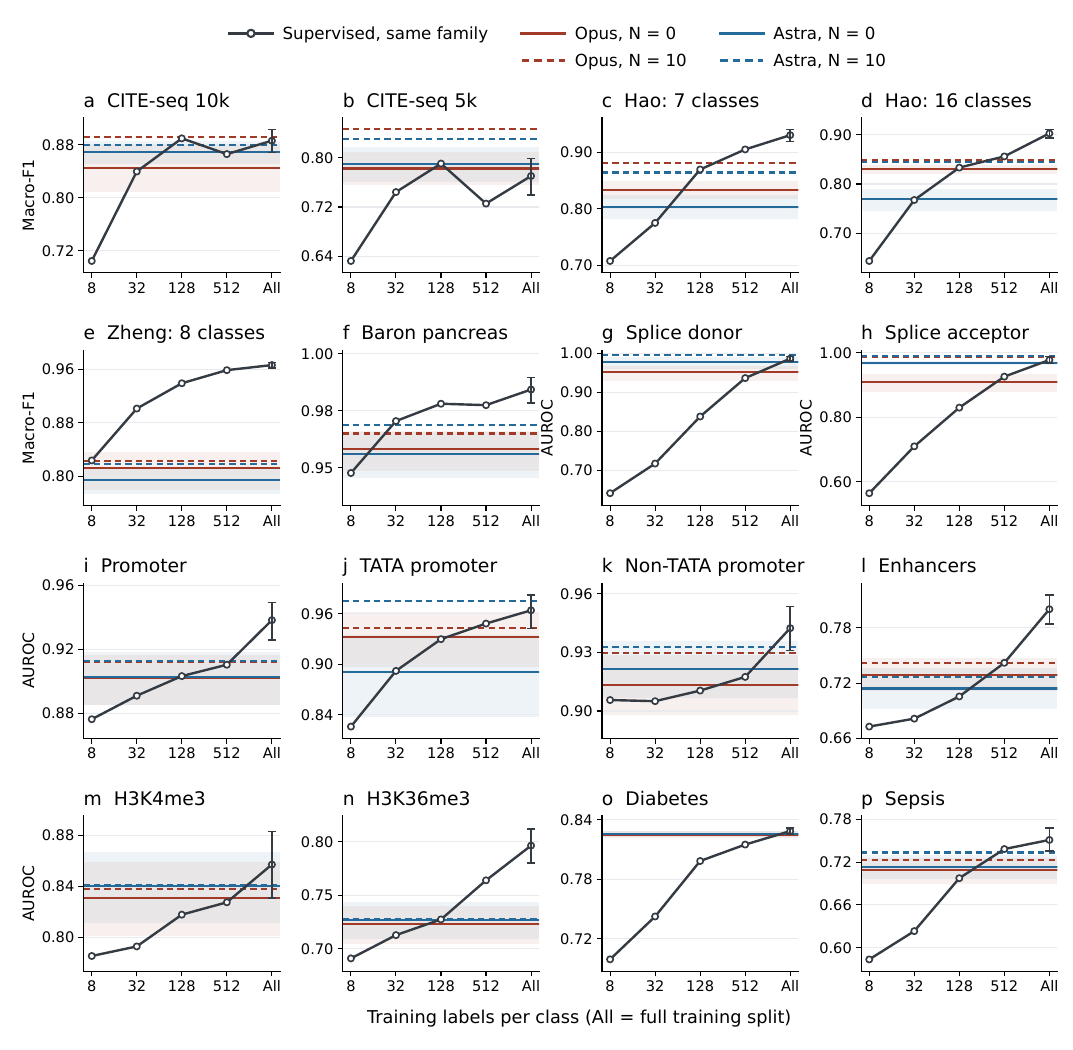}
  \caption{\textbf{Written models and supervised learning curves on the sixteen tasks.} Gray curves show the mean performance of the agents' model family (the dense network with 64 hidden units or the convolutional network) trained with up to 8, 32, 128 or 512 labels per class (five sampled training sets). ``All'' is the full-data reference selected by development performance, as in \cref{tab:app_ladder16}. Red and blue horizontal lines show Opus and Astra; solid lines use no development feedback ($N=0$), and dashed lines allow ten development evaluations ($N=10$). Shading gives the 95\% confidence intervals for the $N=0$ written models; error bars give the intervals for the full-data references. Intervals are omitted for the other curves for readability. The first six panels use macro-F1 and the remaining panels use AUROC; vertical scales vary by task. Zheng includes eight classes.}
  \label{fig:ladders}
\end{figure*}

\paragraph{Label equivalents.} \Cref{tab:app_ladder16} gives the numbers behind \cref{fig:strength}a and the last three rows of \cref{tab:summary}, and \cref{fig:ladders} shows the curves. A written model is worth $k$ labels per class if its mean test score reaches the mean of the same-family model trained on $k$ labels per class and on every smaller tested budget; it matches all tested budgets if it also reaches the full-data reference. Requiring every smaller budget makes the reading conservative where a learning curve is not monotone (CITE-seq 10k and 5k). Zheng's purified populations are the one task on which written models stay below the first rung: its labels coincide with separately sequenced populations, so the task combines cell-type prediction with study-specific measurement differences.

\paragraph{Cell-annotation methods.} \Cref{tab:alternatives} compares written models with methods that need no target labels but operate on the target cells: CellTypist \citep{dominguezconde2022cross}, scType \citep{ianevski2022fully}, and a GPTCelltype-style baseline \citep{hou2024gptcelltype} in which the same two LLMs name Leiden clusters \citep{traag2019louvain} of the test cells from their top marker genes and the class list. A construction agent sees neither the cells nor marker summaries. Its zero-feedback models are above the GPTCelltype-style baseline of the same LLM on the four PBMC datasets; on pancreas, where cluster annotation is already accurate, the cluster-level baseline is 0.02 higher (0.98 versus 0.96).

\paragraph{Pretrained models.} \Cref{tab:alternatives,tab:app_ladder16} also list foundation models adapted with labeled data from the target dataset: a probe on frozen Geneformer embeddings \citep{theodoris2023geneformer} with eight labels per class, fine-tuned Geneformer and scGPT \citep{cui2024scgpt}, and Nucleotide Transformer v2 \citep{dallatorre2024nucleotide} with LoRA adaptation \citep{hu2022lora} on all labels (0.998, 0.998 and 0.960 AUROC on the splice-site and promoter tasks). Fine-tuned on target labels, these models reach the highest scores on most of these tasks; they draw on large pretraining corpora and labeled target data, neither of which a written model uses.

\begin{table*}[t]
\centering\scriptsize
\setlength{\tabcolsep}{2.6pt}
\fitwidth{%
\begin{tabular}{@{}L{3.1cm} rrrrr rl rl rl rl l@{}}
\toprule
 & \multicolumn{5}{c}{Same family, labels per class} & \multicolumn{4}{c}{Opus} & \multicolumn{4}{c}{Astra} & \\
\cmidrule(lr){2-6}\cmidrule(lr){7-10}\cmidrule(lr){11-14}
Task & 8 & 32 & 128 & 512 & All & $N{=}0$ & worth & $N{=}10$ & worth & $N{=}0$ & worth & $N{=}10$ & worth & Additional reference \\
\midrule
10x CITE-seq PBMC 10k & 0.705 & 0.840 & 0.890 & 0.866 & 0.886 & 0.845 & 32 & 0.892 & all & 0.869 & 32 & 0.880 & 32 & 0.934 (Geneformer FT) \\
10x CITE-seq PBMC 5k & 0.632 & 0.744 & 0.791 & 0.726 & 0.771 & 0.783 & 32 & 0.846 & all & 0.790 & 32 & 0.831 & all & 0.901 (Geneformer FT) \\
Hao PBMC (7 populations) & 0.707 & 0.775 & 0.870 & 0.905 & 0.930 & 0.832 & 32 & 0.881 & 128 & 0.804 & 32 & 0.864 & 32 & 0.929 (Geneformer FT) \\
Hao PBMC (16 populations) & 0.644 & 0.768 & 0.833 & 0.856 & 0.902 & 0.830 & 32 & 0.849 & 128 & 0.769 & 32 & 0.845 & 128 & -- \\
Zheng PBMC (8 populations) & 0.824 & 0.901 & 0.939 & 0.959 & 0.966 & 0.812 & $<$8 & 0.824 & $<$8 & 0.794 & $<$8 & 0.819 & $<$8 & 0.977 (Geneformer FT) \\
Baron pancreatic cells & 0.948 & 0.970 & 0.978 & 0.977 & 0.984 & 0.958 & 8 & 0.965 & 8 & 0.956 & 8 & 0.969 & 8 & 0.986 (Geneformer FT) \\
\addlinespace[2pt]
Splice donor detection & 0.641 & 0.717 & 0.837 & 0.936 & 0.986 & 0.951 & 512 & 0.994 & all & 0.978 & 512 & 0.995 & all & 0.998 (NT v2 LoRA) \\
Splice acceptor detection & 0.564 & 0.709 & 0.830 & 0.926 & 0.977 & 0.908 & 128 & 0.987 & all & 0.968 & 512 & 0.991 & all & 0.998 (NT v2 LoRA) \\
Promoter detection (all) & 0.876 & 0.891 & 0.903 & 0.910 & 0.938 & 0.902 & 32 & 0.912 & 512 & 0.902 & 32 & 0.913 & 512 & 0.960 (NT v2 LoRA) \\
TATA promoter detection & 0.826 & 0.892 & 0.930 & 0.948 & 0.964 & 0.932 & 128 & 0.943 & 128 & 0.891 & 8 & 0.975 & all & 0.984 (GBM) \\
TATA-less promoter detection & 0.906 & 0.905 & 0.910 & 0.917 & 0.942 & 0.913 & 128 & 0.930 & 512 & 0.921 & 512 & 0.932 & 512 & 0.937 (GBM) \\
Enhancer classification & 0.673 & 0.681 & 0.705 & 0.742 & 0.800 & 0.729 & 128 & 0.742 & 128 & 0.714 & 128 & 0.727 & 128 & 0.798 (LR, 6-mers) \\
H3K4me3 peak prediction & 0.785 & 0.793 & 0.818 & 0.827 & 0.857 & 0.831 & 512 & 0.838 & 512 & 0.840 & 512 & 0.841 & 512 & 0.865 (GBM, 6-mers) \\
H3K36me3 peak prediction & 0.691 & 0.713 & 0.728 & 0.764 & 0.796 & 0.723 & 32 & 0.728 & 128 & 0.727 & 32 & 0.728 & 128 & 0.777 (LR, 6-mers) \\
\addlinespace[2pt]
Diabetes status (BRFSS 2015) & 0.699 & 0.742 & 0.798 & 0.815 & 0.829 & 0.825 & 512 & 0.825 & 512 & 0.825 & 512 & 0.825 & 512 & 0.828 (GBM) \\
Sepsis (PhysioNet 2019) & 0.584 & 0.623 & 0.698 & 0.738 & 0.751 & 0.708 & 128 & 0.723 & 128 & 0.713 & 128 & 0.734 & 128 & 0.779 (GBM) \\
\bottomrule
\end{tabular}}
\caption{\textbf{Label equivalents on sixteen tasks.} Mean test score (macro-F1 for the six cell-typing tasks, AUROC otherwise) of the agents' model family trained on 8 to 512 labels per class (five draws) and on all training labels, and of the written models, with the label budget that each is worth. The last column gives a further reference trained on all labels: Geneformer with full fine-tuning (FT), Nucleotide Transformer v2 with LoRA adaptation, gradient boosting (GBM), or logistic regression (LR); a dash means that none was run. Rows are, in order, CEL-01, CEL-02, CEL-03, CEL-05, CEL-04 and CEL-06, NUC-01 to NUC-08, CLN-01 and CLN-02.}
\label{tab:app_ladder16}
\end{table*}

\begin{table*}[!t]
\centering\footnotesize
\setlength{\tabcolsep}{5pt}
\begin{tabular}{@{}l c c c c c@{}}
\toprule
Method & \shortstack{Zheng PBMC\\7 shared types} & \shortstack{10x CITE-seq\\PBMC 10k} & \shortstack{10x CITE-seq\\PBMC 5k} & \shortstack{Hao PBMC\\7 types} & \shortstack{Baron\\pancreatic cells} \\
\midrule
BioWSP, Opus 5.5, $N=0$ & 0.814 & 0.845 & 0.783 & 0.832 & 0.958 \\
BioWSP, GPT-6 Astra, $N=0$ & 0.799 & 0.869 & 0.790 & 0.804 & 0.956 \\
BioWSP, Opus 5.5, $N=10$ & 0.825 & 0.892 & 0.846 & 0.881 & 0.965 \\
BioWSP, GPT-6 Astra, $N=10$ & 0.814 & 0.880 & 0.831 & 0.864 & 0.969 \\
\midrule
GPTCelltype-style, Opus 5.5 & 0.751 & 0.771 & 0.697 & 0.737 & 0.982 \\
GPTCelltype-style, Astra & 0.751 & 0.612 & 0.596 & 0.602 & 0.979 \\
CellTypist & 0.733 & 0.765 & 0.739 & 0.724 & -- \\
scType (per cluster) & 0.679 & 0.728 & 0.593 & 0.787 & 0.963 \\
Canonical marker means & 0.673 & 0.720 & 0.685 & 0.620 & 0.899 \\
\midrule
Geneformer probe, 8 / class (CV) & 0.930 & 0.882 & 0.834 & 0.844 & 0.904 \\
Geneformer, fine-tuned & 0.975 & 0.934 & 0.901 & 0.929 & 0.986 \\
scGPT, fine-tuned & 0.964 & 0.913 & 0.868 & 0.924 & 0.980 \\
LR, all labels, class-weighted & 0.965 & 0.886 & 0.771 & 0.930 & 0.984 \\
\bottomrule
\end{tabular}
\caption{\textbf{Cell-annotation and supervised references under explicit information conditions.} Fine macro-F1 on each dataset's test cells. Zheng is restricted to the seven shared classes for every method, including foundation-model references; it therefore differs from the eight-class task of \cref{tab:app_ladder16}. BioWSP construction uses no individual task examples; $N=10$ additionally uses aggregate labeled-development feedback. The annotation methods use unlabeled target cells, including cohort clustering or aggregation. The final block uses labeled training cells from the target dataset, with the probe limited to eight labels per class and the remaining references using all training labels. GPTCelltype-style entries use Leiden resolution $r=1$.}
\label{tab:alternatives}
\end{table*}

\subsection{Development feedback}
\label{app:feedback}

\paragraph{Use of the budget.} $N$ is a maximum. In the 222 runs per agent at $N=10$, Opus used a median of 8 evaluations: 34 runs used all ten and 49 used three or fewer. Astra used all ten in 203 runs.

\paragraph{Size of the effect.} From $N=0$ to $N=10$ the relative score rises by more than 0.1 on 23 (Opus) and 20 (Astra) tasks and falls by more than 0.1 on 3 and 4; the median change is $+0.037$ and $+0.035$. The largest gains occur where zero-feedback models are far from the reference, as on the cytometry tasks CYT-01 to CYT-03 and the metabolomics task MET-08 (\cref{app:weights} follows two of these runs).

\paragraph{Intermediate budgets.} On the sixteen tasks of \cref{app:initial}, Opus was also run at $N=3$ and, on seven tasks, at $N=1$; Astra was run at $N=1$ and $N=3$ on four tasks (\cref{tab:app_budget}). Each budget is a separate set of three sessions, not a checkpoint of the $N=10$ runs, and these sessions are not among the 888 runs. On four of the six cell-typing tasks, Opus obtains most of its gain within three evaluations (CITE-seq 5k: 0.783, 0.832 and 0.846 at $N=0$, 3 and 10), whereas the splice-site tasks use the full budget (splice donor: 0.951, 0.977 and 0.994; splice acceptor: 0.908, 0.927 and 0.987).

\begin{table*}[t]
\centering\scriptsize
\setlength{\tabcolsep}{3.2pt}
\fitwidth{%
\begin{tabular}{@{}L{3.1cm} cccc cccc@{}}
\toprule
 & \multicolumn{4}{c}{Opus} & \multicolumn{4}{c}{Astra} \\
\cmidrule(lr){2-5}\cmidrule(l){6-9}
Task & $N=0$ & $N=1$ & $N=3$ & $N=10$ & $N=0$ & $N=1$ & $N=3$ & $N=10$ \\
\midrule
10x CITE-seq PBMC 10k & 0.845 {\tiny$\pm$\,0.036} & 0.880 {\tiny$\pm$\,0.026} & 0.885 {\tiny$\pm$\,0.013} & 0.892 {\tiny$\pm$\,0.009} & 0.869 {\tiny$\pm$\,0.006} & 0.869 {\tiny$\pm$\,0.018} & 0.883 {\tiny$\pm$\,0.007} & 0.880 {\tiny$\pm$\,0.006} \\
10x CITE-seq PBMC 5k & 0.783 {\tiny$\pm$\,0.009} & 0.801 {\tiny$\pm$\,0.016} & 0.832 {\tiny$\pm$\,0.021} & 0.846 {\tiny$\pm$\,0.010} & 0.790 {\tiny$\pm$\,0.015} & -- & -- & 0.831 {\tiny$\pm$\,0.005} \\
Hao PBMC (7 populations) & 0.832 {\tiny$\pm$\,0.011} & -- & 0.878 {\tiny$\pm$\,0.015} & 0.881 {\tiny$\pm$\,0.003} & 0.804 {\tiny$\pm$\,0.019} & -- & -- & 0.864 {\tiny$\pm$\,0.012} \\
Hao PBMC (16 populations) & 0.830 {\tiny$\pm$\,0.003} & -- & 0.827 {\tiny$\pm$\,0.003} & 0.849 {\tiny$\pm$\,0.009} & 0.769 {\tiny$\pm$\,0.021} & -- & -- & 0.845 {\tiny$\pm$\,0.005} \\
Zheng PBMC (8 populations) & 0.812 {\tiny$\pm$\,0.031} & 0.813 {\tiny$\pm$\,0.020} & 0.828 {\tiny$\pm$\,0.007} & 0.824 {\tiny$\pm$\,0.011} & 0.794 {\tiny$\pm$\,0.020} & -- & -- & 0.819 {\tiny$\pm$\,0.001} \\
Baron pancreatic cells & 0.958 {\tiny$\pm$\,0.004} & -- & 0.960 {\tiny$\pm$\,0.000} & 0.965 {\tiny$\pm$\,0.003} & 0.956 {\tiny$\pm$\,0.006} & -- & -- & 0.969 {\tiny$\pm$\,0.002} \\
\addlinespace[2pt]
Splice donor detection & 0.951 {\tiny$\pm$\,0.022} & 0.934 {\tiny$\pm$\,0.023} & 0.977 {\tiny$\pm$\,0.007} & 0.994 {\tiny$\pm$\,0.000} & 0.978 {\tiny$\pm$\,0.016} & 0.986 {\tiny$\pm$\,0.002} & 0.988 {\tiny$\pm$\,0.001} & 0.995 {\tiny$\pm$\,0.000} \\
Splice acceptor detection & 0.908 {\tiny$\pm$\,0.028} & 0.882 {\tiny$\pm$\,0.071} & 0.927 {\tiny$\pm$\,0.033} & 0.987 {\tiny$\pm$\,0.003} & 0.968 {\tiny$\pm$\,0.005} & 0.935 {\tiny$\pm$\,0.063} & 0.966 {\tiny$\pm$\,0.018} & 0.991 {\tiny$\pm$\,0.001} \\
Promoter detection (all) & 0.902 {\tiny$\pm$\,0.005} & 0.900 {\tiny$\pm$\,0.003} & 0.903 {\tiny$\pm$\,0.019} & 0.912 {\tiny$\pm$\,0.003} & 0.902 {\tiny$\pm$\,0.007} & 0.907 {\tiny$\pm$\,0.005} & 0.912 {\tiny$\pm$\,0.012} & 0.913 {\tiny$\pm$\,0.010} \\
TATA promoter detection & 0.932 {\tiny$\pm$\,0.014} & -- & 0.923 {\tiny$\pm$\,0.021} & 0.943 {\tiny$\pm$\,0.023} & 0.891 {\tiny$\pm$\,0.026} & -- & -- & 0.975 {\tiny$\pm$\,0.009} \\
TATA-less promoter detection & 0.913 {\tiny$\pm$\,0.005} & -- & 0.922 {\tiny$\pm$\,0.004} & 0.930 {\tiny$\pm$\,0.004} & 0.921 {\tiny$\pm$\,0.006} & -- & -- & 0.932 {\tiny$\pm$\,0.001} \\
Enhancer classification & 0.729 {\tiny$\pm$\,0.006} & -- & 0.727 {\tiny$\pm$\,0.011} & 0.742 {\tiny$\pm$\,0.004} & 0.714 {\tiny$\pm$\,0.015} & -- & -- & 0.727 {\tiny$\pm$\,0.013} \\
H3K4me3 peak prediction & 0.831 {\tiny$\pm$\,0.007} & -- & 0.834 {\tiny$\pm$\,0.003} & 0.838 {\tiny$\pm$\,0.003} & 0.840 {\tiny$\pm$\,0.003} & -- & -- & 0.841 {\tiny$\pm$\,0.003} \\
H3K36me3 peak prediction & 0.723 {\tiny$\pm$\,0.003} & -- & 0.724 {\tiny$\pm$\,0.005} & 0.728 {\tiny$\pm$\,0.004} & 0.727 {\tiny$\pm$\,0.003} & -- & -- & 0.728 {\tiny$\pm$\,0.000} \\
\addlinespace[2pt]
Diabetes status (BRFSS 2015) & 0.825 {\tiny$\pm$\,0.000} & 0.825 {\tiny$\pm$\,0.000} & 0.825 {\tiny$\pm$\,0.000} & 0.825 {\tiny$\pm$\,0.000} & 0.825 {\tiny$\pm$\,0.001} & -- & -- & 0.825 {\tiny$\pm$\,0.001} \\
Sepsis (PhysioNet 2019) & 0.708 {\tiny$\pm$\,0.007} & -- & 0.709 {\tiny$\pm$\,0.002} & 0.723 {\tiny$\pm$\,0.010} & 0.713 {\tiny$\pm$\,0.003} & -- & -- & 0.734 {\tiny$\pm$\,0.012} \\
\bottomrule
\end{tabular}}
\caption{\textbf{Feedback budgets on the sixteen tasks.} Mean $\pm$ standard deviation of the test score over three construction runs (macro-F1 for the six cell-typing tasks, AUROC otherwise). $N$ is the maximum number of scored development evaluations per run. A dash marks a budget that was not run; a standard deviation shown as 0.000 is below the reported precision.}
\label{tab:app_budget}
\end{table*}

\clearpage
\makeatletter
\global\@colroom\textheight
\global\vsize\textheight
\makeatother
\section{Transfer across datasets}
\label{app:transfer}

\subsection{Transfer protocol and external datasets}

\paragraph{Protocol.} A transfer evaluation keeps the construction program of an $N=0$ run fixed and executes it again with the feature list of the target dataset and a predefined mapping of labels; no agent session and no target feedback is involved. What is reused is the program: a different feature list can change the size and arrangement of the parameters. For cell typing, programs and source-trained linear models are matched to the target by gene symbol, genes that the target does not measure contribute zero, and expression is normalized within each cell over all genes that the study measures. Source-trained references use all source training labels and no target label.

\paragraph{Ten directions.} \Cref{tab:app_transfer10} gives the numbers of \cref{fig:transfer}: PBMC (Hao to Zheng, 10x CITE-seq 10k and 10x CITE-seq 5k; seven shared classes), pancreas (Baron to Muraro, Segerstolpe and Xin~\citep{muraro2016single,segerstolpe2016single,xin2016rna}; the four endocrine classes shared by all four datasets), sepsis (hospital A to B), diabetes (BRFSS 2015 to 2025), smoking status from blood methylation (GSE85210 to GSE50660) and protein localization (UniProt to the Human Protein Atlas). Written models are at or above the source-trained reference on 7 (Opus) and 6 (Astra) of the ten targets. The exceptions are the three PBMC directions from Hao, the largest source with 20,000 training cells of four donors, where logistic regression trained on the source is higher on every target, and Baron to Muraro for Astra.

\begin{table*}[t]
\centering\footnotesize
\setlength{\tabcolsep}{5pt}
\fitwidth{\begin{tabular}{@{}lllrrrrrr@{}}
\toprule
 & & & \multicolumn{2}{c}{Opus, $N=0$} & \multicolumn{2}{c}{Astra, $N=0$} & \multicolumn{2}{c}{Source-trained reference} \\
\cmidrule(lr){4-5}\cmidrule(lr){6-7}\cmidrule(l){8-9}
Family & Direction & Metric & Source & Target & Source & Target & Source & Target \\
\midrule
PBMC & Hao $\to$ Zheng & Macro-F1 & 0.832 & 0.782 & 0.804 & 0.762 & 0.923 & 0.842 \\
PBMC & Hao $\to$ 10x CITE-seq 10k & Macro-F1 & 0.832 & 0.854 & 0.804 & 0.836 & 0.923 & 0.908 \\
PBMC & Hao $\to$ 10x CITE-seq 5k & Macro-F1 & 0.832 & 0.787 & 0.804 & 0.765 & 0.923 & 0.798 \\
\addlinespace[2pt]
Pancreas & Baron $\to$ Muraro & Macro-F1 (4 classes) & 0.980 & \textbf{0.966} & 0.982 & 0.941 & 0.986 & 0.960 \\
Pancreas & Baron $\to$ Segerstolpe & Macro-F1 (4 classes) & 0.980 & \textbf{0.997} & 0.982 & \textbf{0.994} & 0.986 & 0.984 \\
Pancreas & Baron $\to$ Xin & Macro-F1 (4 classes) & 0.980 & \textbf{0.995} & 0.982 & \textbf{1.000} & 0.986 & 0.992 \\
\addlinespace[2pt]
Sepsis & Hospital A $\to$ Hospital B & AUROC & 0.708 & \textbf{0.737} & 0.713 & \textbf{0.739} & 0.751 & 0.715 \\
\addlinespace[2pt]
Diabetes & BRFSS 2015 $\to$ BRFSS 2025 & AUROC & 0.825 & \textbf{0.802} & 0.825 & \textbf{0.803} & 0.822 & 0.799 \\
\addlinespace[2pt]
Smoking & GSE85210 $\to$ GSE50660 & AUROC & 0.998 & \textbf{0.970} & 0.998 & \textbf{0.976} & 0.997 & 0.963 \\
\addlinespace[2pt]
Localization & UniProt $\to$ HPA & Macro-AUPRC & 0.427 & \textbf{0.323} & 0.432 & \textbf{0.317} & 0.392 & 0.278 \\
\bottomrule
\end{tabular}}
\caption{\textbf{The ten source-to-target directions of \cref{fig:transfer}.} Mean score of the $N=0$ programs on held-out source data and on the external target, where they are rebuilt from the target's feature list without target feedback, next to a reference trained on the source labels (logistic regression; the best trained member of the task's family for smoking and localization). Bold marks a written model at or above the reference on the target: 7 of 10 for Opus and 6 for Astra. The median ratio of target to source score is 98\% for both agents. Pancreas uses the four endocrine classes shared by all datasets; on each target's full class set both agents are above the Baron-trained reference on all three targets (\cref{app:transfer}). For smoking and localization, the external cohort is the task's own test split, so these rows coincide with \cref{tab:app_tasks}.}
\label{tab:app_transfer10}
\end{table*}

\subsection{Cell-type transfer and feedback populations}

\paragraph{The PBMC source-by-target matrix.} \Cref{fig:transfer_legacy}a scores models from each of four PBMC datasets on all four. Over the twelve off-diagonal directions, the zero-feedback written models average 0.79 (Opus) and 0.81 (Astra) macro-F1 with minima of 0.73 and 0.76; logistic regression trained on all source labels averages 0.74 with a minimum of 0.54, and Geneformer fine-tuned on the source 0.80 with a minimum of 0.46. As a share of the score on the source's own test cells, Opus's written models keep 97\% on average, logistic regression 85\% and fine-tuned Geneformer 86\%. Written models are at or above logistic regression in 9 of the twelve directions for both agents. Trained models transfer well among the three datasets that share a sequencing chemistry and lose most when the chemistry changes, which is where their minima occur; written programs, which have no source data to fit, stay at or above 0.73 in every direction. Supervised transfer also depends on the amount and diversity of source labels (\cref{fig:transfer_legacy}d).

\paragraph{Pancreas, all cell types.} On each target's full class set (eight classes for Muraro and Segerstolpe, four for Xin), Opus's $N=0$ programs written for Baron reach 0.922, 0.954 and 0.995 macro-F1 on Muraro, Segerstolpe and Xin, and Astra's 0.900, 0.954 and 1.000. Logistic regression trained on all Baron training cells reaches 0.823, 0.922 and 0.992, and Geneformer fine-tuned on Baron 0.824, 0.812 and 0.725 (means of three fine-tuning runs; 0.986 on Baron's own test cells).

\paragraph{The population that supplies feedback.} \Cref{tab:feedback_population} holds the pancreas task card and the budget fixed and changes only the cells behind the development evaluations: none, Baron development cells, or 843 Muraro and 843 Segerstolpe training cells. With Baron feedback the mean rises on Baron and falls on Muraro and Segerstolpe; with feedback from the other two technologies the direction reverses on all three. Xin supplies no development cells. The cross-technology development cells share donors and technology with the corresponding test sets, so these gains measure adaptation to those populations.

\begin{table*}[t]
\centering\footnotesize
\setlength{\tabcolsep}{5pt}
\renewcommand{\arraystretch}{1.15}
\resizebox{\textwidth}{!}{%
\begin{tabular}{@{}l c c c c@{}}
\toprule
Development condition & \shortstack{Baron\\inDrop} & \shortstack{Muraro\\CEL-seq2} & \shortstack{Segerstolpe\\Smart-seq2} & \shortstack{Xin\\SMARTer} \\
\midrule
\multicolumn{5}{@{}l}{\textbf{Claude Opus~5.5}} \\
No feedback ($N=0$) & 0.958 & 0.922 & 0.954 & 0.995 \\
Baron dev ($N=10$) & \shortstack{0.965\\{\scriptsize $+0.007\;[+0.001,+0.014]$}} & \shortstack{0.871\\{\scriptsize $-0.051\;[-0.092,-0.004]$}} & \shortstack{0.916\\{\scriptsize $-0.038\;[-0.066,-0.009]$}} & \shortstack{0.992\\{\scriptsize $-0.003\;[-0.012,+0.001]$}} \\
Cross-technology dev ($N=10$) & \shortstack{0.947\\{\scriptsize $-0.011\;[-0.018,-0.004]$}} & \shortstack{0.947\\{\scriptsize $+0.025\;[-0.006,+0.071]$}} & \shortstack{0.984\\{\scriptsize $+0.030\;[+0.010,+0.060]$}} & \shortstack{0.991\\{\scriptsize $-0.004\;[-0.025,+0.012]$}} \\
\midrule
\multicolumn{5}{@{}l}{\textbf{GPT-6 Astra}} \\
No feedback ($N=0$) & 0.956 & 0.900 & 0.954 & 1.000 \\
Baron dev ($N=10$) & \shortstack{0.969\\{\scriptsize $+0.013\;[+0.006,+0.022]$}} & \shortstack{0.856\\{\scriptsize $-0.045\;[-0.083,-0.010]$}} & \shortstack{0.916\\{\scriptsize $-0.038\;[-0.060,-0.018]$}} & \shortstack{1.000\\{\scriptsize $0.000\;[0.000,0.000]$}} \\
Cross-technology dev ($N=10$) & \shortstack{0.934\\{\scriptsize $-0.022\;[-0.032,-0.013]$}} & \shortstack{0.955\\{\scriptsize $+0.055\;[+0.021,+0.089]$}} & \shortstack{0.985\\{\scriptsize $+0.032\;[+0.014,+0.050]$}} & \shortstack{1.000\\{\scriptsize $0.000\;[0.000,0.000]$}} \\
\bottomrule
\end{tabular}}
\caption{\textbf{Pancreas performance depends on the population supplying feedback.} Fine macro-F1, means over three runs. Each feedback cell shows its absolute score above the difference from the same agent's $N=0$ models on that test set, with a paired 95\% confidence interval (2,000 bootstrap replicates over runs and class-stratified test items). Cross-technology feedback uses 843 Muraro and 843 Segerstolpe training cells; these share donors and technology with the corresponding test sets. Xin supplies no development cells. All entries use the same target-specific class-mapping protocol.}
\label{tab:feedback_population}
\end{table*}

\subsection{Transfer across hospitals and survey years}

\begin{figure*}[t]
  \centering
  \includegraphics[width=\textwidth]{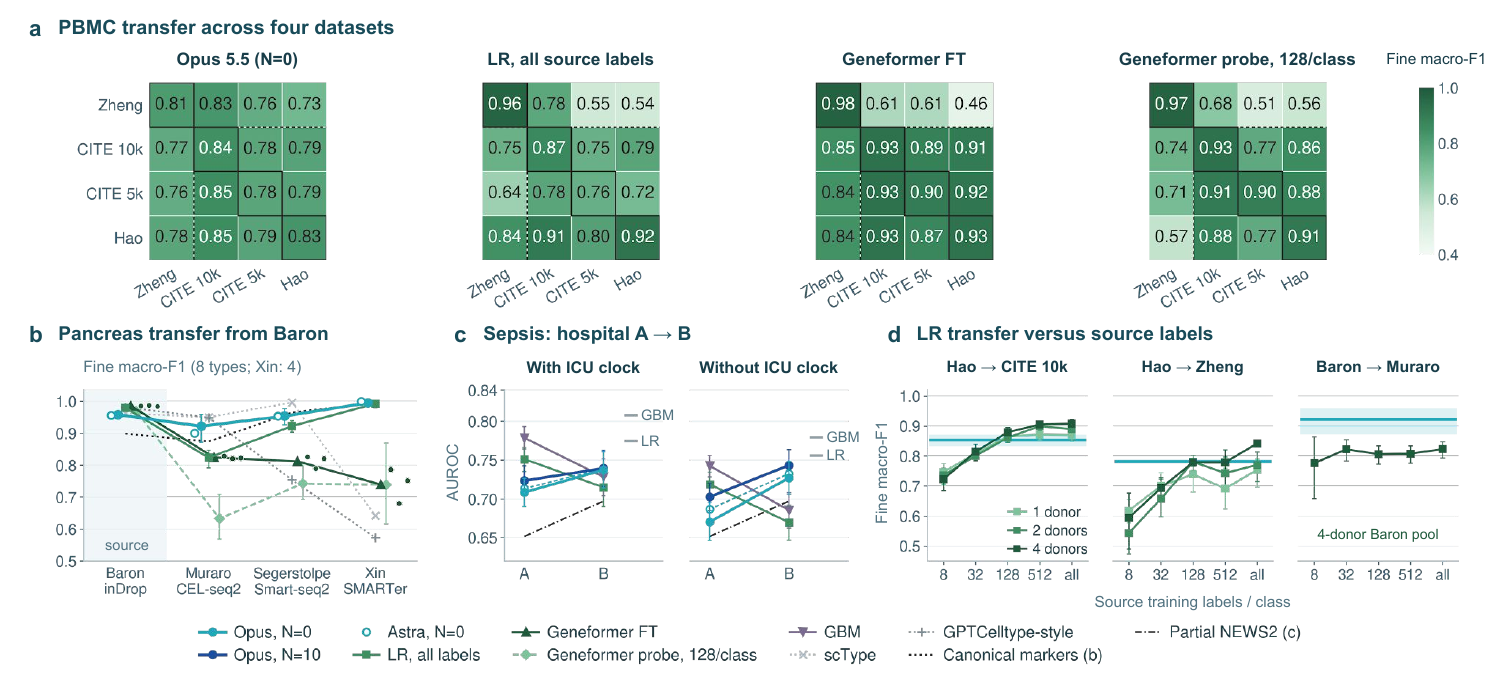}
  \caption{\textbf{Cross-dataset prediction from fixed construction programs.} (a) PBMC source--target matrices: zero-feedback Opus programs, LR trained on all source labels, source-fine-tuned Geneformer, and Geneformer probes with 128 source labels per class. All use seven shared classes; outlined entries are evaluated on the source dataset's test split. (b) Programs constructed for Baron inDrop cells and Baron-trained references on three other pancreatic technologies, alongside annotators using target cells. Scores use the classes available in each target (eight in Baron, Muraro and Segerstolpe; four in Xin). (c) Hospital A to B transfer at $N=0$ and $N=10$, with and without the ICU time variable. (d) LR transfer as source-label availability and donor count vary; horizontal bands mark the zero-feedback BioWSP references.}
\label{fig:transfer_legacy}
\end{figure*}

\paragraph{Hospitals.} On hospital B of the sepsis data, the models written for hospital A reach 0.737 (Opus) and 0.739 (Astra) AUROC at $N=0$, against 0.715 for logistic regression and 0.728 for gradient boosting trained on hospital A; the same two models trained on hospital B reach 0.774 and 0.808. In a fixed-model ablation that replaces the hours since ICU admission by their median over hospital A's training hours, AUROC on hospital B changes by $-0.005$ \ci{-0.019}{+0.010} (Opus) and $-0.006$ \ci{-0.017}{+0.005} (Astra) for the written models, by $-0.064$ \ci{-0.081}{-0.049} for logistic regression and by $-0.094$ \ci{-0.112}{-0.075} for gradient boosting (\cref{fig:transfer_legacy}c).

\paragraph{Survey years.} We rebuilt the 21 survey variables in BRFSS 2025~\citep{cdc2025brfss} with the cleaning and label rules of the 2015 task, which gives 201,093 complete-case respondents, 15.44\% of them with diabetes. The 2025 survey was released after the stated knowledge cutoffs of both LLMs. The 36 models written for the 2015 task (both agents, all feedback budgets, the original and an anonymized task card; \cref{app:controls}) have a mean AUROC change of $-0.0231$ \ci{-0.0273}{-0.0191} from 2015 to 2025, compared with $-0.0232$ for logistic regression trained on 2015 data; the difference in changes (written models minus logistic regression) is $+0.0001$ \ci{-0.0006}{+0.0008}.

\FloatBarrier
\section{Scaling study}
\label{app:capacity}

\subsection{Tasks, architectures and construction runs}

\paragraph{Tasks and architectures.} The scaling study uses eight tasks derived from tasks of the main evaluation (\cref{tab:app_scaling}). S01 uses a residual MLP: a linear stem over 33,538 genes, four residual blocks (layer normalization, a linear layer to four times the width, GELU, a linear layer back) and a linear head over 16 classes. The other tasks use a residual CNN: a convolution of width 7, four residual blocks with dilations 1, 2, 4 and 8 and a receptive field of 67 positions, and a pooled or per-position linear head. Only the width differs between the 1M, 5M and 20M models. No model is pretrained, and every parameter must be reachable from the output. Several tasks change their input or scoring relative to the task from which they are derived: S06 uses the raw 12-lead ECG, S05 the complete peptide pool with a group-balanced metric, and S04 revised masks and homology grouping.

\paragraph{Agents and coverage.} Each task, size and feedback budget has three construction runs, thus 144 per agent. GPT-6 Astra and Gemini (\code{gemini-4-argon}) completed all 144 with valid models, and each of these 288 models is identical on a second build. Claude Opus completed S01, S04 and S05; provider safeguards stopped its sessions on the other five tasks. A development evaluation returns a single scalar.

\paragraph{The Gemini harness.} Gemini ran in a custom harness with the same data, splits, architectures, metric and scoring code. A session is limited to 90 minutes of activity and 128 exchanges and ends with an explicit submit action.

\subsection{Complete scores and effects of model size}

\paragraph{Model size and development feedback.}
Increasing model size does not produce a consistent improvement
across the evaluated tasks (\cref{tab:app_rule}).
Across eight tasks and two feedback budgets, Gemini's 20M model
outperforms its 1M model in all three construction runs in only
one of the sixteen comparisons, and performs worse in six.
From 5M to 20M, neither Astra nor Gemini improves in all three
runs on any comparison; Astra declines in two comparisons
and Gemini in four.
Development feedback provides more consistent gains:
for each agent, allowing ten development evaluations improves
mean performance in 20 of the 24 task--size combinations,
including 14 of the 16 combinations at 5M and 20M.

\begin{table*}[t]
\centering\footnotesize
\setlength{\tabcolsep}{3.5pt}
\fitwidth{%
\begin{tabular}{@{}L{3.4cm}lll ccc ccc@{}}
\toprule
 & & & & \multicolumn{3}{c}{$N=0$} & \multicolumn{3}{c}{$N=10$} \\
\cmidrule(lr){5-7}\cmidrule(l){8-10}
Task & From & Metric & Agent & 1M & 5M & 20M & 1M & 5M & 20M \\
\midrule
S01 PBMC typing (Hao, 16 populations) & CEL-05 & Macro-F1 & Astra & 0.746 {\scriptsize$\pm$ 0.032} & 0.760 {\scriptsize$\pm$ 0.038} & 0.724 {\scriptsize$\pm$ 0.039} & 0.786 {\scriptsize$\pm$ 0.007} & 0.777 {\scriptsize$\pm$ 0.019} & 0.772 {\scriptsize$\pm$ 0.006} \\
 & &  & Gemini & 0.745 {\scriptsize$\pm$ 0.072} & 0.747 {\scriptsize$\pm$ 0.064} & 0.740 {\scriptsize$\pm$ 0.033} & 0.779 {\scriptsize$\pm$ 0.019} & 0.719 {\scriptsize$\pm$ 0.081} & 0.770 {\scriptsize$\pm$ 0.024} \\
 & &  & Opus & 0.813 {\scriptsize$\pm$ 0.009} & 0.770 {\scriptsize$\pm$ 0.054} & 0.746 {\scriptsize$\pm$ 0.020} & 0.782 {\scriptsize$\pm$ 0.018} & 0.815 {\scriptsize$\pm$ 0.012} & 0.790 {\scriptsize$\pm$ 0.013} \\
\addlinespace[2pt]
S02 Enhancer classification & NUC-06 & AUROC & Astra & 0.692 {\scriptsize$\pm$ 0.019} & 0.665 {\scriptsize$\pm$ 0.042} & 0.692 {\scriptsize$\pm$ 0.008} & 0.717 {\scriptsize$\pm$ 0.013} & 0.718 {\scriptsize$\pm$ 0.004} & 0.713 {\scriptsize$\pm$ 0.009} \\
 & &  & Gemini & 0.710 {\scriptsize$\pm$ 0.007} & 0.712 {\scriptsize$\pm$ 0.014} & 0.684 {\scriptsize$\pm$ 0.026} & 0.719 {\scriptsize$\pm$ 0.008} & 0.720 {\scriptsize$\pm$ 0.010} & 0.719 {\scriptsize$\pm$ 0.009} \\
\addlinespace[2pt]
S03 RBFOX2 binding (eCLIP) & RNA-03 & AUPRC & Astra & 0.479 {\scriptsize$\pm$ 0.002} & 0.480 {\scriptsize$\pm$ 0.004} & 0.468 {\scriptsize$\pm$ 0.004} & 0.504 {\scriptsize$\pm$ 0.017} & 0.520 {\scriptsize$\pm$ 0.014} & 0.491 {\scriptsize$\pm$ 0.012} \\
 & &  & Gemini & 0.509 {\scriptsize$\pm$ 0.012} & 0.497 {\scriptsize$\pm$ 0.019} & 0.500 {\scriptsize$\pm$ 0.023} & 0.507 {\scriptsize$\pm$ 0.011} & 0.528 {\scriptsize$\pm$ 0.003} & 0.527 {\scriptsize$\pm$ 0.015} \\
\addlinespace[2pt]
S04 Secondary structure (CB513) & PRO-06 & Q3 accuracy & Astra & 0.568 {\scriptsize$\pm$ 0.009} & 0.561 {\scriptsize$\pm$ 0.002} & 0.565 {\scriptsize$\pm$ 0.004} & 0.579 {\scriptsize$\pm$ 0.006} & 0.580 {\scriptsize$\pm$ 0.000} & 0.583 {\scriptsize$\pm$ 0.010} \\
 & &  & Gemini & 0.617 {\scriptsize$\pm$ 0.011} & 0.609 {\scriptsize$\pm$ 0.001} & 0.601 {\scriptsize$\pm$ 0.011} & 0.612 {\scriptsize$\pm$ 0.008} & 0.608 {\scriptsize$\pm$ 0.005} & 0.605 {\scriptsize$\pm$ 0.007} \\
 & &  & Opus & 0.580 {\scriptsize$\pm$ 0.010} & 0.586 {\scriptsize$\pm$ 0.026} & 0.599 {\scriptsize$\pm$ 0.010} & 0.597 {\scriptsize$\pm$ 0.012} & 0.590 {\scriptsize$\pm$ 0.002} & 0.591 {\scriptsize$\pm$ 0.013} \\
\addlinespace[2pt]
S05 Peptide fragment-ion intensity & PRT-03 & Spectrum cosine$^{a}$ & Astra & 0.649 {\scriptsize$\pm$ 0.004} & 0.654 {\scriptsize$\pm$ 0.018} & 0.656 {\scriptsize$\pm$ 0.014} & 0.659 {\scriptsize$\pm$ 0.014} & 0.663 {\scriptsize$\pm$ 0.016} & 0.644 {\scriptsize$\pm$ 0.016} \\
 & &  & Gemini & 0.669 {\scriptsize$\pm$ 0.015} & 0.661 {\scriptsize$\pm$ 0.003} & 0.616 {\scriptsize$\pm$ 0.016} & 0.689 {\scriptsize$\pm$ 0.009} & 0.674 {\scriptsize$\pm$ 0.010} & 0.681 {\scriptsize$\pm$ 0.019} \\
 & &  & Opus & 0.638 {\scriptsize$\pm$ 0.011} & 0.641 {\scriptsize$\pm$ 0.008} & 0.647 {\scriptsize$\pm$ 0.010} & 0.649 {\scriptsize$\pm$ 0.010} & 0.658 {\scriptsize$\pm$ 0.010} & 0.662 {\scriptsize$\pm$ 0.006} \\
\addlinespace[2pt]
S06 MI-related ECG label (PTB-XL) & ECG-03 & AUROC & Astra & 0.636 {\scriptsize$\pm$ 0.059} & 0.634 {\scriptsize$\pm$ 0.080} & 0.550 {\scriptsize$\pm$ 0.110} & 0.631 {\scriptsize$\pm$ 0.045} & 0.709 {\scriptsize$\pm$ 0.019} & 0.700 {\scriptsize$\pm$ 0.046} \\
 & &  & Gemini & 0.632 {\scriptsize$\pm$ 0.046} & 0.681 {\scriptsize$\pm$ 0.039} & 0.608 {\scriptsize$\pm$ 0.128} & 0.771 {\scriptsize$\pm$ 0.008} & 0.727 {\scriptsize$\pm$ 0.010} & 0.657 {\scriptsize$\pm$ 0.065} \\
\addlinespace[2pt]
S07 H3K36me3 peak prediction & NUC-08 & AUROC & Astra & 0.725 {\scriptsize$\pm$ 0.001} & 0.724 {\scriptsize$\pm$ 0.001} & 0.724 {\scriptsize$\pm$ 0.002} & 0.733 {\scriptsize$\pm$ 0.002} & 0.730 {\scriptsize$\pm$ 0.003} & 0.730 {\scriptsize$\pm$ 0.002} \\
 & &  & Gemini & 0.718 {\scriptsize$\pm$ 0.005} & 0.706 {\scriptsize$\pm$ 0.020} & 0.695 {\scriptsize$\pm$ 0.032} & 0.730 {\scriptsize$\pm$ 0.005} & 0.729 {\scriptsize$\pm$ 0.001} & 0.728 {\scriptsize$\pm$ 0.003} \\
\addlinespace[2pt]
S08 Protein subcellular localization & PRO-05 & Macro-AUPRC & Astra & 0.305 {\scriptsize$\pm$ 0.001} & 0.308 {\scriptsize$\pm$ 0.013} & 0.303 {\scriptsize$\pm$ 0.017} & 0.299 {\scriptsize$\pm$ 0.001} & 0.299 {\scriptsize$\pm$ 0.002} & 0.308 {\scriptsize$\pm$ 0.024} \\
 & &  & Gemini & 0.279 {\scriptsize$\pm$ 0.003} & 0.300 {\scriptsize$\pm$ 0.018} & 0.284 {\scriptsize$\pm$ 0.017} & 0.306 {\scriptsize$\pm$ 0.007} & 0.320 {\scriptsize$\pm$ 0.006} & 0.315 {\scriptsize$\pm$ 0.018} \\
\bottomrule
\end{tabular}}
\caption{\textbf{Scaling study: test scores.} Mean $\pm$ standard deviation over three construction runs for each task, model size and feedback budget. \emph{From} names the task of \cref{tab:app_catalog} from which the scaling task is derived. Opus is shown for the three tasks that it completed. $^{a}$Group-balanced mean spectrum cosine.}
\label{tab:app_scaling}
\end{table*}

\begin{table}[ht]
\centering\footnotesize
\setlength{\tabcolsep}{3pt}
\fitwidth{%
\begin{tabular}{@{}lrrrccr@{}}
\toprule
 & & & & \multicolumn{2}{c}{Runs up / down} & \\
\cmidrule(lr){5-6}
Agent & Conditions & Rising & 20M $>$ 1M & 20M, 1M & 20M, 5M & $N{=}10>N{=}0$ \\
\midrule
GPT-6 Astra & 16 & 2 & 5 & 1 / 3 & 0 / 2 & 20/24 \\
Gemini & 16 & 0 & 3 & 1 / 6 & 0 / 4 & 20/24 \\
\quad $N=10$ only & 8 & 0 & 2 & 1 / 3 & 0 / 1 &  \\
Claude Opus$^{a}$ & 6 & 3 & 4 & 2 / 1 & 0 / 1 & 7/9 \\
\bottomrule
\end{tabular}}
\caption{\textbf{Model size in the scaling study.} Conditions: task--budget conditions with three valid runs at all three sizes. Rising: the mean increases from 1M to 5M to 20M. Runs up / down: conditions on which all three runs, matched by their index, are higher / lower at the first size than at the second. The last column counts the task--size combinations of complete tasks in which the $N=10$ mean exceeds the $N=0$ mean. $^{a}$Three tasks.}
\label{tab:app_rule}
\end{table}

\subsection{Parameter use and scope of the comparison}

\paragraph{Parameter use.} The written models are sparse. At $N=0$ the median number of non-zero weights is 1,848, 3,017 and 4,629 for Astra at 1M, 5M and 20M, and 4,386, 7,457 and 10,842 for Gemini; across an agent's 144 models the median non-zero fraction is 0.049\% for Astra and 0.14\% for Gemini. Pooling both feedback budgets at 20M gives 48 models per agent and median non-zero counts of approximately 4,143 for Astra and 10,212 for Gemini. A 20M model has more non-zero weights than the 1M model of the same task, budget and run index in 48 of 48 comparisons for Astra and 42 of 48 for Gemini, by median factors of 2.6 and 2.9, while the number of available parameters grows twenty-fold.

\paragraph{How deep networks are written.} A residual network with layer normalization and GELU does not offer the term-by-term structure of the compact families, and the written programs work around it with a small set of constructions: hidden channels in pairs of opposite sign together with constant anchor channels, so that the mean and variance entering each layer normalization are known in advance; pairs of GELU units that implement exact linear maps; a stem that copies the one-hot input into a shift register, so that the first block can match $k$-mers exactly; and later blocks for smoothing, motif density and multiplicative gates. \Cref{app:weights} gives two of these constructions and two example models.

\FloatBarrier
\section{From knowledge to weights}
\label{app:weights}

This appendix examines how biological knowledge is encoded in submitted programs, how development feedback changes them, and how the resulting predictors can be adapted using labeled training examples. Task-group comparisons provide further evidence for \cref{sec:discussion}.

\subsection{Encoding biological knowledge}

\paragraph{From splice-site motifs to convolutional filters.}
\Cref{fig:app_program} excerpts the 100-line splice-donor program behind \cref{fig:weights}a (Opus, $N=10$, run 1; test AUROC 0.994). It specifies nucleotide probabilities for canonical GT, GC--AG and U12-type donors and converts each matrix into weights,
\begin{equation}
W_{j,a}=\log\frac{p_{j,a}}{q_a},
\end{equation}
where $p_{j,a}$ is the probability of nucleotide $a$ at motif position $j$, and $q_a$ is its background frequency. Positive weights favor nucleotides enriched in the motif. Biases combine assigned log prevalences with an offset before ReLU. Forward and reverse-complement filters are evaluated at the expected splice position. Development evaluations 2--4 resolved its input index (\cref{tab:app_modes}), while motif probabilities encoded the sequence preferences.

\paragraph{From marker genes to cell-type scores.}
\Cref{fig:weights}b displays 21 of the 169 genes named by a 159-line PBMC program (Opus, $N=0$, run 1). Rows of $W_0$ give direct gene contributions to class scores. Rows of $W_1$ define marker combinations evaluated by hidden ReLU units: their biases set activation thresholds, and $W_2$ determines their contributions to each class.

\begin{figure*}[t]
\hrule\vspace{1pt}
{\fontsize{6.8}{7.9}\selectfont
\begin{verbatim}
# Canonical U2 GT-AG donor, positions -3..+6 (exon -3,-2,-1 | intron +1..+6), consensus MAG|GTRAGT
# (Shapiro & Senapathy 1987; Burge, Tuschl & Sharp 1999).
GT_PFM = np.array([
    # A      C      G      T
    [0.33,  0.36,  0.19,  0.12],   # -3
    [0.60,  0.13,  0.14,  0.13],   # -2
    [0.09,  0.03,  0.80,  0.08],   # -1
    [0.002, 0.002, 0.994, 0.002],  # +1  G
    [0.002, 0.002, 0.002, 0.994],  # +2  T  (GC donors handled by their own filter)
    [0.59,  0.03,  0.36,  0.02],   # +3  R
    [0.70,  0.08,  0.12,  0.10],   # +4  A
    [0.08,  0.05,  0.80,  0.07],   # +5  G
    [0.16,  0.16,  0.20,  0.48],   # +6  T
])
GT_PLUS1 = 3
GT_PRIOR = 0.0                     # ~98.5% of donors
# [...] GC_PFM (GC-AG donors, GC_PRIOR = log 0.01) and U12_PFM (U12-type donors, positions +1..+8,
#       U12_PRIOR = log 0.0035) are written in the same way.

BACKGROUND = np.array([0.29, 0.21, 0.21, 0.29])  # human genome base composition

# Window convention (located with dev evaluations 2-4): the first intronic base (+1) of a
# plus-strand donor sits at index 301; for a minus-strand donor (seen reverse-complemented)
# the complement of +1 sits at index 299.
FWD_PLUS1 = 301
REV_PLUS1 = 299

RELU_MARGIN = 3.0 # bias offset so that nearly every motif-compatible k-mer passes the relu

def log_odds(pfm, bg=BACKGROUND, floor=1e-3):
    p = np.maximum(pfm, floor)
    p = p / p.sum(axis=1, keepdims=True)
    return np.log(p / bg[None, :])

# [...] revcomp(w) reverses the rows and swaps A<->T and C<->G.

def motif_filters(pfm, plus1, prior):
    """Forward and reverse-complement filters pinned to the donor position."""
    W = log_odds(pfm)
    w = W.shape[0]
    bias = float(prior + RELU_MARGIN)
    fs = FWD_PLUS1 - plus1
    rs = REV_PLUS1 - (w - 1 - plus1)
    return [
        {"weight": W, "bias": bias, "pool": "max", "start": fs, "end": fs + 1},
        {"weight": revcomp(W), "bias": bias, "pool": "max", "start": rs, "end": rs + 1},
    ]

def build(features, classes):
    filters = []
    filters += motif_filters(GT_PFM, GT_PLUS1, GT_PRIOR)
    filters += motif_filters(GC_PFM, GC_PLUS1, GC_PRIOR)
    filters += motif_filters(U12_PFM, U12_PLUS1, U12_PRIOR)

    # (A mean-pooled GC-content feature was tried and lowered dev AUROC: 0.9949 -> 0.9936.)
    K = len(filters)
    V = np.zeros((2, K))
    V[1, :] = 1.0                   # every p_k is a (clipped) log-likelihood ratio for "donor"
    b = np.array([0.0, -2.5 - RELU_MARGIN])   # decision threshold on the summed evidence
    return {"filters": filters, "V": V, "b": b}
\end{verbatim}
}
\vspace{-4pt}\hrule\vspace{4pt}
\caption{\textbf{Encoding splice-site motifs as convolutional filters.} Excerpt of \code{weights.py} from one splice-donor run (Opus, $N=10$, run 1). The two comment lines that begin with \code{[...]} summarize omitted code; all other lines are verbatim.}
\label{fig:app_program}
\end{figure*}

\begin{table*}[t]
\centering\footnotesize
\begin{tabular}{@{}L{3.0cm}L{9.1cm}L{3.0cm}@{}}
\toprule
Run & Knowledge written into the weights & Computation \\
\midrule
Splice donor detection (NUC-01), Opus, $N{=}10$ & Position-specific probabilities for canonical GT (98.5\%), GC--AG (about 1\%) and U12-type (about 0.35\%) donors, as log-odds with prevalence biases & 6 filters pooled at the splice position \\
\addlinespace[2pt]
PBMC cell typing (CEL-01), Opus, $N{=}0$ & 169 named genes: lineage markers per class; contrasts CD8 against CD4, naive against memory, Treg markers against \gene{IL7R} & linear terms and 5 gated ReLU units \\
\addlinespace[2pt]
Smoking status (EPI-02), Opus, $N{=}0$ & 32 of 63 CpG sites with a direction and a strength set by size and replication of the reported effect; \gene{AHRR} cg05575921 strongest; \gene{MYO1G} sites with opposite sign & linear score \\
\addlinespace[2pt]
Atrial fibrillation (ECG-02), Opus, $N{=}0$ & RR irregularity (RMSSD, pNN50, entropy, turning-point ratio) as evidence for; organized P waves and strict alternation as evidence against & 10 clipped ramps from ReLU pairs \\
\addlinespace[2pt]
Peptide retention time (PRT-01), Opus, $N{=}0$ & Residue retention coefficients ordered as in published reversed-phase scales, a reduced contribution of N-terminal hydrophobic residues, and compression with length & linear terms and 4 ReLU units \\
\addlinespace[2pt]
Signal peptide detection (PRO-01), Opus, $N{=}0$ & Hydrophobic h-region windows, a positive n-region, absence of acidic residues, the $-3$/$-1$ cleavage rule, and a penalty for transmembrane-length stretches & 9 filters with position ranges \\
\addlinespace[2pt]
PBMC typing (Hao, 16 populations) at 20M (S01), Astra, $N{=}0$ & 138 marker genes in lineage scores and within-lineage comparisons (B-cell maturation, monocyte and NK subtypes, CD4 and CD8 maturation, Treg, MAIT, $\gamma\delta$ T) & 6,174 non-zero of 19,992,888 weights \\
\addlinespace[2pt]
RBFOX2 binding at 20M (S03), Gemini, $N{=}10$ & The UGCAUG element with flanking variants, the secondary GCACG motif, tolerated mismatches, cofactor motifs and regional motif density & 9,160 non-zero of 19,989,674 weights \\
\bottomrule
\end{tabular}
\caption{\textbf{What agents write.} Summarized from the construction programs of eight runs (run 1 of each configuration).}
\label{tab:app_examples}
\end{table*}

\Cref{tab:app_examples} summarizes eight programs. Three examples show how they implement biological rules.

\paragraph{Limiting the contribution of a strong marker.}
For thresholds $\ell<u$, two ReLU units map a cytometry marker value or score $x$ to
\[
q(x)=\frac{\operatorname{ReLU}(x-\ell)-\operatorname{ReLU}(x-u)}{u-\ell}.
\]
The response is zero below $\ell$, rises linearly to one at $u$, and then saturates. This encodes marker positivity while limiting the influence of unusually large measurements. Feedback can revise the thresholds.

\paragraph{Distinguishing related cell types.}
The PBMC program's NK-cell score includes $6s_{\mathrm{NK}}-4s_{\mathrm{T\text{-}specific}}$, where the $s$ terms summarize supporting NK markers and competing T-cell markers. A CD8 subtype unit computes
\[
\begin{aligned}
h_{\mathrm{CD8}}&=\operatorname{ReLU}(d_{\mathrm{CD8-CD4}}-g-0.4),\\
g&=3(s_{\mathrm{B}}+s_{\mathrm{monocyte}}+s_{\mathrm{NK\text{-}specific}}).
\end{aligned}
\]
Here $d_{\mathrm{CD8-CD4}}$ contrasts CD8 and CD4 markers. Subtracting $g$, which combines evidence for other lineages, reduces activation when those competing markers are strong.

\paragraph{Preserving marker computations in a deep network.}
Astra's 20M-parameter PBMC program (\cref{app:capacity}) represents signals in pairs with opposite signs. For exact GELU, $G(z)-G(-z)=z$ \citep{hendrycks2016gelu}, so subtracting the activated pair recovers its signed input. The program also adds 58 constant pairs with values $+256$ and $-256$. Pairing makes the channel mean zero in exact arithmetic. When the constants dominate the variance, layer normalization \citep{ba2016layernormalization} applies an almost constant rescaling, which the programmed LayerNorm gain compensates for. This preserves marker signals approximately, depending on their magnitude; the GELU identity is exact.

\subsection{Changes made with development feedback}

\paragraph{What feedback changes.}
The three runs in \cref{tab:app_modes} illustrate concrete
revisions made in response to development feedback.
For splice donor detection, the canonical GT motif was already
present in the first draft; feedback helped the agent identify
the correct sequence index for the splice site's $+1$ position.
For bone-marrow cell typing, development confusion matrices
guided adjustments to marker thresholds and weights while
the population-specific marker combinations were retained.
For lung nodule malignancy, evaluations of individual
metabolite groups guided revisions to their signs and weights,
changing whether each group increased or decreased the
malignancy score while preserving the biochemical grouping.
These examples illustrate how feedback can resolve input
conventions, adjust decision thresholds, and revise the
direction of prior associations.

\begin{table*}[t]
\centering\footnotesize
\begin{tabular}{@{}L{2.1cm}L{2.6cm}L{6.3cm}L{3.2cm}@{}}
\toprule
Use of feedback & Run & What the record shows & Prior structure \\
\midrule
Locating a convention & Splice donor detection (NUC-01), Opus, run 1 & The second to fourth evaluations find the index of the $+1$ position in the window: development AUROC moves from 0.945 through 0.732 and 0.479 to 0.994. & Kept. The GT motif is in the first draft. \\
\addlinespace[2pt]
Revising marker gates & Bone-marrow cell typing (CYT-01), Opus, run 1 & Gate thresholds on markers are lowered step by step and weights adjusted from the development confusion matrices: development macro-F1 rises from 0.60 to 0.94. & Kept. The marker combinations of each population come from known biology. \\
\addlinespace[2pt]
Correcting direction & Lung nodule malignancy (MET-08), Opus, run 1 & The initial program scores 0.517 development AUROC. Seven isolated-group evaluations test association directions, after which the agent revises group signs and strengths. The final combination scores 0.869 on development data and 0.968 on test. & Partly revised. Biochemical grouping is retained; group directions and strengths change. \\
\bottomrule
\end{tabular}
\caption{\textbf{Three uses of development feedback.} Each example is an Opus run with $N=10$ (run 1), reconstructed from its final report and development trajectory.}
\label{tab:app_modes}
\end{table*}

\subsection{Adapting written models with limited labels}

\begin{table*}[t]
\centering\scriptsize
\setlength{\tabcolsep}{2.3pt}
\fitwidth{\begin{tabular}{@{}L{3.0cm}r cc ccl ccl@{}}
\toprule
 & & & & \multicolumn{3}{c}{Opus, $N=0$} & \multicolumn{3}{c}{Astra, $N=0$} \\
\cmidrule(lr){5-7}\cmidrule(l){8-10}
Task & $k$ & LR & \shortstack{Geneformer\\(dev-selected)} & Written & \shortstack{Written\\$+k$ labels} & $-$ LR & Written & \shortstack{Written\\$+k$ labels} & $-$ LR \\
\midrule
PBMC typing (10x CITE-seq 10k) & 8 & 0.746 & 0.886 & 0.845 & 0.870 & $+0.124$ \ci{+0.101}{+0.147} & 0.869 & 0.881 & $+0.135$ \ci{+0.110}{+0.159} \\
 & 32 & 0.851 & 0.920 & 0.845 & 0.886 & $+0.035$ \ci{+0.021}{+0.048} & 0.869 & 0.894 & $+0.043$ \ci{+0.027}{+0.058} \\
 & 128 & 0.892 & 0.927 & 0.845 & 0.904 & $+0.012$ \ci{-0.001}{+0.025} & 0.869 & 0.907 & $+0.014$ \ci{-0.002}{+0.030} \\
\addlinespace[2pt]
PBMC typing (10x CITE-seq 5k) & 8 & 0.641 & 0.837 & 0.783 & 0.798 & $+0.157$ \ci{+0.122}{+0.195} & 0.790 & 0.823 & $+0.182$ \ci{+0.151}{+0.215} \\
 & 32 & 0.750 & 0.867 & 0.783 & 0.816 & $+0.066$ \ci{+0.040}{+0.095} & 0.790 & 0.828 & $+0.078$ \ci{+0.050}{+0.104} \\
 & 128 & 0.819 & 0.891 & 0.783 & 0.846 & $+0.027$ \ci{+0.007}{+0.047} & 0.790 & 0.839 & $+0.020$ \ci{-0.006}{+0.043} \\
\addlinespace[2pt]
PBMC typing (Hao, 7 populations) & 8 & 0.712 & 0.852 & 0.832 & 0.873 & $+0.160$ \ci{+0.145}{+0.175} & 0.804 & 0.844 & $+0.132$ \ci{+0.117}{+0.147} \\
 & 32 & 0.782 & 0.897 & 0.832 & 0.886 & $+0.104$ \ci{+0.083}{+0.126} & 0.804 & 0.851 & $+0.069$ \ci{+0.048}{+0.091} \\
 & 128 & 0.870 & 0.921 & 0.832 & 0.906 & $+0.036$ \ci{+0.028}{+0.045} & 0.804 & 0.884 & $+0.014$ \ci{+0.004}{+0.024} \\
\addlinespace[2pt]
PBMC typing (Hao, 16 populations) & 8 & 0.678 & -- & 0.830 & 0.841 & $+0.162$ \ci{+0.145}{+0.180} & 0.769 & 0.810 & $+0.132$ \ci{+0.115}{+0.150} \\
 & 32 & 0.785 & -- & 0.830 & 0.847 & $+0.063$ \ci{+0.047}{+0.083} & 0.769 & 0.829 & $+0.044$ \ci{+0.027}{+0.064} \\
 & 128 & 0.856 & -- & 0.830 & 0.869 & $+0.013$ \ci{+0.005}{+0.021} & 0.769 & 0.861 & $+0.005$ \ci{-0.003}{+0.013} \\
\addlinespace[2pt]
PBMC typing (Zheng, 8 populations) & 8 & 0.838 & 0.933 & 0.812 & 0.856 & $+0.018$ \ci{+0.005}{+0.030} & 0.794 & 0.831 & $-0.007$ \ci{-0.018}{+0.006} \\
 & 32 & 0.910 & 0.962 & 0.812 & 0.907 & $-0.002$ \ci{-0.009}{+0.004} & 0.794 & 0.879 & $-0.031$ \ci{-0.038}{-0.024} \\
 & 128 & 0.946 & 0.972 & 0.812 & 0.941 & $-0.005$ \ci{-0.010}{-0.001} & 0.794 & 0.927 & $-0.019$ \ci{-0.024}{-0.013} \\
\addlinespace[2pt]
Pancreatic cell typing (Baron) & 8 & 0.962 & 0.905 & 0.958 & 0.962 & $0.000$ \ci{-0.007}{+0.006} & 0.956 & 0.962 & $-0.001$ \ci{-0.008}{+0.007} \\
 & 32 & 0.975 & 0.953 & 0.958 & 0.963 & $-0.012$ \ci{-0.017}{-0.006} & 0.956 & 0.963 & $-0.011$ \ci{-0.017}{-0.006} \\
 & 128 & 0.982 & 0.972 & 0.958 & 0.974 & $-0.007$ \ci{-0.011}{-0.004} & 0.956 & 0.971 & $-0.010$ \ci{-0.015}{-0.006} \\
\bottomrule
\end{tabular}}
\caption{\textbf{Adapting a written model using $k$ training labels per class and a labeled development set.} Test macro-F1. ``Written'' averages three $N=0$ models; adaptation and LR use five shared label draws. The last column of each agent block gives the adapted model's paired difference to LR with a 95\% bootstrap interval. The Geneformer probe was not run on Hao (16 populations).}
\label{tab:app_prior}
\end{table*}

\paragraph{The written model as a prior.}
We test whether a written model helps when few training labels are available. For each of six cell-typing tasks, we freeze the $N=0$ model and fit
\[
g(x)=a\,h(x)+W'x+b'
\]
using $k$ labeled training cells per class. Here $h(x)$ gives the written model's class logits, $a$ is a learned scalar, and $W'x+b'$ is a linear correction based on log-normalized expression $x$. We minimize cross-entropy with an $L_2$ penalty on $W'$ and $b'$, starting from $a=1$ and $W'=b'=0$; $a$ is unpenalized. Adapted models, logistic regression (LR) from scratch, and frozen-Geneformer probes share five label draws and development-based regularization selection. Unlike the learning curves of \cref{app:initial}, which use no development labels, all three methods here use the development set for this selection; the resulting LR baseline is at least as strong as the same-family model of \cref{tab:app_ladder16} at every budget (0.746 versus 0.705 at $k=8$ on CITE-seq 10k).

At $k=8$, adapted models exceed LR by 0.12--0.18 test macro-F1 on four tasks and differ by at most 0.02 on Zheng and Baron (\cref{tab:app_prior}). This advantage includes the original written model's performance: on CITE-seq 10k, Opus improves from 0.845 to 0.870 after adaptation, versus 0.746 for LR. Comparisons with Geneformer vary by dataset. At $k=128$, all adapted-model means are within 0.04 of LR.

\subsection{Task characteristics}

\paragraph{Performance by prediction requirement.}
The upper block of \cref{tab:app_kinds} groups all 74 tasks by whether their primary metrics assess rankings, class decisions, or numerical predictions. Median feedback gains in relative score are $+0.03$ (Opus) and $+0.02$ (Astra) for ranking, $+0.08$ and $+0.07$ for class decisions, and $+0.06$ and $+0.13$ for numerical prediction. These gains are medians of per-task changes from $N=0$ to $N=10$.

\paragraph{Performance by biological task structure.}
The lower block uses categories coded before the runs for 38 tasks. The 32 tasks with a named rule, motif or marker have median zero-feedback relative scores of 0.87 (Opus) and 0.92 (Astra), versus 0.48 and 0.77 for the other six. These comprise three composition tasks (e.g., amino-acid composition in peptide retention) and three graded-state tasks (e.g., seizure-related EEG changes).

\begin{table}[t]
\centering\footnotesize
\setlength{\tabcolsep}{4pt}
\begin{tabular}{@{}lrcccc@{}}
\toprule
 & & \multicolumn{2}{c}{Opus} & \multicolumn{2}{c}{Astra} \\
\cmidrule(lr){3-4}\cmidrule(l){5-6}
Group & Tasks & $N{=}0$ & $N{=}10$ & $N{=}0$ & $N{=}10$ \\
\midrule
\multicolumn{6}{@{}l}{\emph{Primary metric}} \\
Ranking & 49 & 0.93 & 0.99 & 0.97 & 0.99 \\
Class decisions & 17 & 0.88 & 0.95 & 0.86 & 0.93 \\
Numerical & 8 & 0.73 & 0.78 & 0.56 & 0.80 \\
\addlinespace[2pt]
\multicolumn{6}{@{}l}{\emph{Biological task categories coded before the runs}} \\
Named rule & 13 & 0.93 & 0.95 & 0.95 & 0.95 \\
Named motif & 5 & 0.87 & 0.98 & 0.91 & 0.96 \\
Named marker & 14 & 0.85 & 0.98 & 0.90 & 0.96 \\
Composition & 3 & 0.71 & 0.99 & 0.78 & 0.92 \\
Graded state & 3 & 0.24 & 0.72 & 0.08 & 0.48 \\
\bottomrule
\end{tabular}
\caption{\textbf{Median relative performance by task group.} Medians of $u$ across tasks. Ranking: AUROC, AUPRC and Spearman correlation, including their stated variants. Class decisions: macro-F1, accuracy and balanced accuracy. Numerical: MAE, RMSE and spectrum cosine, which compares ion-intensity profiles. Biological categories were coded before the runs for 38 tasks.}
\label{tab:app_kinds}
\end{table}

\FloatBarrier
\section{Controls for recall and task information}
\label{app:controls}

\begin{table*}[t]
\centering\footnotesize
\setlength{\tabcolsep}{5pt}
\renewcommand{\arraystretch}{1.08}
\begin{tabular}{@{}l L{3.7cm} c r r@{}}
\toprule
Information changed & Task & $N$ & Opus: $\Delta$ [95\% CI] & Astra: $\Delta$ [95\% CI] \\
\midrule
Study metadata removed & Pancreatic cell typing (Baron) & 0 & $-0.004$ \ci{-0.013}{+0.005} & $-0.003$ \ci{-0.011}{+0.004} \\
Study metadata removed & PBMC typing (Zheng, 8 populations) & 0 & $-0.011$ \ci{-0.046}{+0.025} & $-0.004$ \ci{-0.022}{+0.017} \\
Study metadata removed & PBMC typing (Hao, 16 populations) & 0 & $-0.034$ \ci{-0.055}{-0.010} & $-0.024$ \ci{-0.056}{+0.007} \\
Study metadata removed & PBMC typing (Hao, 16 populations) & 10 & $+0.005$ \ci{-0.009}{+0.019} & -- \\
\midrule
Feature coding changed & Diabetes status (BRFSS 2015) & 0 & $-0.002$ \ci{-0.007}{+0.001} & $-0.001$ \ci{-0.001}{+0.000} \\
\bottomrule
\end{tabular}
\caption{\textbf{Sensitivity to task information.} Differences in primary test performance under matched specification changes. Metadata rows compare anonymized with named cards on the same data; feature and class names remain available. The diabetes row compares recoded inputs with the anonymized, original-coding condition, keeping study-identity concealment fixed. Every condition has three construction runs. Confidence intervals resample runs and shared test items (2,000 replicates).}
\label{tab:controls}
\end{table*}

Three results bear on whether scores reflect recall of public datasets instead of knowledge applied to a task description.

\paragraph{A cohort released after the knowledge cutoffs.} BRFSS 2025 was released in 2026~\citep{cdc2025brfss}, after the stated knowledge cutoffs of both LLMs. Programs written for the 2015 survey show an AUROC loss from 2015 to 2025 that cannot be distinguished from that of logistic regression trained on 2015 data (\cref{app:transfer}).

\paragraph{Anonymized cards.} Removing authors, year and accession from the task card, while keeping technology, preprocessing, class names and split sizes, changes the score by $-0.034$ to $+0.005$ on three cell-typing tasks, and six of the seven intervals include zero (\cref{tab:controls}).

\paragraph{Recoded inputs.} Reversing or rescaling eleven of the 21 inputs of the anonymized diabetes card, with the corresponding changes to the card, changes AUROC by $-0.002$ (Opus) and $-0.001$ (Astra), with intervals that include zero.

\end{document}